\documentclass[11pt,letterpaper]{article}
\usepackage{indentfirst}
\usepackage[utf8]{inputenc}
\usepackage[T1]{fontenc}
\usepackage[margin=1in]{geometry}
\usepackage{authblk}
\usepackage{natbib}
\usepackage{url}
\usepackage{booktabs}
\usepackage{nicefrac}
\usepackage{microtype}
\usepackage{xcolor}

\usepackage{amsmath,amsfonts,amssymb}
\usepackage{amsthm}
\usepackage{bm}
\usepackage{enumitem,array}
\usepackage{algorithm}
\usepackage{algorithmic}
\newcounter{procedure}


\usepackage{bbm}
\usepackage{tabulary,multirow}
\usepackage{makecell}
\usepackage{dsfont}
\usepackage{tcolorbox}
\usepackage{thmtools}
\usepackage{xpatch}
\usepackage{tablefootnote}
\usepackage{graphicx}
\usepackage{subcaption}
\usepackage{tabularx,placeins}

\usepackage{hyperref}
\hypersetup{
     colorlinks = true,
     linkcolor = black,
     urlcolor = teal,
     citecolor = teal,
     pdftitle = {Evaluation Power for Large Language Models: Demonstrations versus Comparisons},
     pdfauthor = {Connie Hong, Lunjia Hu, Kuan Liu, Han Shao}
}
\usepackage[capitalize]{cleveref}
\xpatchcmd{\proof}{\itshape}{\scshape}{}{}

\newtheorem{definition}{Definition}
\newtheorem{lemma}{Lemma}
\newtheorem{theorem}{Theorem}

\newtheorem{corollary}{Corollary}

\newcommand{\commentout}[1]{}
\let\top\intercal
\usepackage[textsize=scriptsize]{todonotes} 
\usepackage{xspace}
\usepackage{color-edits}
\usepackage{xcolor}
\usepackage{xcolor}
\addauthor[C]{ch}{teal}
\newcommand{\E}{\mathbb E}

\newcommand{\Pp}{\Pr}
\newcommand{\ind}{\mathbf 1}
\newcommand{\Var}{\operatorname{Var}}
\newcommand{\Poi}{\operatorname{Pois}}
\newcommand{\Ber}{\operatorname{Ber}}
\newcommand{\Bin}{\operatorname{Bin}}
\newcommand{\TV}{\operatorname{TV}}
\newcommand{\KL}{D_{\mathrm{KL}}}
\newcommand{\sech}{\operatorname{sech}}
\newcommand{\Unif}{\operatorname{Unif}}
\newcommand{\kb}{\kappa_\beta^{\mathrm{comp}}}

\newcommand{\comp}{\mathrm{comp}}
\newcommand{\dem}{\mathrm{dem}}

\title{Evaluation Power for Large Language Models: Demonstrations versus Comparisons}
\author[1]{Connie Hong}
\author[2]{Lunjia Hu}
\author[2]{Kuan Liu}
\author[1]{Han Shao}

\affil[1]{University of Maryland, College Park\\
\texttt{conniehg@umd.edu}, \texttt{hanshao@umd.edu}}

\affil[2]{Northeastern University\\
\texttt{lunjia@alumni.stanford.edu}, \texttt{liu.k10@northeastern.edu}}
\hypersetup{hidelinks,pdftitle={Evaluation Power for Large Language Models: Demonstrations versus Comparisons},pdfauthor={Connie Hong, Lunjia Hu, Kuan Liu, Han Shao}}
\begin{document}
\maketitle

\begin{abstract}
Evaluating large language models has attracted increasing attention in recent years. Different forms of human data, including demonstrations and pairwise comparisons, are used for evaluation, but the choice of data source is often heuristic, and it remains unclear why one type should be preferred over another. We propose a framework for comparing the evaluation power of different data sources. We fix a common utility-based evaluation objective, model each data source through the same latent utility, and quantify its evaluation power through the distortion achievable in model selection. Focusing on demonstrations and pairwise comparisons, we show that comparisons have a statistical advantage even in an idealized setting that abstracts away human computational limitations in generating demonstrations. We complement our theoretical findings with experiments using existing
language models, illustrating how the relative effectiveness of demonstrations and comparisons varies across tasks and judges, and exploring practical differences between generating
demonstrations and judging responses that our idealized model abstracts away.
\end{abstract}

\section{Introduction}
\label{sec:introduction}

Evaluating generative models is essential for determining whether their outputs meet human needs. A central goal is to assess alignment with human preferences: \emph{does a model produce outputs that people find useful, relevant, or otherwise desirable?} This question is particularly important for open-ended tasks, where there may be many acceptable outputs and quality cannot be determined by comparing against a single correct answer. Human data therefore play an important role in evaluating and selecting generative models.

Different evaluation settings provide different kinds of human data,
and evaluators may also actively decide what kinds of data to acquire.
Each data source has advantages and limitations. 

One common form of human data is \emph{demonstrations}: text outputs
produced by humans. For example, human-written answers on platforms
such as Quora or Stack Exchange may reveal what people consider useful
or valuable through their choices about what to produce and share.
These choices are also shaped by limitations in their knowledge and
computational abilities. Existing demonstrations can be abundant and
inexpensive to reuse, but their quality may vary, they may have been
produced for purposes different from the evaluation task, and they
contain no explicit judgments about the candidate models.

Another common data source is \emph{pairwise comparisons}: a human
examines two text outputs and indicates which one they prefer.
Comparisons provide an explicit signal about the relative desirability
of the presented outputs. They can also be collected on outputs from
the particular models being evaluated, allowing the feedback to focus
on differences between those models. Collecting comparisons requires
additional preference annotations, although judging two outputs may
be easier than producing a high-quality demonstration.

Despite their different advantages and limitations, the choice
among these data sources is often heuristic, and it remains
unclear when one should be preferred over another. We therefore ask:
\begin{center}
    \textbf{What is the evaluation power of different types of data?}
\end{center}
In particular, what guarantees about model quality can an
evaluator obtain from each source, and how many samples are
required? Characterizing these guarantees would provide a
principled basis for choosing which data to acquire for a
given evaluation task.

In this work, we study the evaluation of generative models according
to their expected human utility, focusing on demonstrations and
pairwise comparisons as two canonical data sources. To isolate their
informational differences, we use a common underlying utility function
both to define the evaluation objective and to model how each type
of data is generated. We initially abstract away computational and
knowledge ability constraints on data generation. We quantify evaluation
power through \emph{distortion}, which bounds the selected model's
utility loss by a multiplicative factor of the better candidate's
loss, up to an additive error.

\paragraph{Main Contributions}
We characterize the evaluation power of demonstrations and
pairwise comparisons through their achievable distortion and
sample complexity, identifying parameter regimes in which
each data source is more sample-efficient. Specifically:
\begin{itemize}[itemsep=1pt]
   \item \textbf{Uniform distortion.}
Comparisons achieve finite-distortion guarantees uniformly over all possible text space sizes.
And we identify the optimal achievable distortion.
In contrast, the optimal achievable distortion parameter for demonstrations is infinite.
(\Cref{thm:optimal_distortion}).

\item \textbf{Sample complexity.}
We establish upper and lower bounds on the optimal number of samples
needed to achieve a prescribed distortion. For demonstrations, these bounds match up
to logarithmic factors in general, and we close this gap
when the permitted distortion is sufficiently large.
For comparisons, we obtain matching bounds at and above
the optimal uniform-distortion threshold, together with
upper and lower bounds below it
(\Cref{thm:gen_sample_complexity,thm:dem-majority-sharp,thm:comparative_sample_complexity}).
    \item \textbf{Relative sample efficiency.}
Comparisons become asymptotically more sample-efficient
as either the text-space size or the inverse-temperature
parameter grows, with the remaining parameters held fixed.
For fixed confidence and target distortions at or above
the comparative uniform-distortion threshold, we give
necessary and sufficient conditions for either data type
to enjoy an asymptotically unbounded sample-complexity
advantage. These conditions depend on the text-space size,
inverse temperature, and error tolerance
(\Cref{thm:relative_sample_efficiency}).
\end{itemize}

We complement our theoretical analysis with illustrative
language-model experiments on creativity and length-based
instruction following. Using empirical average-likelihood
and majority-vote evaluators, we find that the relative
effectiveness of demonstrations and comparisons varies across
tasks and judges. Comparisons can provide evidence of a
consistent model ordering with fewer samples, while
demonstrations can remain informative even when the same
feedback model's comparisons reveal little aggregate preference.
These findings highlight practical differences between
generating demonstrations and judging candidate responses
that our idealized model abstracts away. Choosing an evaluation
data source therefore requires considering both its statistical
efficiency and the feedback provider's ability to supply
informative data. 

\subsection{Related Works}

\paragraph{Pairwise Comparisons and Demonstrations.}
Pairwise preference data are widely used to in learning settings: the first example in reinforcement learning from human feedback (RLHF) \citep{ouyang2022traininglanguagemodelsfollow}. Recent theoretical work characterizes what Bradley--Terry reward learning recovers from pairwise data and how the construction of preference datasets affects the learned reward and sample efficiency \citep{pukdee2026rewardlearningbestofnpreference,pukdee2026preference}. Another line of work investigates learning heterogeneous preferences from ordinal or pairwise observations through mixture models \citep{oh2014learningmixedmultinomiallogit,pmlr-v48-zhaob16} and population-level preference recovery \citep{tatli24a}. 

Pairwise comparisons are also widely used for generative-model evaluation, as exemplified by  \citep{chiang2024chatbotarenaopenplatform}. Recent work investigates this from several perspectives, including robustness to strategic submissions of near-duplicate models \citep{hays2026strategiccandidacygenerativeai} and representation of heterogeneous preferences \citep{haghtalab2026pluralistic,khalaf2026robust}. Relatedly, \citet{donahue2026impactsaggregationmodeldiversity} study how model aggregation using win-rate-based metrics affects model diversity and consumer utility. Prior ranking literature also study a similar evaluation problem: \citet{shah2016simplerobustoptimalranking} establish optimal sample-complexity bounds for recovering top-ranked items according to Borda scores (average pairwise win probabilities).


Demonstration-based data has also been widely used for learning: \citet{ouyang2022traininglanguagemodelsfollow} also use human-written texts for supervised fine-tuning of language models, while \citet{rajaraman2020fundamentallimitsimitationlearning} characterize minimax reward gaps of policies learned via expert demonstrations. Relatedly, prior work has evaluated generative models on their similarity to demonstrations. \citet{papineni-etal-2002-bleu} introduce BLEU, which measures agreement between machine-generated and human-demonstrated translations, \citet{heusel2018ganstrainedtimescaleupdate} study the Fréchet Inception Distance as a statistic to compare the feature distribution of generated v.s. real images, and \citet{mauve} establish finite-sample estimation-error bounds for divergence-based evaluation metrics.

The relative informativeness of demonstrations and comparisons has also been explored in reward learning. \citet{ibarz2018rewardlearninghumanpreferences} combine expert demonstrations and preferences over trajectory segments to learn reward functions, while \citet{jeon2020rewardrationalimplicitchoiceunifying} introduce a unified reward-rational choice framework for interpreting different forms of human feedback and explore adaptive feedback selection based on information gain. Our work shares the perspective that different feedback types convey information about a common underlying utility, but seeks worst-case
distortion and sample-complexity guarantees for evaluating fixed
generative models rather than learning rewards or policies.

Overall, while the discussed works study learning from human feedback, recovering preference-induced rankings, or evaluating similarity to demonstration data, we consider a distinct objective: evaluating generative models according to their underlying expected human utility. In particular, neither rankings induced by pairwise win probabilities nor similarity to reference distributions necessarily identify utility-maximizing models. Motivated by the existing literature on learning and evaluation from human data, we study the evaluation power and sample complexity via human-based demonstrations and pairwise comparisons.

\paragraph{Power and Limitations of Evaluation Data.}
A central question in learning from comparative data is whether the observed comparisons uniquely identify the underlying preference population. When distinct populations generate the
same distribution of observed feedback, collecting more data of that
form cannot resolve the ambiguity. For example,
\citet{chidambaram26a} show that binary comparisons can be insufficient
to recover latent preference heterogeneity, even with infinitely many
users when each provides only finitely many comparisons.
Limitations can also arise within a single individual:
\citet{flanigan2026internal} study how multiple, potentially conflicting
priorities can make local pairwise comparisons inadequate for capturing
preferences over decision rules. We set aside these sources of
complexity by fixing a single user and task with a scalar utility
function. Our goal is to understand the information available for
evaluation from each data type even in this simplified setting.

Rather than asking only whether latent preferences can be recovered,
\citet{gölz2025distortionaialignmentdoes} quantify the utility consequences
of preference aggregation through distortion. They compare alignment
methods under heterogeneous Bradley--Terry preferences, measuring the
ratio between the optimal achievable average utility and the average
utility of the learned policy. Our guarantee instead bounds the
selected model's excess utility loss relative to that of the better of
two fixed candidates. We study how the feedback type---demonstrations
or pairwise comparisons---affects the achievable distortion and sample
complexity for a single user's utility.

A separate line of work studies the power of i.i.d.\ reference samples
for evaluating distributional similarity, rather than human utility.
\citet{aiyer2026theoreticalframeworkstatisticalevaluability} introduce a
framework for statistical evaluability and analyze metrics such as
integral probability metrics (IPMs) and KL divergence from the reference
distribution to a candidate model. They establish approximation
guarantees for bounded IPMs and impossibility results for KL and
R\'enyi divergences without additional assumptions.
\citet{aiyer2026scale} further characterize the approximation limits of
IPM evaluation through scale-sensitive shattering.
Whereas these works take discrepancy from a reference distribution as
the evaluation objective, we use demonstrations as evidence about a
latent human utility and compare their evaluation power with that of
pairwise comparisons under the same utility-based objective.

\section{Problem Setup}
\label{sec:problem}
In this work, we consider a simplified setting of a fixed task for a fixed user. Let $\mathcal{T}$ be a finite space of complete text outputs, such as sentences, paragraphs, or articles, with size $|\mathcal T|=N$. A human or a judge has different utility across text outputs.  Let $u:\mathcal{T}\to [0,1]$  denote the judge's utility of each text. A model is a probability distribution over $\mathcal{T}$. The utility of a model $u(m):= \mathbb{E}_{t\sim m}[u(t)]$ is the expected utility.

Given two models $m_1,m_2$ and data of some type, an evaluator aims to evaluate which one has better utility. In this work, we consider two types of data:
\begin{itemize}[itemsep=1pt]
    \item \textbf{Demonstrations.} A demonstration datum is a text output generated by the judge themselves. $t\sim D_{u}^\beta$, where $D_{u}^\beta(t)\propto \exp(\beta u(t))$. This model can be viewed as a Luce choice model over the space of possible responses~\cite{luce1959individual}. The same exponential link underlies both data sources, placing them within a common latent-utility framework. A demonstration dataset of size $n$ is composed of $S_\mathrm{dem}^n:= \{t_1,\ldots,t_n\}$ with $t_1,\ldots,t_n \overset{\mathrm{i.i.d.}}{\sim} D_u^\beta$.
    \item \textbf{Pairwise comparisons.} A pairwise-comparison datum follows a Bradley--Terry model and consists of $(t^1,t^2,y)$, where $t^1\sim m_1$ and $t^2\sim m_2 $ are the two model responses, and the comparison outcome satisfies $y\sim \mathrm{Bernoulli}(\sigma(\beta(u(t^1)-u(t^2))))$. A comparison dataset of size $n$ is composed of $S_{\mathrm{comp}}^n:=
\left\{
\bigl(t_i^1,t_i^2,y_i\bigr)
\right\}_{i=1}^n$.
\end{itemize}
Here $\sigma(z)=(1+e^{-z})^{-1}$ and $\beta>0$ is the common
inverse-temperature parameter. We ignore human computational
and informational constraints for simplicity.

Given two candidate models $m_1,m_2\in\Delta(\mathcal T)$, and a dataset $S_\textsc{type}^n$ with $\textsc{type} \in\{\mathrm{dem},\mathrm{comp}\}$,  our goal is to design an evaluator $A$, which outputs a model
\[
 A(\{m_1,m_2\},S_\textsc{type}^n)
\in\{m_1,m_2\}
\]
that it believes to have a better utility. Building on the idea of approximation-based evaluation guarantees~\cite{benade2021preference,gölz2025distortionaialignmentdoes,aiyer2026theoreticalframeworkstatisticalevaluability}, we quantify evaluation power through a \emph{distortion parameter}. We define the excess loss of model $m$ as
\[
L_u(m):=\max_{t \in \mathcal{T}}u(t)- u(m)
\]

\begin{definition}[Distortion Parameter]
Fix $\beta>0$, $\kappa\ge1$, and a data type $\textsc{type}\in\{\mathrm{dem},\mathrm{comp}\}$. We say that this data type achieves distortion $\kappa$ if there are an evaluator $A$ and a sample budget $n=n(\beta,\kappa,\varepsilon,\delta)$ independent of $N$ such that, for every $\varepsilon,\delta\in(0,1)$, every finite $\mathcal T$, every pair $m_1,m_2\in\Delta(\mathcal T)$, and every utility $u:\mathcal T\to[0,1]$, the following holds with probability at least $1-\delta$ over $S_\textsc{type}^n$:
\begin{equation}
\label{eq:validity}
L_u(\widehat m)
\le
\kappa \cdot \min_{i\in\{1,2\}} L_u(m_i)
+\varepsilon
\end{equation}
where $\hat m = A(\{m_1,m_2\},S_\textsc{type}^n)$.

We define \emph{optimal distortion parameter} $\kappa_\textsc{type}^\star$ as the smallest achievable distortion parameter.  If no finite $\kappa$ satisfies this property, we set $\kappa_\textsc{type}^\star=\infty$.
\end{definition}

\section{Theoretical Results}
\label{sec:theory}
\subsection{Uniform Distortion of Data Types}
\label{sec:optimal_distortion}
We first study the \textit{optimal} distortion parameter for two types of evaluation data over all admissible response-text spaces: demonstrations and pairwise comparisons. We first show that evaluation through demonstrations admits no finite worst-case distortion guarantee uniformly over all finite text-space sizes $N$, so the optimal distortion $\kappa_\dem^\star$ is infinite. In contrast, the optimal distortion parameter $\kappa_\comp^\star$ for pairwise comparisons is a finite function of $\beta$. 
\begin{theorem}
\label{thm:optimal_distortion}
    Fix $\beta>0$. We have
    \[\kappa_{\mathrm{dem}}^\star=\infty, \quad \text{and} \quad \kappa_{\mathrm{comp}}^\star = \kappa_\beta^{\text{comp}}:=\frac{\beta}{2\tanh(\beta/2)}\]
\end{theorem}

For demonstrations, two utility functions can reverse the preferred model
while their sampling distributions differ only on two informative
responses. As $N$ grows, these responses become harder to observe,
forcing the sample complexity to grow with $N$.

For comparisons, the majority evaluator selects $m_1$ if its responses
win at least half the sampled comparisons, and $m_2$ otherwise.
It achieves distortion $\kb$ with a sample budget
independent of $N$. Below this threshold, distinct utility functions can
have the same average comparison outcome. Distinguishing them requires
repeated response identities, and the required sample size grows with
$N$. These statements follow from the sample-complexity bounds in
\Cref{thm:gen_sample_complexity,thm:comparative_sample_complexity};
\Cref{app:optimal-distortion-corollary} gives the short derivation of
\Cref{thm:optimal_distortion}.

Overall, these results establish a stark contrast between the two evaluation paradigms: evaluation from demonstrations admits no finite worst-case distortion guarantee uniformly over the text-space size, whereas comparative evaluation does achieve finite distortion.

\subsection{Sample Complexity}
\label{sec:sample-complexity}
Our second set of theoretical results concerns the sample complexity required to achieve a prescribed distortion level \(\kappa\) as a function of \(N\), \(\beta\), \(\varepsilon\), and \(\delta\), as defined below.
    Let $n_{\textsc{type}}^\star(N, \beta, \varepsilon, \delta, \kappa)$ denote the smallest sample size to achieve $\kappa$-distortion guarantee (\Cref{eq:validity}).    

The sample complexity of demonstrations grows roughly linearly with the text space size $N$:
\begin{theorem}[Sample Complexity of Demonstrations]
\label{thm:gen_sample_complexity}
Fix $\beta>0$, $N\geq3$, $\kappa\geq1$,
$\varepsilon\in(0,1)$, and $\delta\in(0,1/4]$.
Define $G=G(\beta,\kappa,\varepsilon)$ by
\[
G:=\max\left\{
\frac{1}{\beta^2\varepsilon^2},\;
e^{\beta(1-\varepsilon)/\kappa},\;
\frac{\kappa^2 e^{\beta(1-\varepsilon)/\kappa}}
{\beta^2(\kappa-1+\varepsilon)^2}
\right\}.
\]
There are universal constants $c,C>0$ such that
\begin{align*}
 cNG\log\frac1\delta
 &\leq n_{\mathrm{dem}}^\star(N,\beta,\varepsilon,\delta,\kappa)\leq CNG\log\frac{2N}{\delta}.
\end{align*}
\end{theorem}
To see why the sample complexity of demonstrations has a near linear dependence on the text space size $N$, observe that demonstrations spread data points across the entire response space, while the evaluation decision may depend on only two responses when the two candidate models each output a single response deterministically. The number of data points needed to observe the two useful responses is linear in $N$. We prove the nearly matching sample complexity upper bound using an evaluation algorithm that estimates the \emph{histogram} of the demonstrative data distribution, namely  the probability mass on each of the $N$ responses, up to small relative error (i.e.\ multiplicative error). These probability masses are sufficient for determining the utility winner.

The following theorem gives a characterization of the sample complexity of comparisons when $\kappa \ge \kappa_\beta^\comp$. This characterization is tight up to a constant factor. Consistent with \Cref{thm:optimal_distortion} and in contrast to \Cref{thm:gen_sample_complexity}, the sample complexity remains bounded as $N$ grows to infinity. When $\kappa < \kappa_\beta^\comp$, the sample complexity of comparisons grows with $N$ for sufficiently small additive $\varepsilon$:
\begin{theorem}[Sample Complexity of Comparisons]
\label{thm:comparative_sample_complexity}
Fix $\beta>0$, $N\geq3$, and
$\delta\in(0,1/4]$. Let
$\Lambda:=\log(1/\delta)$ and
\[
 B:=\frac{\Lambda}{\beta^2\varepsilon^2}
 +\min\left\{
 \frac{\Lambda}{\varepsilon^2},
 \frac{\sqrt{N\Lambda}+\Lambda}{\varepsilon}
 \right\}.
\]
\begin{enumerate}
    \item \label{item:comparison-1} For every finite $\kappa \geq \kappa_\beta^{\text{comp}}$ and $\varepsilon \in (0, \frac{1}{4}]$, $n_\text{comp}^\star (N, \beta, \varepsilon, \delta, \kappa) = \Theta(B)$, with universal implicit constants.
    \item \label{item:comparison-2} For every finite $\kappa\in[1,\kb)$, there exists
    $\varepsilon_0=\varepsilon_0(\beta,\kappa)>0$ such that, for every
    $0<\varepsilon\le\varepsilon_0$ and every $N\ge3$,
    \[
    c_\beta\left(
    \frac{\Lambda}{\varepsilon^2}
    +\sqrt{N\Lambda}
    \right)
    \leq n_{\mathrm{comp}}^\star
    \leq C_\beta\left(
    \frac{\Lambda}{\varepsilon^2}
    +\frac N\varepsilon
    \right).
    \]
\end{enumerate}
\end{theorem}
When $\kappa \ge \kappa_\beta^\comp$, the win rate of each model gives us sufficient information to achieve the desired distortion. The sample complexity needed to estimate the win rate does not grow with $N$. This is why the sample complexity remains bounded as $N \to \infty$ in \Cref{thm:comparative_sample_complexity}~(\ref{item:comparison-1}). When $\kappa < \kappa_\beta^\comp$, the overall win rate alone is insufficient to achieve the desired distortion. 
In hard instances, distinguishing which model is better requires observing individual responses repeatedly. Such repetitions lead to the $\sqrt N$ lower bound from the birthday paradox in \Cref{thm:comparative_sample_complexity}~(\ref{item:comparison-2}).

We summarize the evaluation algorithms we use to prove the sample complexity upper bounds 
in \Cref{tab:demonstration-evaluators,tab:comparative-evaluators}.
\Cref{app:demonstration-upper-bounds,app:comparative-upper-bounds,app:demonstration-lower-bounds,app:comparative-lower-bounds}
prove the individual bounds,
and \Cref{app:sample-complexity-proofs} combines them to prove
\Cref{thm:gen_sample_complexity,thm:comparative_sample_complexity}.

\subsection{Relative Sample Efficiency}
\label{sec:relative_sample_eff}
We now study when demonstrations are more sample efficient than comparisons, and vice versa.
Results from \Cref{sec:optimal_distortion,sec:sample-complexity} give an answer in the specific regime where the distortion bound $\kappa$ is at least $\kappa_\beta^\comp$ and the text space size $N$ grows to infinity. In this regime, the sample complexity of demonstrations grows arbitrarily large with $N$ while the sample complexity of comparisons stays bounded. Therefore, comparisons are more sample efficient in this regime.

We provide answers for more general parameter regimes in the following theorem:

\begin{theorem}
\label{thm:relative_sample_efficiency}
   In the following parameter regimes, we determine the advantage in sample complexity for one data type against the other:
\begin{enumerate}
    \item \label{item:1} If $N \to +\infty$ while other parameters are fixed: $\delta\in(0,1/4]$, $\beta >0$, $\kappa \geq 1$, and $\varepsilon \in (0, 1)$, then
    \[
    \frac{n_{\mathrm{comp}}^\star}{n_\mathrm{dem}^\star} \to 0.
    \]
    \item \label{item:2} If $\beta \to +\infty$ while other parameters are fixed: $N\geq3$, $\kappa\geq1$,
    $\varepsilon\in(0,1)$, and $\delta\in(0,1/4]$, then
    \[
    \frac{n_{\mathrm{comp}}^\star}{n_\mathrm{dem}^\star} \to 0.
    \]

    \item \label{item:3} Characterization in the $\kappa \ge \kappa_\beta^\comp$ regime. Define two functions $f_1,f_2:[0,+\infty) \to [0,+\infty)$ by
    \[
    f_1(z) = \frac{\sqrt z}{\log(2 + 1/z)}, \ \text{and}\ f_2(z) = \sqrt z + z.
    \]
    Set $f_1(0)=0$ by continuous extension. Both functions are continuous and increasing. Their ranges both span the entire interval $[0,+\infty)$. For every fixed $\delta\in (0,1/4]$, there exist positive constants $c_\delta,C_\delta$ such that for every integer $N\ge3$, $\beta > 0$, finite $\kappa \ge \kappa_\beta^\comp$, and $\varepsilon\in (0,1/4]$, we have
    \[
    c_\delta f_1\left(\frac N {M(\beta,\varepsilon)}\right) \le \frac{n_\dem^\star}{n_\comp^\star} \le C_\delta f_2\left(\frac N {M(\beta,\varepsilon)}\right),
    \]
    where
\[
M(\beta,\varepsilon)
:= 1 + 
\min\left\{
\beta^4\varepsilon^2,\,
\frac{1}{\varepsilon^2\log^2(1/\varepsilon)}
\right\}.
\]
    Consequently, along every admissible parameter sequence with $\delta$ fixed,
    \begin{align*}
    \frac{n_\dem^\star}{n_\comp^\star} \to 0 &\ \Longleftrightarrow\ \frac N {M(\beta,\varepsilon)} \to 0,\\
    \frac{n_\dem^\star}{n_\comp^\star} \to +\infty &\ \Longleftrightarrow\ \frac N {M(\beta,\varepsilon)} \to +\infty.
    \end{align*}

\end{enumerate}
\end{theorem}
We present the proof in \Cref{app:relative-efficiency}.

\Cref{item:1} of \Cref{thm:relative_sample_efficiency} shows that the sample complexity advantage of comparisons for large text space sizes $N$ extends beyond the $\kappa \ge \kappa_\beta^\comp$ regime. The advantage remains true for arbitrary $\kappa \ge 1$, strengthening what we know from \Cref{sec:optimal_distortion,sec:sample-complexity}. \Cref{item:2}  demonstrates that this advantage also holds in the large-$\beta$ regime. Therefore, as we take $N \to +\infty$ or $\beta \to +\infty$ while holding other parameters fixed, comparative evaluation becomes asymptotically more sample efficient.

When $\kappa \ge \kappa_\beta^\comp$, \Cref{item:3} gives a complete characterization of when each data type has a significant sample complexity advantage. The characterization is based on the precise relationship between $N$ and $M(\beta,\varepsilon)$. Demonstrations are more sample efficient when the text space size $N$ is small relative to $M(\beta,\varepsilon)$, whereas comparisons are more sample efficient when $N$ is large relative to $M(\beta,\varepsilon)$.

\section{An Alternative Setting: LLMs as Feedback Providers}

We now ask the same question in a different setting. Which form of feedback is more informative for selecting between two candidate models when the feedback provider is an LLM? In our theoretical analysis, a common latent utility function and inverse temperature determine both the distribution of demonstrations and the probabilities of pairwise judgments. Here, we elicit both forms of feedback directly from the same LLM. For each task, we ask the same LLM to generate demonstrations and to judge which of two candidate responses better meets the task criterion.

We study two tasks, \textit{length-based instruction following} and \textit{creativity}. For each task, we compare two prompting configurations of the same candidate model and vary the LLM that provides feedback. We examine how consistently demonstrations and comparisons distinguish the candidates across repeated trials as the sample size grows. On the length-based task, we can also check whether the resulting ordering agrees with the directly measurable word-count criterion.

\subsection{Methodology}
\label{methods}

\paragraph{Task and candidate models.}
We evaluate two candidate models on their ability to produce a story
of exactly five words (i.e. the \textit{length-based instruction following} task). Both candidates use
\textsc{Qwen2.5-1.5B-Instruct}. Model~1 is prompted to write a
five-word story, and Model~2 is prompted to write a three-word story.
We evaluate both against the same five-word target, preferring the
response whose word count is closer to five. We also study an
open-ended creativity task in Appendix~\ref{app:creativity}.

\paragraph{Feedback data.}
We use four LLMs as feedback providers:
\textsc{GPT-6-luna}, \textsc{GPT-4o-mini},
\textsc{Llama-3.1-8B-Instruct}, and \textsc{Llama-3.2-1B-Instruct}.
Each provides both types of feedback. To collect a demonstration,
we ask the feedback model to write a five-word story. To collect a
comparison, we sample one story from each candidate, present the two
stories in uniformly random order, and ask the feedback model which
is closer to five words. We also count the words in each candidate
response so that we can check the resulting model ordering
independently of the feedback model.

\paragraph{Evaluation algorithms.}
We choose two evaluators that can be applied directly to LLM feedback
without knowing the response-space size $N$ or the inverse temperature
$\beta$. For demonstrations, the average-likelihood evaluator requires
only the probabilities that the candidates assign to the observed
stories and, for fixed $\beta$, is sample-optimal up to constant
factors in its guaranteed distortion regime
(\Cref{thm:likelihood_eval,thm:gen_sample_complexity}).
For comparisons, the majority evaluator uses only the preference labels
and attains the optimal distortion achievable with a sample budget
independent of $N$ under our idealized comparison model
(\Cref{lem:majority-margin,thm:optimal_distortion}).

\begin{itemize}[itemsep=1pt]
    \item \textbf{Demonstration-based evaluation.}
    Given demonstrations $t_1,\ldots,t_m$, we select the candidate
    with the larger empirical average-likelihood score
    \[
        \widehat s_{\mathrm{dem}}(m_j)
        = \frac{1}{m}\sum_{i=1}^m m_j(t_i),
        \qquad j\in\{1,2\},
    \]
    where $m_j(t_i)$ is the probability that candidate $m_j$ assigns
    to the full demonstration $t_i$ under its own prompt.
    This evaluator requires only these probabilities and can be
    applied without knowing $N$ or $\beta$.

    \item \textbf{Comparative evaluation.}
    Given $m$ comparisons, let $y_i=1$ if the feedback model prefers
    the response from $m_1$ in comparison $i$, and $y_i=0$ otherwise.
    The majority evaluator selects $m_1$ if its empirical win rate
    \[
        \widehat w(m_1,m_2)=\frac{1}{m}\sum_{i=1}^m y_i
    \]
    is at least $1/2$, and selects $m_2$ otherwise.
\end{itemize}

\paragraph{Experimental protocol.}
For each feedback model, feedback type, and tested sample size
$m \in \{5,10,20,\ldots,100,200,\ldots,1000,2000,\ldots,10000\}$,
we run $1{,}000$ bootstrap trials. At each sample size, we report
the 2.5th and 97.5th percentiles of each candidate's
average-likelihood score or of Model~1's win rate across trials.
For demonstrations, disjoint score intervals provide evidence of
a consistent ordering. For comparisons, an interval entirely above
or below $1/2$ provides evidence of a consistent preference for
Model~1 or Model~2, respectively.

\subsection{Results}
We now present three key findings pertaining the relation between feedback quality and the relative effectiveness of the two feedback data types, via our results from the \textit{length-based instruction following task}. We defer our results on the \textit{creativity} task (which mirrors findings from the \textit{length-based} task) to Appendix~\ref{app:creativity}. To assess whether evaluation accurately reflects model ability over varying feedback judges, we fix  Model 1 to be the ``correctly" preferred model under our \textit{length-based instruction following} task. Specifically, the previously-mentioned prompts established a clear objective ranking, with Model 1's response closer to the five-word target in \(86.6\%\) of sampled pairs.

\subsubsection{High-quality feedback favors comparative data.}

\begin{figure}[H]
  \centering

  \begin{subfigure}[H]{0.48\linewidth}
    \centering
    \includegraphics[width=\linewidth]{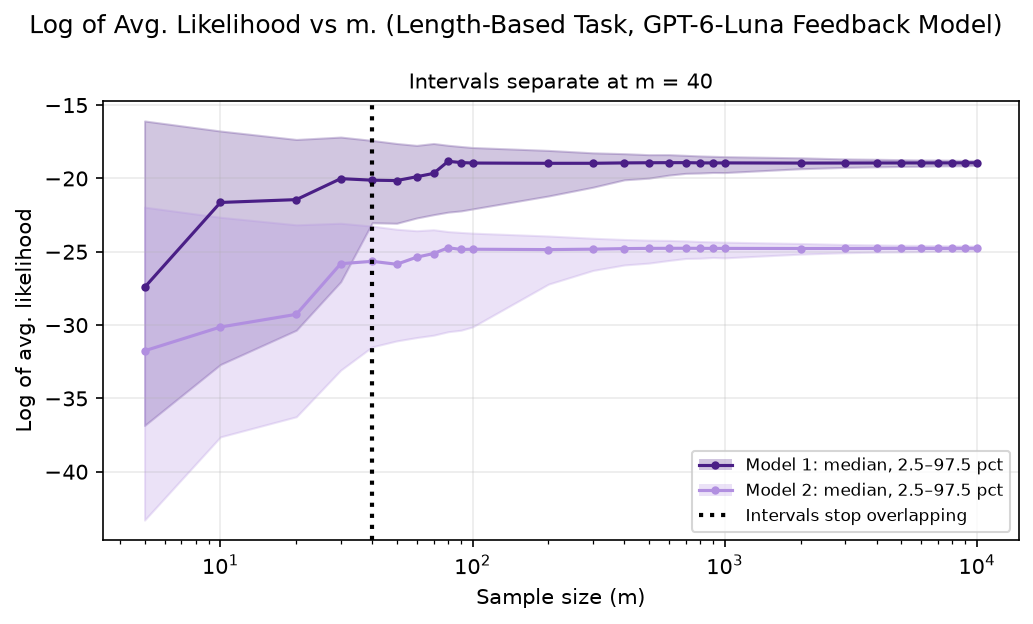}
    \caption{Demonstration-based model scores (log average
    likelihood). The intervals become disjoing at $40$ demonstrations.}
    \label{fig:length_demonstrations_gpt_6}
  \end{subfigure}\hfill
  \begin{subfigure}[H]{0.48\linewidth}
    \centering
     \includegraphics[width=\linewidth]{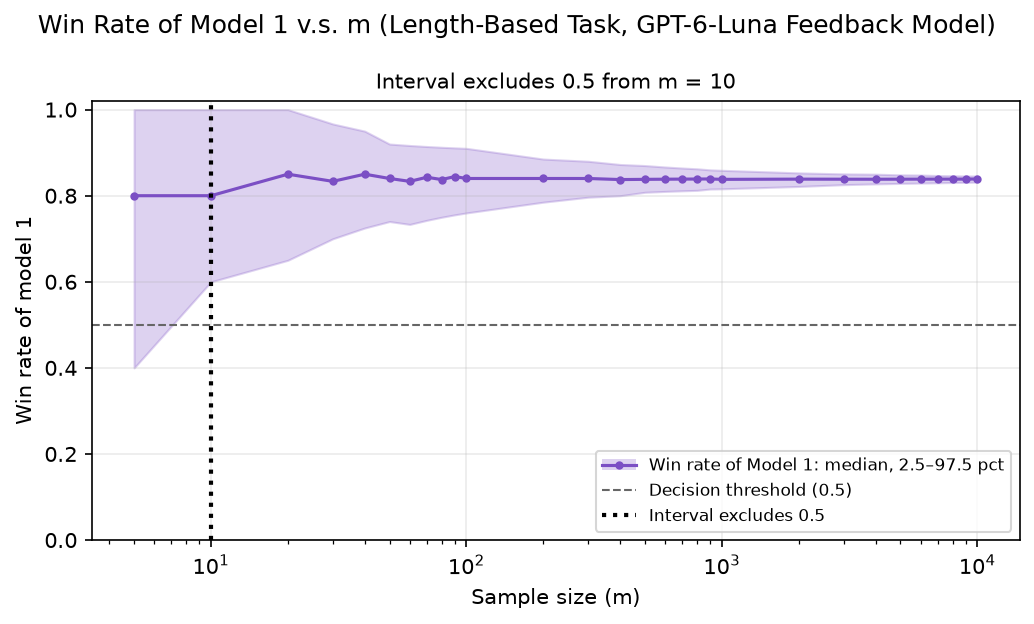}
    \caption{Empirical win rate of Model 1. The interval lies
    entirely above $1/2$ with just 10 comparisons.}
    \label{fig:length_comparasions_gpt_6}
  \end{subfigure}

  \caption{Evaluation results versus sample size for the
  length-based instruction-following task. Both candidates use
  \textsc{Qwen2.5-1.5B-Instruct}: Model 1 is prompted to generate
  five-word stories, while Model 2 is prompted to generate
  three-word stories. Both are evaluated against the five-word
  target. 
  \textsc{GPT-6-luna} generates demonstrations and provides
  pairwise judgments. Intervals show the
  $2.5$th--$97.5$th empirical percentiles across $1{,}000$ trials.}
  \label{fig:length_gpt_6}
\end{figure}

\Cref{fig:length_gpt_6} presents our results for evaluation under a high-quality feedback model, i.e. \textsc{GPT-6-Luna}. In \Cref{fig:length_demonstrations_gpt_6}, the model-score intervals first become disjoint, with a correct preference for Model 1, at the tested sample size of $m=40$. \Cref{fig:length_comparasions_gpt_6} then shows that the 2.5-97.5 percentile interval of the win-rate lies entirely above 1/2 at $m=10$, indicating a consistent preference for Model 1 across
repeated trials. Overall, feedback from \textsc{GPT-6-Luna}, correctly identifies Model 1 as the better with just \textbf{10 comparisons} versus \textbf{40 demonstrations}. Altogether, these results suggest that the benefit of comparative data can be observed under a high-quality feedback model like that of \textsc{GPT-6-Luna}, as relatively less comparative feedback points were needed to yield a correct and clear ordering for Model 1.

\paragraph{Evaluation Depends on Feedback Model. } The relative effectiveness of these two feedback types can also vary depending on the feedback model: we now present results for evaluation under feedback from a smaller-parameter model than that of \textsc{GPT-6-Luna}, i.e. \textsc{Llama-3.1-8B-Instruct}. 

\begin{figure}[H]
  \centering

  \begin{subfigure}[H]{0.48\linewidth}
    \centering
    \includegraphics[width=\linewidth]{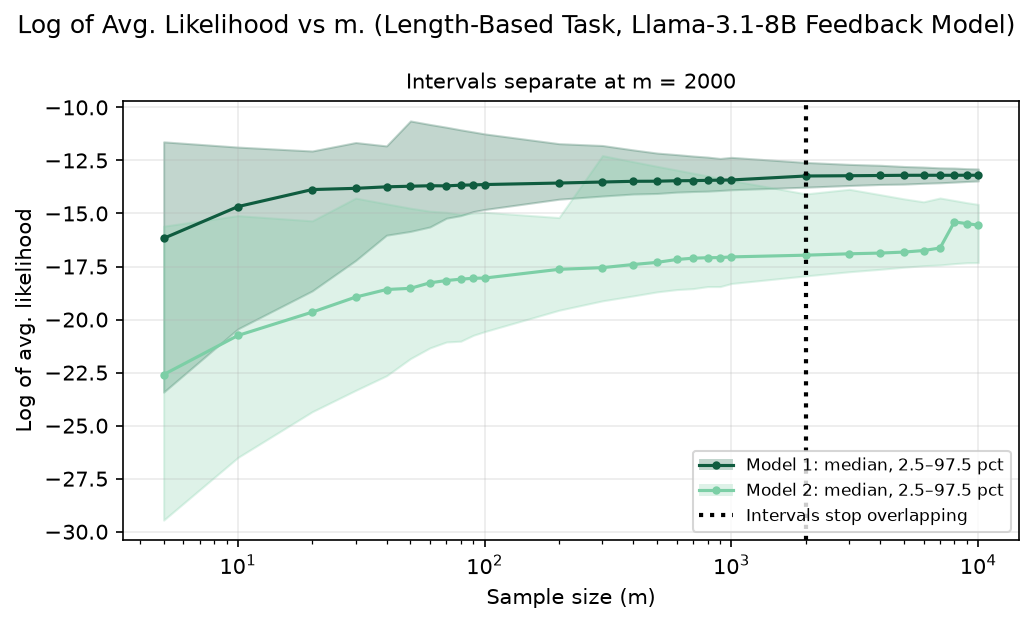}
    \caption{Demonstration-based model scores (log average
    likelihood). The intervals become disjoing at $2000$ demonstrations.}
    \label{fig:length_demonstrations_llama_8b}
  \end{subfigure}\hfill
  \begin{subfigure}[H]{0.48\linewidth}
    \centering
     \includegraphics[width=\linewidth]{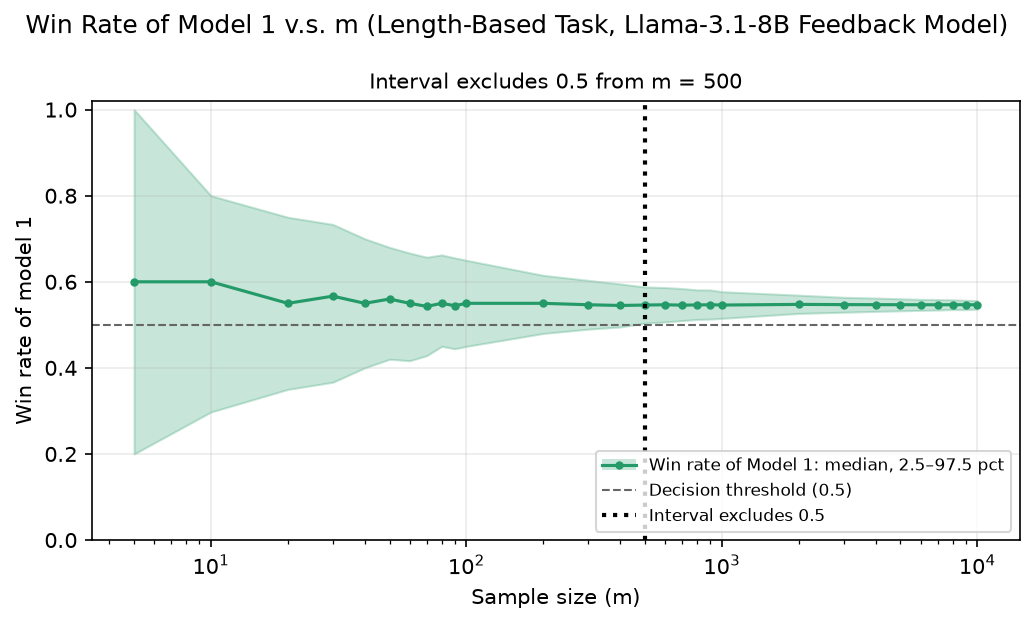}
    \caption{Empirical win rate of Model 1. The interval lies
    entirely above $1/2$ after 500 comparisons.}
    \label{fig:length_comparasions_llama_8b}
  \end{subfigure}

   \caption{Evaluation results versus sample size for the
  length-based instruction-following task as per \Cref{fig:length_gpt_6}, but utilizing \textsc{Llama-3.1-8B-Instruct} instead of \textsc{gpt-6-luna} as the feedback model.}
  \label{fig:length_llama_8b}
\end{figure}
We see that evaluation under \textsc{Llama-3.1-8B-Instruct} requires more feedback data across both types to provide a clear and correct ordering for Model 1. Specifically, in \Cref{fig:length_demonstrations_llama_8b}, the model-score intervals first become disjoint at $m=2000$. \Cref{fig:length_comparasions_llama_8b} shows that the 2.5th--97.5th percentile interval of the win rate lies entirely above \(1/2\) for \(m\geq 500\), consistently favoring Model 1. Overall, while the relative advantage of comparative data exists under feedback data from \textsc{Llama-3.1-8B}, as only \textbf{500} comparasions are required for a clear and correct ordering over models as compared to the \textbf{2000} demonstrations that are needed to produce the same results, we have that relatively \textit{more} data is required to produce this orderings as compared to a setting with \textsc{GPT-6-Luna} evaluation data.

\subsubsection{Low Quality Feedback can also lead to Incorrect Evaluations.}
The impact of varying feedback models on evaluation results and the relative efficacy of both feedback data types can also go beyond changing the relative efficiency of both data types while preserving the correctness of final evaluations. To illustrate this, we now present a setting in which both demonstration-based and comparative-based evaluation can yield clear, yet \textit{incorrect} model ordering than their counterparts, particularly when evaluation data is collected under limited-reasoning feedback models. 

\begin{figure}[H]
  \centering

  \begin{subfigure}[H]{0.48\linewidth}
    \centering
    \includegraphics[width=\linewidth]{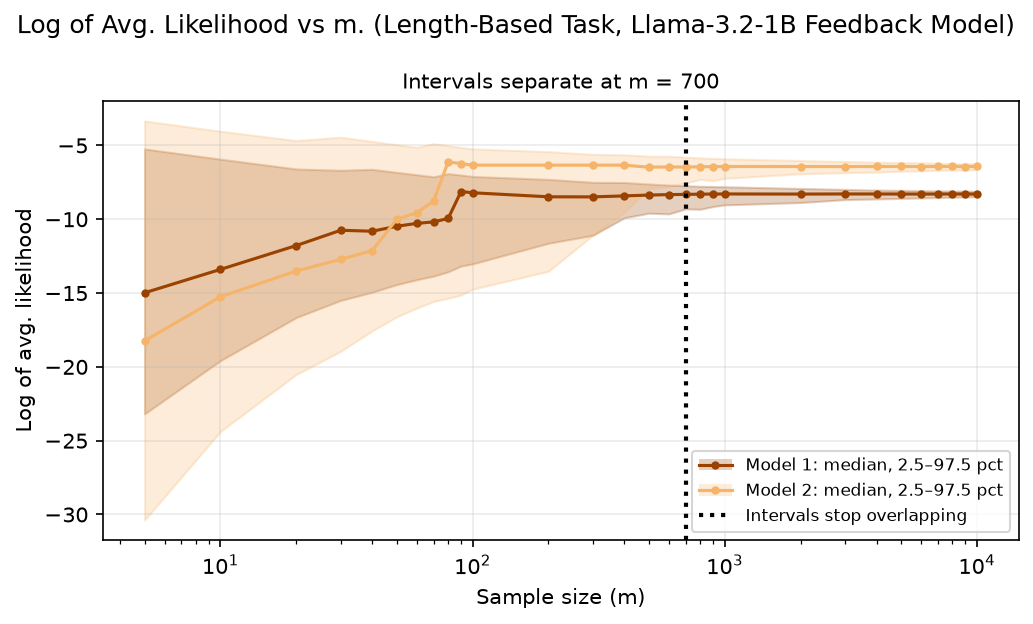}
   
 \caption{Demonstration-based model scores (log average
    likelihood). The intervals first become disjoint at $m=700$.}
    \label{fig:length_demonstrations_llama_1b}
  \end{subfigure}\hfill
  \begin{subfigure}[H]{0.48\linewidth}
    \centering
     \includegraphics[width=\linewidth]{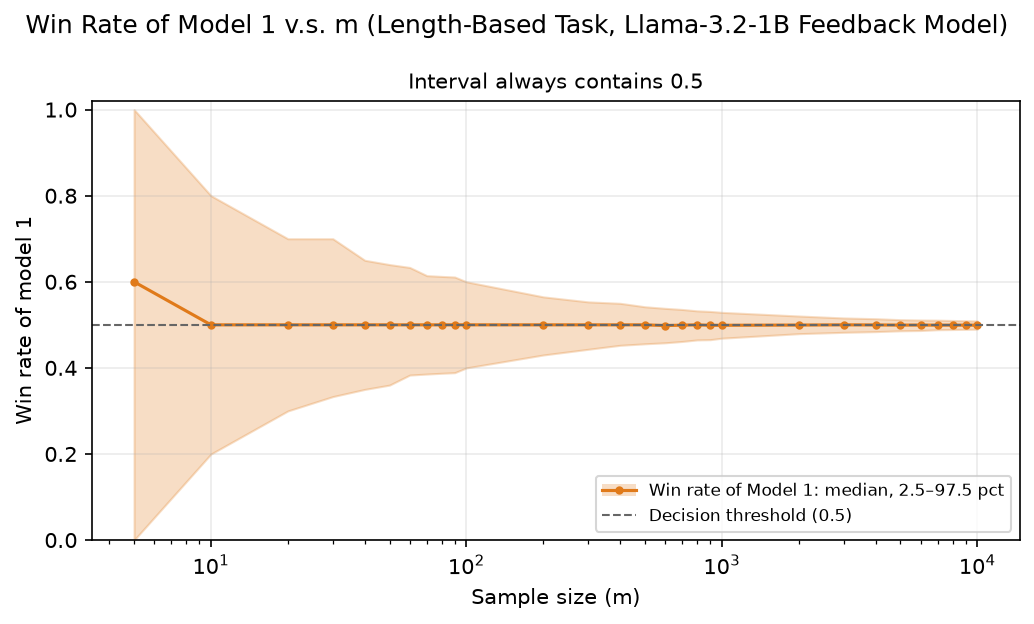}
    \caption{Empirical win rate of Model 1. The interval includes $1/2$ throughout the tested range.}

    \label{fig:length_comparasions_llama_1b}
  \end{subfigure}

  \caption{Evaluation results versus sample size for the
  length-based instruction-following task as per \Cref{fig:length_gpt_6}, but utilizing \textsc{Llama-3.2-1B-Instruct} instead of \textsc{gpt-6-luna} as the feedback model.}
  \label{fig:length_llama_1b}
\end{figure}

\paragraph{
Demonstration-based evaluation can yield a clearer, yet incorrect model ordering than comparative evaluation.} Via feedback from the small-parameter \textsc{LLama-3.2-1B-Instruct} feedback model, neither of the two evaluation methods recover the desired ordering. As shown in \Cref{fig:length_comparasions_llama_1b}, the  win rate
 percentile interval contains $1/2$
throughout the tested range. Thus, even with $10{,}000$ comparisons,
the comparative evaluator does not establish a clear preference,
despite the substantial reference preference for Model~1.  Furthermore, demonstration-based evaluation produces a different failure mode. In \Cref{fig:length_demonstrations_llama_1b}, the model-score intervals
first become disjoint at the tested sample size $m=700$. However, they
separate \textit{incorrectly} in favor of Model~2.

\begin{figure}[t]
  \centering

  \begin{subfigure}[H]{0.48\linewidth}
    \centering
    \includegraphics[width=\linewidth]{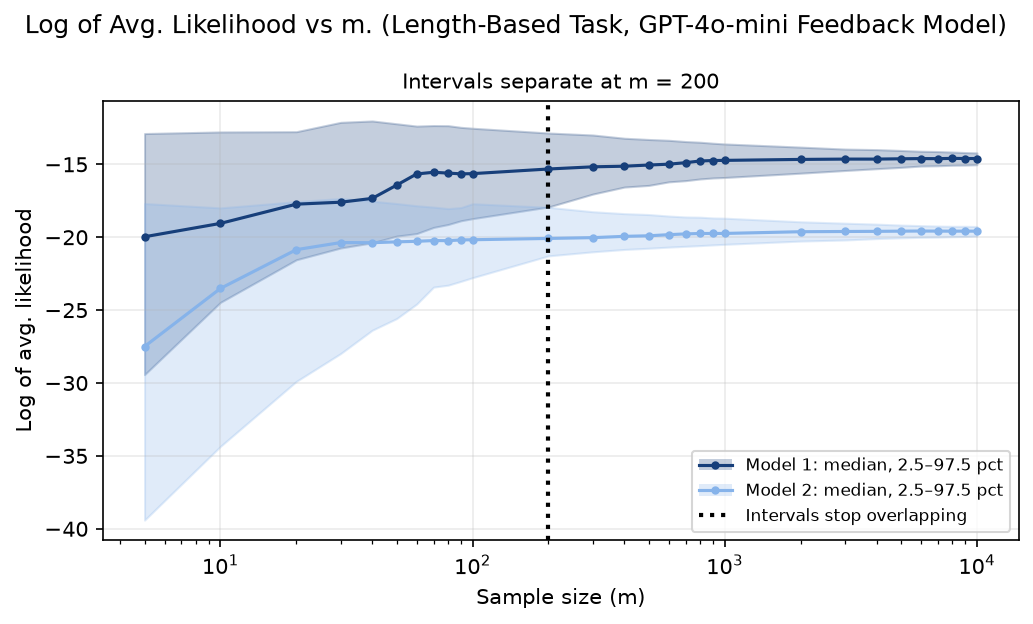}
   
 \caption{Demonstration-based model scores (log average
    likelihood). The intervals first become disjoint at $m=200$.}
    \label{fig:length_demonstrations_gpt_4o}
  \end{subfigure}\hfill
  \begin{subfigure}[H]{0.48\linewidth}
    \centering
     \includegraphics[width=\linewidth]{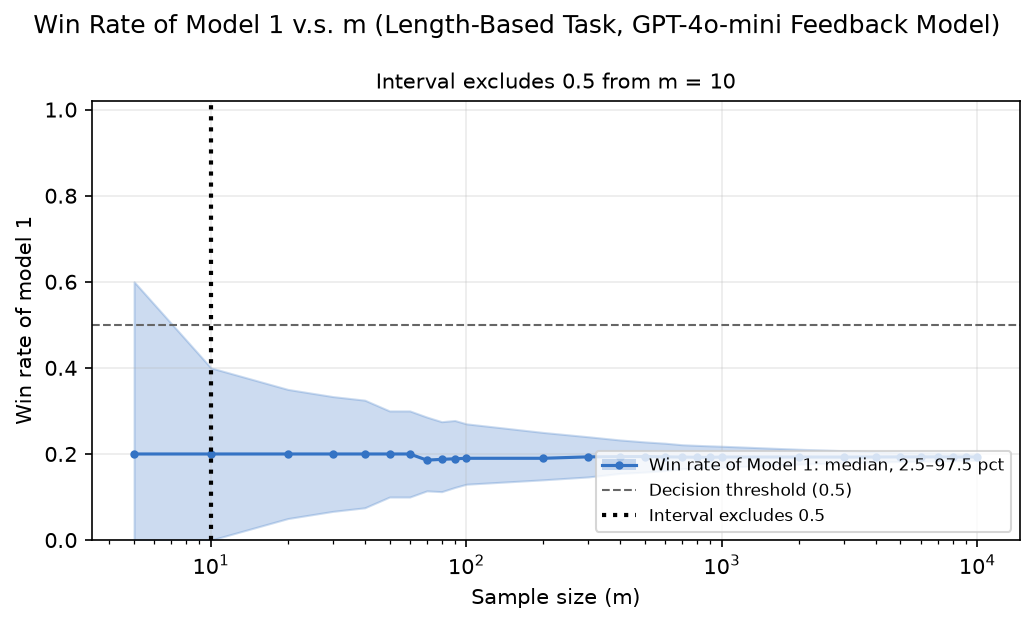}
    \caption{Empirical win rate of Model 1. The interval lies below $1/2$ at $m=10$ samples.}
    \label{fig:length_comparasions_gpt_4o}
  \end{subfigure}

  \caption{Evaluation results versus sample size for the
  length-based instruction-following task as per \Cref{fig:length_gpt_6}, but utilizing \textsc{gpt-4o-mini} instead of \textsc{gpt-6-luna} as the feedback model.}
  \label{fig:length_gpt_4o}
\end{figure}

\paragraph{\textit{Comparative}-based evaluation can \textit{also} yield a clearer, yet incorrect model ordering than demonstrative evaluation.}{ With feedback instead from \textsc{gpt-4o-mini}, demonstration-based evaluation again recovers the correct ordering on the length-constrained generation task, ranking Model~1 above Model~2. As shown in \Cref{fig:length_demonstrations_gpt_4o}, the empirical percentile interval of the model scores separate in favor of correct model, Model 1, at $m=200$ samples. However, comparative-based evaluation produces a similar failure mode to what was observed previously under the \textsc{LLama-3.2-1B-Instruct} model: namely, while win-rate interval becomes distinct from the equal-preference baseline of 1/2 at $m=10$ samples via comparative feedback from  \textsc{gpt-4o-mini}, we see that the win-rate ultimately converges to $\approx20\%$, hence yielding an incorrect preference for Model 2. }

These two examples under the length-constrained evaluation task distinguish the \emph{strength} of an empirical
evaluation signal from its agreement with the intended evaluation
criterion. Via feedback from \textsc{Llama-3.2-1B-Instruct}, comparative feedback provides little aggregate preference,
whereas demonstration-based feedback yields a statistically clear
ordering; yet the latter favors the model that performs worse
under the directly measurable word-count objective. This ordering is flipped via feedback from \textsc{gpt-4o-mini}, in which demonstration-based feedback yields a statistically clear
and correct ordering, yet comparative feedback yields an objectively \textit{incorrect} ordering.

This behavior also highlights a practical distinction from our
idealized theoretical setting. Theoretically, the evaluation objective
and the feedback-generating distributions are linked through the same
latent utility function. Here, because the word-count objective can be
measured independently of the feedback model, we can directly observe
that a more decisive empirical signal need not correspond to the
reference ordering. Thus, when feedback quality is poor, sample efficiency alone does not determine the quality of the
resulting model selection.

\subsection{Summary of Experiments}
\label{sec:conclusion_experiments}
Our experiments overall illustrate three patterns:
\begin{enumerate}
    \item \textbf{Comparative feedback can yield a clearer
ordering with fewer samples.} Under feedback from \textsc{GPT-6-Luna}, just ten comparisons provide evidence of a consistent and correct preference, whereas 40 demonstrations are needed to provide the same evidence.
    \item \textbf{The usefulness of feedback is model-dependent. } Feedback from \textsc{GPT-6-Luna} is generally more efficient than smaller-parameter modes: 500 comparisons, and separately 2000 demonstrations, provide evidence of a consistent and correct preference under feedback data from \textsc{Llama-3.1-8B-Instruct}.
\item \textbf{A clearer evaluation signal need not recover
the intended ordering.} Both data types can yield incorrect orderings. Under \textsc{Llama-3.2-1B-Instruct} data, the demonstration-based score intervals first become disjoint at 700 samples but favor Model 2. Conversely, under \textsc{GPT-4o-mini} feedback data, $m \geq 10$ comparisons lead to an incorrect preference for Model 2.
\end{enumerate}
These results show that evaluation quality can reverse
across tasks and feedback models: comparisons may
fail to reveal a clear preference even when demonstrations distinguish candidates, while low-quality feedback can induce incorrect orderings. This highlights
the need to consider feedback-provider capabilities
alongside the statistical guarantees of the idealized
model.

\subsection*{AI Use Statement}
In this work, we did not use generative AI tools to develop our theoretical model in \Cref{sec:problem}. We did use generative AI assistance to provide critical ingredients for stronger mathematical claims, especially in obtaining tighter sample complexity bounds. We did not use generative AI tools in designing the methodology of our experiments: however, we did use generative AI tools to implement the predefined algorithms and collected pre-defined metrics. We did not use generative AI tools to interpret results. We did use generative AI tools to edit this paper for readability. 

\bibliography{references}

@book{luce1959individual,
  author    = {Luce, R. Duncan},
  title     = {Individual Choice Behavior: A Theoretical Analysis},
  publisher = {John Wiley \& Sons},
  address   = {New York},
  year      = {1959}
}

@misc{heusel2018ganstrainedtimescaleupdate,
      title={GANs Trained by a Two Time-Scale Update Rule Converge to a Local Nash Equilibrium}, 
      author={Martin Heusel and Hubert Ramsauer and Thomas Unterthiner and Bernhard Nessler and Sepp Hochreiter},
      year={2018},
      eprint={1706.08500},
      archivePrefix={arXiv},
      primaryClass={cs.LG},
      url={https://arxiv.org/abs/1706.08500}, 
}

@inproceedings{papineni-etal-2002-bleu,
    title = "{B}leu: a Method for Automatic Evaluation of Machine Translation",
    author = "Papineni, Kishore  and
      Roukos, Salim  and
      Ward, Todd  and
      Zhu, Wei-Jing",
    editor = "Isabelle, Pierre  and
      Charniak, Eugene  and
      Lin, Dekang",
    booktitle = "Proceedings of the 40th Annual Meeting of the {A}ssociation for {C}omputational {L}inguistics",
    month = jul,
    year = "2002",
    address = "Philadelphia, Pennsylvania, USA",
    publisher = "Association for Computational Linguistics",
    url = "https://aclanthology.org/P02-1040/",
    doi = "10.3115/1073083.1073135",
    pages = "311--318"
}

@article{mauve,
  author  = {Krishna Pillutla and Lang Liu and John Thickstun and Sean Welleck and Swabha Swayamdipta and Rowan Zellers and Sewoong Oh and Yejin Choi and Zaid Harchaoui},
  title   = {MAUVE Scores for Generative Models: Theory and Practice},
  journal = {Journal of Machine Learning Research},
  year    = {2023},
  volume  = {24},
  number  = {356},
  pages   = {1--92},
  url     = {http://jmlr.org/papers/v24/23-0023.html}
}

@article{benade2021preference,
  title={Preference elicitation for participatory budgeting},
  author={Benade, Gerdus and Nath, Swaprava and Procaccia, Ariel D and Shah, Nisarg},
  journal={Management Science},
  volume={67},
  number={5},
  pages={2813--2827},
  year={2021},
  publisher={INFORMS}
}

@InProceedings{chidambaram26a,
  title = 	 { Direct Preference Optimization with Unobserved Preference Heterogeneity: The Necessity of Ternary Preferences },
  author =       {Chidambaram, Keertana and Seetharaman, Karthik Vinay and Syrgkanis, Vasilis},
  booktitle = 	 {Proceedings of The 29th International Conference on Artificial Intelligence and Statistics},
  pages = 	 {4555--4563},
  year = 	 {2026},
  editor = 	 {Khan, Emtiyaz and Li, Yingzhen and Solin, Arno and Ramdas, Aaditya},
  volume = 	 {300},
  series = 	 {Proceedings of Machine Learning Research},
  month = 	 {02--05 May},
  publisher =    {PMLR},
  url = 	 {https://proceedings.mlr.press/v300/chidambaram26a.html}
}

@misc{donahue2026impactsaggregationmodeldiversity,
      title={Impacts of Aggregation on Model Diversity and Consumer Utility}, 
      author={Kate Donahue and Manish Raghavan},
      year={2026},
      eprint={2602.23293},
      archivePrefix={arXiv},
      primaryClass={cs.GT},
      url={https://arxiv.org/abs/2602.23293}, 
}

@misc{hays2026strategiccandidacygenerativeai,
      title={Strategic Candidacy in Generative AI Arenas}, 
      author={Chris Hays and Rachel Li and Bailey Flanigan and Manish Raghavan},
      year={2026},
      eprint={2603.26891},
      archivePrefix={arXiv},
      primaryClass={cs.LG},
      url={https://arxiv.org/abs/2603.26891}, 
}

@misc{gölz2025distortionaialignmentdoes,
      title={Distortion of AI Alignment: Does Preference Optimization Optimize for Preferences?}, 
      author={Paul Gölz and Nika Haghtalab and Kunhe Yang},
      year={2025},
      eprint={2505.23749},
      archivePrefix={arXiv},
      primaryClass={cs.LG},
      url={https://arxiv.org/abs/2505.23749}, 
}

@misc{aiyer2026theoreticalframeworkstatisticalevaluability,
      title={A Theoretical Framework for Statistical Evaluability of Generative Models}, 
      author={Shashaank Aiyer and Yishay Mansour and Shay Moran and Han Shao},
      year={2026},
      eprint={2604.05324},
      archivePrefix={arXiv},
      primaryClass={cs.LG},
      url={https://arxiv.org/abs/2604.05324}, 
}

@misc{chiang2024chatbotarenaopenplatform,
      title={Chatbot Arena: An Open Platform for Evaluating LLMs by Human Preference}, 
      author={Wei-Lin Chiang and Lianmin Zheng and Ying Sheng and Anastasios Nikolas Angelopoulos and Tianle Li and Dacheng Li and Hao Zhang and Banghua Zhu and Michael Jordan and Joseph E. Gonzalez and Ion Stoica},
      year={2024},
      eprint={2403.04132},
      archivePrefix={arXiv},
      primaryClass={cs.AI},
      url={https://arxiv.org/abs/2403.04132}, 
}

@inproceedings{pukdee2026preference,
  author    = {Pukdee, Rattana and Balcan, Maria Florina and Ravikumar, Pradeep},
  title     = {What Does Preference Learning Recover from Pairwise Comparison Data?},
  booktitle = {Proceedings of the 43rd International Conference on Machine Learning},
  series    = {Proceedings of Machine Learning Research},
  volume    = {306},
  pages     = {100021--100050},
  year      = {2026},
  publisher = {PMLR},
  url       = {https://proceedings.mlr.press/v306/pukdee26a.html}
}

@inproceedings{haghtalab2026pluralistic,
  author    = {Haghtalab, Nika and Procaccia, Ariel D. and Shao, Han and Wang, Serena Lutong and Yang, Kunhe},
  title     = {Pluralistic Leaderboards},
  booktitle = {Proceedings of the 43rd International Conference on Machine Learning},
  series    = {Proceedings of Machine Learning Research},
  volume    = {306},
  pages     = {39356--39375},
  year      = {2026},
  publisher = {PMLR},
  url       = {https://proceedings.mlr.press/v306/haghtalab26a.html}
}

@inproceedings{khalaf2026robust,
  author    = {Khalaf, Hadi and Wang, Serena Lutong and Halpern, Daniel and Shapira, Itai and Calmon, Flavio and Procaccia, Ariel D.},
  title     = {Robust {AI} Evaluation through Maximal Lotteries},
  booktitle = {Proceedings of the 43rd International Conference on Machine Learning},
  series    = {Proceedings of Machine Learning Research},
  volume    = {306},
  pages     = {56796--56827},
  year      = {2026},
  publisher = {PMLR},
  url       = {https://proceedings.mlr.press/v306/khalaf26a.html}
}

@article{flanigan2026internal,
  title={Internal Pluralism and the Limits of Pairwise Comparisons},
  author={Flanigan, Bailey and Si, Michelle},
  journal={arXiv preprint arXiv:2607.02672},
  year={2026}
}

@misc{ibarz2018rewardlearninghumanpreferences,
      title={Reward learning from human preferences and demonstrations in Atari}, 
      author={Borja Ibarz and Jan Leike and Tobias Pohlen and Geoffrey Irving and Shane Legg and Dario Amodei},
      year={2018},
      eprint={1811.06521},
      archivePrefix={arXiv},
      primaryClass={cs.LG},
      url={https://arxiv.org/abs/1811.06521}, 
}

@misc{shah2016simplerobustoptimalranking,
      title={Simple, Robust and Optimal Ranking from Pairwise Comparisons}, 
      author={Nihar B. Shah and Martin J. Wainwright},
      year={2016},
      eprint={1512.08949},
      archivePrefix={arXiv},
      primaryClass={cs.LG},
      url={https://arxiv.org/abs/1512.08949}, 
}

@misc{ouyang2022traininglanguagemodelsfollow,
      title={Training language models to follow instructions with human feedback}, 
      author={Long Ouyang and Jeff Wu and Xu Jiang and Diogo Almeida and Carroll L. Wainwright and Pamela Mishkin and Chong Zhang and Sandhini Agarwal and Katarina Slama and Alex Ray and John Schulman and Jacob Hilton and Fraser Kelton and Luke Miller and Maddie Simens and Amanda Askell and Peter Welinder and Paul Christiano and Jan Leike and Ryan Lowe},
      year={2022},
      eprint={2203.02155},
      archivePrefix={arXiv},
      primaryClass={cs.CL},
      url={https://arxiv.org/abs/2203.02155}, 
}

@misc{pukdee2026rewardlearningbestofnpreference,
      title={Reward Learning from Best-of-$N$ Preference Data: Targets, Tradeoffs, and Design Principles}, 
      author={Rattana Pukdee and Maria-Florina Balcan and Pradeep Ravikumar},
      year={2026},
      eprint={2605.30619},
      archivePrefix={arXiv},
      primaryClass={stat.ML},
      url={https://arxiv.org/abs/2605.30619}, 
}

@misc{oh2014learningmixedmultinomiallogit,
      title={Learning Mixed Multinomial Logit Model from Ordinal Data}, 
      author={Sewoong Oh and Devavrat Shah},
      year={2014},
      eprint={1411.0073},
      archivePrefix={arXiv},
      primaryClass={stat.ML},
      url={https://arxiv.org/abs/1411.0073}, 
}

@InProceedings{pmlr-v48-zhaob16,
  title = 	 {Learning Mixtures of Plackett-Luce Models},
  author = 	 {Zhao, Zhibing and Piech, Peter and Xia, Lirong},
  booktitle = 	 {Proceedings of The 33rd International Conference on Machine Learning},
  pages = 	 {2906--2914},
  year = 	 {2016},
  editor = 	 {Balcan, Maria Florina and Weinberger, Kilian Q.},
  volume = 	 {48},
  series = 	 {Proceedings of Machine Learning Research},
  address = 	 {New York, New York, USA},
  month = 	 {20--22 Jun},
  publisher =    {PMLR},
  url = 	 {https://proceedings.mlr.press/v48/zhaob16.html}
}

@InProceedings{tatli24a,
  title = 	 {Learning Populations of Preferences via Pairwise Comparison Queries},
  author =       {Tatli, Gokcan and Chen, Yi and Korlakai Vinayak, Ramya},
  booktitle = 	 {Proceedings of The 27th International Conference on Artificial Intelligence and Statistics},
  pages = 	 {1720--1728},
  year = 	 {2024},
  editor = 	 {Dasgupta, Sanjoy and Mandt, Stephan and Li, Yingzhen},
  volume = 	 {238},
  series = 	 {Proceedings of Machine Learning Research},
  month = 	 {02--04 May},
  publisher =    {PMLR},
  url = 	 {https://proceedings.mlr.press/v238/tatli24a.html}
}

@misc{jeon2020rewardrationalimplicitchoiceunifying,
      title={Reward-rational (implicit) choice: A unifying formalism for reward learning}, 
      author={Hong Jun Jeon and Smitha Milli and Anca D. Dragan},
      year={2020},
      eprint={2002.04833},
      archivePrefix={arXiv},
      primaryClass={cs.LG},
      url={https://arxiv.org/abs/2002.04833}, 
}

@misc{rajaraman2020fundamentallimitsimitationlearning,
      title={Toward the Fundamental Limits of Imitation Learning}, 
      author={Nived Rajaraman and Lin F. Yang and Jiantao Jiao and Kannan Ramachandran},
      year={2020},
      eprint={2009.05990},
      archivePrefix={arXiv},
      primaryClass={cs.LG},
      url={https://arxiv.org/abs/2009.05990}, 
}

@misc{aiyer2026scale,
  author        = {Aiyer, Shashaank and Mansour, Yishay and Moran, Shay and Shao, Han and Waknine, Tom},
  title         = {Scale-Sensitive Shattering: Learnability and Evaluability at Optimal Scale},
  year          = {2026},
  eprint        = {2605.13684},
  archivePrefix = {arXiv},
  note          = {arXiv preprint arXiv:2605.13684},
  doi           = {10.48550/arXiv.2605.13684},
  url           = {https://arxiv.org/abs/2605.13684}
}
\clearpage
\appendix


\section{Evaluation Algorithms}
\label{app:evaluators}

Demonstrations reveal how often individual responses are generated,
whereas comparisons reveal preferences between sampled responses. This
appendix describes how evaluators use these two forms of information,
starting with the model and evaluation criterion and then defining the
algorithms and their sample-complexity guarantees.
\Cref{app:demonstration-upper-bounds,app:comparative-upper-bounds}
establish sufficient sample sizes for demonstrations and comparisons,
respectively. \Cref{app:demonstration-lower-bounds,app:comparative-lower-bounds}
prove corresponding limits that apply to every evaluator. \Cref{app:main-proofs} combines the bounds to characterize
sample complexity, uniform distortion, and relative sample efficiency.

\subsection{Model and notation}
\label{app:evaluation-setup}

Let $\mathcal T$ be a finite response space with $N$ elements, and let
$m_1,m_2$ be two known probability distributions on $\mathcal T$.
An unknown utility function $u:\mathcal T\to[0,1]$ measures the quality
of each response. It is convenient to work with the normalized loss
\[
 x(t)=\max_{s\in\mathcal T}u(s)-u(t),\qquad
 L_j=L_u(m_j)=\sum_{t\in\mathcal T}m_j(t)x(t).
\]
Thus $x(t)\in[0,1]$, $\min_t x(t)=0$, and smaller $L_j$ means better
expected utility. Adding a constant to every utility changes neither
the losses nor the observation distributions. In the proofs, we therefore
also use normalized utilities $u(t)=-x(t)\in[-1,0]$ with maximum zero;
adding one gives an admissible $[0,1]$-valued utility.

For an inverse-temperature parameter $\beta>0$, the two observation
models are as follows:
\begin{itemize}
\item A \emph{demonstration} is a response $t$ drawn from
\[
 D_u^\beta(t)=D_x(t)=\frac{e^{-\beta x(t)}}{\sum_{s\in\mathcal T}e^{-\beta x(s)}}.
\]
\item A \emph{comparison} is a triple $(t^1,t^2,y)$. The responses
$t^1\sim m_1$ and $t^2\sim m_2$ are independent, and
\[
 \Pr(y=1\mid t^1,t^2)=\sigma\bigl(\beta[x(t^2)-x(t^1)]\bigr),
 \qquad \sigma(z)=\frac{1}{1+e^{-z}}.
\]
The label $y=1$ records a preference for the first response.
\end{itemize}
Observations are independent within each dataset. Larger $\beta$
concentrates demonstrations on lower-loss responses and makes
comparisons more likely to prefer the lower-loss response.

Given $n$ observations of one type, an evaluator selects
$\widehat m\in\{m_1,m_2\}$. For distortion $\kappa\ge1$, additive
error $\varepsilon\in(0,1)$, and failure probability $\delta\in(0,1)$,
the required guarantee is
\begin{equation}
\label{eq:appendix-evaluation-goal}
 \Pr\!\left\{L_u(\widehat m)
       \le\kappa\min\{L_1,L_2\}+\varepsilon\right\}\ge1-\delta.
\end{equation}
The guarantee must hold for every pair of candidate distributions and
every admissible utility. The smallest sufficient sample size is
$n_{\mathrm{dem}}^\star(N,\beta,\varepsilon,\delta,\kappa)$ for
demonstrations and $n_{\mathrm{comp}}^\star(N,\beta,\varepsilon,\delta,\kappa)$
for comparisons. A distortion is achievable \emph{uniformly in $N$}
if a sufficient sample size can be chosen independently of $N$.
When $L_2>\kappa L_1+\varepsilon$, only $m_1$ satisfies the loss
criterion; we call this a \emph{forced choice} of $m_1$. The definition
for $m_2$ is symmetric. When neither inequality holds, either output
satisfies the criterion. In particular, $\kappa=1$ gives an additive
error guarantee.

All evaluators have access to the candidate distributions $m_1,m_2$ and the
observations, but not to $u$ or $x$. Parameters such as
$\beta,\kappa,\varepsilon,\delta$ are supplied when their definitions
require them. Ties are resolved by a rule fixed in advance. The results
concern sample complexity; optimization over hypothetical loss vectors
is permitted without a claim of computational efficiency.

All logarithms are natural. For a function $f$ on $\mathcal T$,
$\mathbb E_m f=\sum_t m(t)f(t)$; for a vector $v$,
$\|v\|_\infty=\max_t|v_t|$ and
$\|v\|_2=(\sum_t v_t^2)^{1/2}$. We use $\mathbf1\{E\}$ for the
indicator of an event $E$ and $\delta_t$ for a point mass at $t$.
The notation $\operatorname{Ber}(p)$, $\operatorname{Bin}(n,p)$,
$\operatorname{Pois}(\lambda)$, and $\operatorname{Unif}(S)$ denotes,
respectively, Bernoulli, binomial, Poisson, and uniform distributions.

For probability distributions $P,Q$ on a finite set, we use total
variation distance, relative entropy, squared Hellinger distance, and
affinity:
\[
\begin{aligned}
 \operatorname{TV}(P,Q)&=\frac12\sum_t|P(t)-Q(t)|,
 &D_{\mathrm{KL}}(P\Vert Q)&=\sum_tP(t)\log\frac{P(t)}{Q(t)},\\
 H^2(P,Q)&=\sum_t(\sqrt{P(t)}-\sqrt{Q(t)})^2,
 &\rho(P,Q)&=\sum_t\sqrt{P(t)Q(t)}=1-\frac12H^2(P,Q).
\end{aligned}
\]
Total variation measures the largest difference in the probability of
an event. Hellinger distance and affinity describe overlap between
distributions; affinity multiplies for independent samples. In relative
entropy, a zero numerator contributes zero, and a positive numerator
with zero denominator contributes $+\infty$. We also write
$\operatorname{KL}$ for $D_{\mathrm{KL}}$ and
$\operatorname{kl}(p,q)$ for the relative entropy between Bernoulli
distributions with success probabilities $p,q$. The notation
$P^{\otimes n}$ denotes the distribution of $n$ independent draws from $P$.

We write $\Lambda=\log(1/\delta)$ and
$\kb=\beta/[2\tanh(\beta/2)]$ for the comparative distortion
threshold in \Cref{thm:optimal_distortion}. Constants $c,C>0$ are universal unless
a subscript specifies the parameters on which they may depend, and
may change between displays. The notation $f\asymp g$ denotes upper
and lower bounds by positive universal constant multiples;
$f\asymp_\delta g$ allows the constants to depend on $\delta$.

\subsection{Overview of sample guarantees}
\label{sec:evaluator-differences}

\Cref{tab:demonstration-evaluators,tab:comparative-evaluators} summarize
the sample bounds and the results establishing them. Empirical likelihood
and majority are the evaluators used in the experiments. The remaining
algorithms improve sample complexity or cover additional parameter
regimes. Their definitions and underlying ideas appear in
\Cref{app:demonstration-evaluators,app:comparative-evaluators}.

In both tables, assume $N\ge3$ and $0<\delta\le1/4$. We use
\begin{equation}
\label{eq:demonstration-rate-factor}
\begin{aligned}
 G&=\max\left\{\frac{1}{\beta^2\varepsilon^2},\;
 e^{\beta(1-\varepsilon)/\kappa},\;
 \frac{\kappa^2e^{\beta(1-\varepsilon)/\kappa}}
 {\beta^2(\kappa-1+\varepsilon)^2}\right\},\\
 A&=\max\{1,(\beta\varepsilon)^{-2}\},\qquad
 J=\log\bigl(2\min\{N,\varepsilon^{-1}\}\bigr).
\end{aligned}
\end{equation}
Here $G$ is the factor in \Cref{thm:gen_sample_complexity}.
Sample bounds suppress universal constant factors unless a parameter
dependence is indicated explicitly.

\begin{table}[htbp]
\centering
\small
\renewcommand{\arraystretch}{1.2}
\caption{Demonstration evaluators and their sample-complexity guarantees.
The final column identifies the theorem establishing each upper bound.}
\label{tab:demonstration-evaluators}
\begin{tabularx}{\linewidth}{@{}>{\raggedright\arraybackslash}p{0.24\linewidth}>{\raggedright\arraybackslash}p{0.23\linewidth}>{\raggedright\arraybackslash}X >{\raggedright\arraybackslash}p{0.17\linewidth}@{}}
\toprule
Evaluator & Parameter conditions & Sufficient sample size & Guarantee\\
\midrule
Histogram confidence set (Def.~\ref{def:histogram_evaluator})
& $\beta>0$, $\kappa\ge1$, $0<\varepsilon<1$
& $NG\log(2N/\delta)$
& \Cref{thm:demonstration-upper}\\
Clipped logarithmic score (Def.~\ref{def:clipped_log_evaluator})
& $\beta\le2\kappa$, $\kappa\ge1$, $0<\varepsilon\le1/4$
& $N(A\Lambda+J)$
& \Cref{thm:demonstration-sharp-upper}\\
Empirical likelihood (Def.~\ref{def:empirical_likelihood_evaluator})
& $\kappa\ge\beta/(1-e^{-\beta})$, $0<\varepsilon<1$
& $\displaystyle\frac{N\Lambda}{(1-e^{-\beta})^2\varepsilon^2}$
& \Cref{thm:likelihood_eval}\\
\bottomrule
\end{tabularx}
\end{table}

\begin{table}[htbp]
\centering
\small
\renewcommand{\arraystretch}{1.25}
\caption{Comparative evaluators and their sample-complexity guarantees.
The final column gives the result establishing the bound and the
main theorem to which it contributes. For conditional moments,
$\alpha=1-1/d<1$, where $d$ depends only on $\beta,\varepsilon$
and is specified in \Cref{def:conditional_moment_evaluator}.}
\label{tab:comparative-evaluators}
\begin{tabularx}{\linewidth}{@{}>{\raggedright\arraybackslash}p{0.22\linewidth}>{\raggedright\arraybackslash}p{0.21\linewidth}>{\raggedright\arraybackslash}X >{\raggedright\arraybackslash}p{0.19\linewidth}@{}}
\toprule
Evaluator & Parameter conditions & Sufficient sample size & Guarantee\\
\midrule
Majority (Def.~\ref{def:win_rate_evaluator})
& $\kappa\ge\kb$, $0<\varepsilon\le1/4$
& $\displaystyle\frac{\Lambda}{\tanh^2(\beta/2)\varepsilon^2}$
& \Cref{lem:majority-margin}; \Cref{thm:optimal_distortion,thm:comparative_sample_complexity}\\
Mean-or-collision (Def.~\ref{def:mean_collision_evaluator})
& $\beta\ge32$, $\kappa\ge\kb$, $0<\varepsilon\le1/4$
& $\displaystyle\frac{\Lambda}{\beta^2\varepsilon^2}
 +\frac{\sqrt{N\Lambda}+\Lambda}{\varepsilon}$
& \Cref{thm:comparative_sample_complexity_large_kappa}; \Cref{thm:comparative_sample_complexity}\\
Corrected winner (Def.~\ref{def:corrected_winner_evaluator})
& $\beta>0$, $\kappa\ge1$, $0<\varepsilon<1$
& $C_\beta(\Lambda/\varepsilon^2+N/\varepsilon)$
& \Cref{thm:comparative_sample_complexity_small_kappa_upper}; \Cref{thm:comparative_sample_complexity}\\
Conditional moments (Def.~\ref{def:conditional_moment_evaluator})
& $\beta>0$, $\kappa\ge1$, $0<\varepsilon<1$
& $C_{\beta,\varepsilon}N^\alpha\Lambda$
& \Cref{thm:comparative_sublinear_response_space}; \Cref{thm:relative_sample_efficiency}(\ref{item:1})\\
Distribution testing (Def.~\ref{def:comparison_testing_evaluator})
& $\beta\varepsilon\ge2\kappa$, $\kappa\ge1$, $0<\varepsilon<1$
& $(N^2+\Lambda)e^{\beta(1-\varepsilon)/(\kappa+\varepsilon)}$
& \Cref{thm:comparative_improved_temperature_exponent}; \Cref{thm:relative_sample_efficiency}(\ref{item:2})\\
\bottomrule
\end{tabularx}
\end{table}

\FloatBarrier
\subsection{Demonstration evaluators}
\label{app:demonstration-evaluators}

For demonstrations $t_1,\ldots,t_n$, write
$\widehat p_t=n^{-1}\sum_{i=1}^n\mathbf1\{t_i=t\}$.
The first two evaluators use the full candidate distributions and the
known parameters $N,\beta$; the third only needs candidate probabilities
at observed responses.

\begin{definition}[Histogram confidence-set evaluator]
\label{def:histogram_evaluator}
Fix $\kappa\ge1$ and $\varepsilon\in(0,1)$. For a normalized loss vector
$x:\mathcal T\to[0,1]$ with $\min_t x(t)=0$, put
\[
 P_x(t)=\frac{e^{-\beta x(t)}}{\sum_s e^{-\beta x(s)}},
 \qquad
 d_{\mathcal T}(P,Q)=\max_t|\sqrt{P(t)}-\sqrt{Q(t)}|.
\]
Set
\begin{align*}
 a&=\frac{1-\varepsilon}{\kappa},\qquad
 \Gamma=\frac{\gamma}{2\sqrt N},\\
 \gamma&=\min\left\{1-e^{-\beta\varepsilon/2},\;
 e^{-\beta a/2}(1-e^{-\beta(1-a)/2})\right\},\\
 \mathcal C&=\left\{x:\mathcal T\to[0,1]:\ \min_t x(t)=0,\quad
 d_{\mathcal T}(P_x,\widehat p)\le\Gamma/3\right\}.
\end{align*}
Choose $m_1$ if some $x\in\mathcal C$ satisfies
$\mathbb E_{m_2}x>\kappa\mathbb E_{m_1}x+\varepsilon$;
otherwise choose $m_2$ (including when $\mathcal C$ is empty).
\end{definition}

\Cref{thm:demonstration-upper} establishes this evaluator's guarantee,
which gives the upper bound in \Cref{thm:gen_sample_complexity}. The proof uses
\Cref{lem:histogram-root-concentration,lem:histogram-forced-separation}:
with high probability, the confidence set contains the true loss vector;
it cannot contain two vectors that require opposite outputs.

\begin{definition}[Clipped logarithmic-score evaluator]
\label{def:clipped_log_evaluator}
Define the data-based score function, for $v\ge0$, by
\[
 h_{\beta,N}(v)=
 \begin{cases}
 -\beta^{-1}\log\max\{v,e^{-8}/(2N)\},&\beta\le8,\\
 -\beta^{-1}\log v,&\beta>8,\ v\ge e^{-6}/N,\\
 1+\beta^{-1}\log N,&\beta>8,\ v<e^{-6}/N.
 \end{cases}
\]
Choose a candidate minimizing
$S_m=\sum_{t\in\mathcal T}m(t)h_{\beta,N}(\widehat p_t)$,
breaking ties arbitrarily. In particular, zero-count responses always
receive a finite score.
\end{definition}

This evaluator supplies the sharp demonstration upper bound in
\Cref{thm:demonstration-sharp-upper} when $\beta\le2\kappa$.
Its analysis uses candidate-weighted histogram concentration
(\Cref{lem:dem-weighted-histogram}) and a separate coverage argument.
The rule does not use the unknown utility, its maximum, or
$p_{\max}$; the common score shifts appearing in its proof are only
analytical devices.

\begin{definition}[Empirical likelihood evaluator]
\label{def:empirical_likelihood_evaluator}
Given demonstrations $t_1,\ldots,t_n$, define
\[
 \widehat B_n(m)=\frac1n\sum_{i=1}^n m(t_i),
 \qquad
 \widehat m\in\operatorname*{argmax}_{m\in\{m_1,m_2\}}
                     \widehat B_n(m),
\]
breaking ties arbitrarily.
\end{definition}

This is the demonstration evaluator used in the experiments;
\Cref{thm:likelihood_eval} proves its guarantee. It needs neither
$N$ nor $\beta$. If all demonstrations are distinct, it is equivalent up to tie-breaking to \Cref{def:clipped_log_evaluator}: every observed
response has frequency $1/n\ge1/N$, so the clipped logarithmic score
is a constant minus a positive multiple of
$\sum_{i=1}^n m(t_i)$.

\subsection{Comparative evaluators}
\label{app:comparative-evaluators}

For a comparison $(t_i^1,t_i^2,y_i)$, write $R_i=2y_i-1$ for its
signed label and $W_i=t_i^1$ if $y_i=1$, $W_i=t_i^2$ otherwise,
for its winning response. Positive signed means favor $m_1$.

\begin{definition}[Majority evaluator]
\label{def:win_rate_evaluator}
Define $\widehat W=n^{-1}\sum_{i=1}^n y_i$. Choose $m_1$ if
$\widehat W\ge1/2$, and $m_2$ otherwise.
\end{definition}

This is the comparative evaluator used in the experiments.
\Cref{lem:majority-margin} proves its upper bound
$C\Lambda/[\tanh^2(\beta/2)\varepsilon^2]$ when $\kappa\ge\kb$.
It supplies the $N$-independent alternative in
\Cref{thm:comparative_sample_complexity} and the achievable distortion
in \Cref{thm:optimal_distortion}.

A \emph{collision} occurs when the same response appears on the same
side in more than one comparison. The next evaluator first checks whether
the average preference is
large enough to determine the choice. If it is not, it estimates
second moments of conditional preferences from repeated appearances
of the same response. Independent groups of labels provide unbiased
products for these second moments.

\begin{definition}[Mean-or-collision evaluator]
\label{def:mean_collision_evaluator}
For $\beta\ge32$ and $0<\varepsilon,\delta\le1/4$, put
\[
 \theta=2^{-14}\min\{\beta\varepsilon,\sqrt\varepsilon\},\qquad
 \ell=\log(8/\delta),\qquad
 n_\mu=\left\lceil32\ell/\theta^2\right\rceil,\qquad
 n_Q=\left\lceil C_0(\sqrt{N\ell}+\ell)/\varepsilon\right\rceil,
\]
where $C_0$ is a sufficiently large universal constant.
Estimate $\widehat\mu$ by averaging signed labels from the first
$n_\mu$ observations and reserve $2n_Q$ fresh observations.
If $|\widehat\mu|>\theta/2$, choose by its sign. Otherwise draw
$M\sim\operatorname{Pois}(n_Q)$ independently. If $M>2n_Q$, choose
$m_1$; otherwise use the first $M$ fresh observations as follows.

For side $j\in\{1,2\}$ and response $t$, put
\[
 \begin{aligned}
 p_{j,t}&=m_j(t),\qquad \tau=\frac1{n_Q}\sqrt{\frac\ell N},\\
 k_{j,t}&=\max\{1,\lfloor n_Qp_{j,t}/4\rfloor\},\qquad
 a_{j,t}=\Pr\{\operatorname{Pois}(n_Qp_{j,t})\ge2k_{j,t}\}.
 \end{aligned}
\]
Let $C_{j,t}$ be its occurrence count. When $C_{j,t}\ge2k_{j,t}$,
let $\overline R_{j,t,1}$ and $\overline R_{j,t,2}$ average its
first $k_{j,t}$ and next $k_{j,t}$ signed labels. Set
\[
 \widehat Q_j=
 \sum_{\substack{t:p_{j,t}\ge\tau\\C_{j,t}\ge2k_{j,t}}}
 \frac{p_{j,t}}{a_{j,t}}
 \overline R_{j,t,1}\overline R_{j,t,2}.
\]
Choose $m_1$ if $\widehat Q_2-\widehat Q_1\ge0$, and $m_2$ otherwise.
\end{definition}

\Cref{lem:quadratic} analyzes the moment estimates, and
\Cref{thm:comparative_sample_complexity_large_kappa} proves the
evaluator's upper bound
$C[\Lambda/(\beta^2\varepsilon^2)+(\sqrt{N\Lambda}+\Lambda)/\varepsilon]$
for $\kappa\ge\kb$. Choosing the cheaper of this rule and majority
\emph{before sampling} gives the minimum in the rate $B$ of
\Cref{thm:comparative_sample_complexity}; for $\beta<32$, majority suffices.

The corrected winner evaluator uses the identity of the preferred
response, in addition to the comparison label. It fits a preliminary
loss vector to observed winner frequencies, then uses an independent
sample to correct the resulting estimate of the difference in model
losses. The correction reduces the effect of errors in the preliminary
fit.

\begin{definition}[Corrected winner evaluator]
\label{def:corrected_winner_evaluator}
Write $p=(m_1+m_2)/2$, $I=\{t:p(t)>0\}$, and $\ell=m_2-m_1$.
For $v\in[0,1]^I$, define the winner distribution and correction matrix
\begin{align*}
 w_v(t)&=m_1(t)\sum_{s\in I}m_2(s)\sigma(\beta[v(s)-v(t)])
       +m_2(t)\sum_{s\in I}m_1(s)\sigma(\beta[v(s)-v(t)]),\\
 K_v&=\beta\mathbb E_{A\sim m_1,B\sim m_2}
 \left[\sigma'(\beta[v(B)-v(A)])
 (e_B-e_A)(e_B-e_A)^\top\right].
\end{align*}
Here $e_t$ is the coordinate vector at $t$, and $\sigma'$ is the
derivative of $\sigma$. Let $f_v$ be the unique
solution of $K_vf_v=\ell$, $\mathbb E_p f_v=0$, and write
$D(v)=\mathbb E_{m_2}v-\mathbb E_{m_1}v$.

Use two independent blocks of $n$ comparisons. From the first, form
the empirical winner distribution $\widehat w$ and choose
\[
 \widehat v\in\operatorname*{argmin}_{v\in[0,1]^I}
 H(w_v,\widehat w),\qquad
 H(P,Q)=\left[\sum_t(\sqrt{P(t)}-\sqrt{Q(t)})^2\right]^{1/2}.
\]
With the winners $W_1,\ldots,W_n$ from the second block, compute
\[
 \widehat D=D(\widehat v)-\frac1n\sum_{i=1}^n
 \left[f_{\widehat v}(W_i)
       -\sum_{t\in I}w_{\widehat v}(t)f_{\widehat v}(t)\right].
\]
Choose $m_1$ if $\widehat D\ge0$, and $m_2$ otherwise.
\end{definition}

The correction is well defined by \Cref{lem:comp-winner-geometry}.
\Cref{thm:comparative_sample_complexity_small_kappa_upper} proves
the additive upper bound $C_\beta(\Lambda/\varepsilon^2+N/\varepsilon)$.
Thus the same evaluator works for every $\kappa\ge1$, including
the below-threshold regime in \Cref{thm:comparative_sample_complexity}.

Higher moments use groups of repeated responses to obtain more
information than the mean or second moment alone. The following rule
estimates finitely many such moments and selects a model by comparing
them with the moments compatible with positive and negative loss gaps.

\begin{definition}[Conditional-moment evaluator]
\label{def:conditional_moment_evaluator}
For $x\in[0,1]^{\mathcal T}$, put
\[
 q_{1,x}(t)=\sum_{s\in\mathcal T}m_2(s)\sigma(\beta[x(s)-x(t)]),\qquad
 q_{2,x}(t)=\sum_{s\in\mathcal T}m_1(s)\sigma(\beta[x(t)-x(s)]).
\]
Both quantities are conditional probabilities of the same event
$y=1$: the first conditions on $t^1=t$, and the second on $t^2=t$.
Let $V_d(x)$ collect $\sum_t m_j(t)q_{j,x}(t)^r$ for
$j\in\{1,2\}$ and $1\le r\le d$. Set
\[
 s_\beta=\frac{\beta}{4\cosh^2(\beta/2)},\qquad
 d=\left\lceil\frac{16}{s_\beta^2\varepsilon^4}\right\rceil,\qquad
 \rho=\frac{s_\beta\varepsilon^2}{4\cdot3^d},\qquad
 \eta=\rho/4,\qquad \tau=\eta/2.
\]
Choose $B_0\ge1$ satisfying
$B_0\tau\ge1$ and $d/B_0+2^d/B_0^2\le\eta^2/(32d)$.
Use $R$ independent batches, where $R$ is the smallest odd integer
at least $8\Lambda$. Each batch consists of $d$ independent groups
of $b=\lceil B_0N^{1-1/d}\rceil$ comparisons.
For each side $j$ and each group $g$, let $K_{g,j,t}$ count observations
with $t^j=t$ and $y=1$. In each batch estimate the $(j,r)$ coordinate by
\[
 \sum_{t:m_j(t)\ge\tau/N}m_j(t)
       \prod_{g=1}^r\frac{K_{g,j,t}}{b m_j(t)}.
\]
Let $\widehat V_d$ be the coordinatewise median over the $R$ batches.
With $\Delta(x)=\mathbb E_{m_2}x-\mathbb E_{m_1}x$, define
\[
 \mathcal S_+=\{V_d(x):x\in[0,1]^{\mathcal T},\ \Delta(x)\ge\varepsilon\},
 \quad
 \mathcal S_-=\{V_d(x):x\in[0,1]^{\mathcal T},\ \Delta(x)\le-\varepsilon\}.
\]
Choose $m_1$ if $\widehat V_d$ is at least as close to $\mathcal S_+$
as to $\mathcal S_-$ in the maximum norm; otherwise choose $m_2$.
An empty set has distance $+\infty$, and ties favor $m_1$.
\end{definition}

\Cref{lem:relative-moment-estimation} controls the moment estimator.
\Cref{thm:comparative_sublinear_response_space} proves the additive
upper bound $C_{\beta,\varepsilon}N^{1-1/d}\Lambda$, which establishes
Item~\ref{item:1} of \Cref{thm:relative_sample_efficiency}.

The final evaluator estimates the distribution of complete comparison
triples. It distinguishes two classes of distributions: those requiring
a choice of $m_1$, and those requiring a choice of $m_2$. A random
Poisson number of observations makes the counts of different triples
independent, which simplifies the concentration analysis; the evaluator
still respects a fixed maximum sample size.

\begin{definition}[Distribution testing evaluator]
\label{def:comparison_testing_evaluator}
For a normalized loss vector $x\in[0,1]^{\mathcal T}$ with minimum
zero, let $P_x$ be the probability distribution of $(t^1,t^2,y)$ with candidates $m_1,m_2$
and $\Pr(y=1\mid t^1,t^2)=\sigma(\beta[x(t^2)-x(t^1)])$.
Let $\mathcal P_1$ contain these distributions when
$\mathbb E_{m_2}x>\kappa\mathbb E_{m_1}x+\varepsilon$,
and define $\mathcal P_2$ by reversing the indices.

For $\beta\varepsilon\ge2\kappa$, put
\[
 K=2N^2,\qquad
 \eta^2=\frac{e^{-\beta(1-\varepsilon)/(\kappa+\varepsilon)}}{16e\pi^2},
 \qquad b=\frac{18[K\log3+\log(2/\delta)]}{\eta^2},
 \qquad n=2\lceil b\rceil.
\]
Given $n$ comparisons, draw $M\sim\operatorname{Pois}(b)$ independently.
If $M>n$, choose $m_1$. Otherwise let $Z$ be the vector of counts of
the $K$ possible triples in the first $M$ observations and put
$\widehat p=Z/b$. Choose $m_1$ if
\[
 \inf_{Q\in\mathcal P_1}
 \|\sqrt{\widehat p}-\sqrt Q\|_2\le\eta/3,
\]
and choose $m_2$ otherwise. The infimum over an empty set is $+\infty$.
\end{definition}

\Cref{lem:relative-clipped-separation,lem:relative-finite-alphabet-testing}
justify the separation and testing rule.
\Cref{thm:comparative_improved_temperature_exponent} proves the upper
bound $C(N^2+\Lambda)e^{\beta(1-\varepsilon)/(\kappa+\varepsilon)}$,
which establishes Item~\ref{item:2} of
\Cref{thm:relative_sample_efficiency}. The clipped utility score is
used to prove separation; the evaluator itself uses observed triples.

\section{Sample Complexity Upper Bounds for Demonstrations}
\label{app:demonstration-upper-bounds}
\label{sec:sample_complexity_gen_proof}

The three demonstration evaluators in \Cref{app:demonstration-evaluators}
use response frequencies in different ways. Their upper bounds follow by
showing that the estimated scores or confidence sets identify every
forced choice with high probability. A histogram confidence set gives a
guarantee for every distortion.
Empirical likelihood uses a simpler linear score, at a larger distortion.
The clipped logarithmic score improves the sample bound when
$\beta\le2\kappa$ by estimating candidate-weighted losses instead of
requiring accurate estimates of every response probability.

\subsection{Histogram confidence sets}

Write $u(t)=-x(t)$, where $x:\mathcal T\to[0,1]$ and
$\min_t x(t)=0$. The candidate loss and demonstration distribution are
\[
 L_u(m)=\mathbb E_m x,
 \qquad P_x(t)=\frac{e^{-\beta x(t)}}{\sum_s e^{-\beta x(s)}}.
\]
Let $a,\gamma,\Gamma$ be the calibration parameters of
\Cref{def:histogram_evaluator}, and put $H=\gamma^{-2}$.
The elementary comparison
\[
 \max\{1,z^{-2}\}
 \le (1-e^{-z/2})^{-2}
 \le 7\max\{1,z^{-2}\},\qquad z>0,
\]
implies
\begin{equation}
\label{eq:dem-exact-factor-comparison}
 G\le H\le7G,
\end{equation}
where $G$ is defined in \eqref{eq:demonstration-rate-factor}.
The constant term from the first alternative defining $H$ is bounded
by the factor $e^{\beta a}\ge1$ in its second alternative.

\begin{theorem}[Histogram upper bound for demonstrations]
\label{thm:demonstration-upper}
For every $N\ge3$, $\beta>0$, finite $\kappa\ge1$,
$0<\varepsilon<1$, and $0<\delta\le1/4$,
\[
 n_{\mathrm{dem}}^\star(N,\beta,\varepsilon,\delta,\kappa)
 \le CNG\log\frac{2N}{\delta},
\]
where $C>0$ is universal. The histogram confidence-set evaluator in
\Cref{def:histogram_evaluator} attains this bound.
\end{theorem}

Utility functions requiring opposite decisions have separated
square-root sampling probabilities. The next two lemmas show that an
accurate empirical histogram therefore suffices to distinguish them.
For probability vectors $P,Q$ on $\mathcal T$, write
\[
 d_{\mathcal T}(P,Q)
 :=\max_{t\in\mathcal T}|\sqrt{P(t)}-\sqrt{Q(t)}|.
\]
Given the observed responses $t_1,\ldots,t_n$, let
$\widehat P(t)=n^{-1}\sum_{i=1}^n\mathbf1\{t_i=t\}$.

\begin{lemma}[Coordinatewise square-root concentration]
\label{lem:histogram-root-concentration}
For every distribution $P$ on an $N$-point space and every $r>0$,
\begin{equation}
\label{eq:histogram-root-concentration}
 \Pr\{d_{\mathcal T}(\widehat P,P)\ge r\}
 \le2Ne^{-nr^2}.
\end{equation}
\end{lemma}

\begin{proof}
For a fixed coordinate, $n\widehat P(t)$ is binomial with parameters
$n$ and $p=P(t)$. Its moment-generating function is
$(1-p+pe^\lambda)^n$. Exponential Markov inequality, optimized over
$\lambda\ge0$ or $\lambda\le0$, gives respectively
\[
 \Pr(\widehat P(t)\ge b)\le e^{-n\operatorname{kl}(b,p)}
 \quad(b>p),\qquad
 \Pr(\widehat P(t)\le b)\le e^{-n\operatorname{kl}(b,p)}
 \quad(b<p).
\]
For any probability vectors $Q,P$, Jensen's inequality gives
\[
 D_{\mathrm{KL}}(Q\Vert P)
 \ge-2\log\sum_t\sqrt{Q(t)P(t)}
 \ge\sum_t(\sqrt{Q(t)}-\sqrt{P(t)})^2.
\]
Consequently, $\operatorname{kl}(b,p)\ge(\sqrt b-\sqrt p)^2$.
Applying the binomial bounds at $b=(\sqrt p\pm r)^2$ whenever
$0\le\sqrt p\pm r\le1$ bounds each square-root tail
by $e^{-nr^2}$; the other tail events are empty. A union bound over
the two tails and $N$ coordinates proves the claim. Degenerate
coordinates $p\in\{0,1\}$ are deterministic and satisfy the same bound.
\end{proof}

\begin{lemma}[Separation of demonstration distributions]
\label{lem:histogram-forced-separation}
Let $x,y:\mathcal T\to[0,1]$ have minimum zero. If
\[
 \mathbb E_{m_2}x>\kappa\mathbb E_{m_1}x+\varepsilon,
 \qquad
 \mathbb E_{m_1}y>\kappa\mathbb E_{m_2}y+\varepsilon,
\]
then
\[
 d_{\mathcal T}(P_x,P_y)>\Gamma,
 \qquad \Gamma:=\frac{\gamma}{2\sqrt N}.
\]
\end{lemma}

\begin{proof}
Adding the two forced-decision inequalities shows that
\[
 \mathbb E_{m_1}(y-\kappa x)
 +\mathbb E_{m_2}(x-\kappa y)>2\varepsilon.
\]
Thus some response satisfies $y(t)>\kappa x(t)+\varepsilon$ or
the reverse inequality. Assume the first case; the other is symmetric.
Write $b=x(t)$. Since $y(t)\le1$, we have $0\le b<a$, and
\[
 e^{-\beta x(t)/2}-e^{-\beta y(t)/2}
 >f(b):=e^{-\beta b/2}
 (1-e^{-\beta((\kappa-1)b+\varepsilon)/2}).
\]
The function $\log f$ is concave on $[0,a]$: for $\kappa>1$ its
derivative
\[
 -\frac\beta2+
 \frac{\beta(\kappa-1)}
 {2(e^{\beta((\kappa-1)b+\varepsilon)/2}-1)}
\]
is decreasing, and for $\kappa=1$ it is constant. Its minimum is
therefore attained at an endpoint. Hence
$f(b)\ge\min\{f(0),f(a)\}=\gamma$.

To account for the potentially different Gibbs normalizers, set
\[
 A:=\max_s\sqrt{P_x(s)},\qquad
 B:=\max_s\sqrt{P_y(s)},\qquad
 d:=d_{\mathcal T}(P_x,P_y).
\]
The zero minima imply
$e^{-\beta x(t)/2}=\sqrt{P_x(t)}/A$ and the analogous identity for
$y$. Moreover, $A,B\ge N^{-1/2}$ and $|A-B|\le d$. Therefore
\begin{align*}
 |e^{-\beta x(t)/2}-e^{-\beta y(t)/2}|
 &\le\frac{|\sqrt{P_x(t)}-\sqrt{P_y(t)}|}{A}
 +\frac{\sqrt{P_y(t)}}{B}\frac{|A-B|}{A}\\
 &\le2\sqrt N\,d.
\end{align*}
Combining the upper and lower bounds on this difference gives
$d>\gamma/(2\sqrt N)=\Gamma$.
\end{proof}

\begin{proof}[Proof of \Cref{thm:demonstration-upper}]
Apply \Cref{def:histogram_evaluator}.
\Cref{lem:histogram-forced-separation} and the triangle
inequality show that $\mathcal C$ cannot contain loss vectors forcing
opposite decisions, since their distance would be at most
$2\Gamma/3<\Gamma$. On the event that the true loss vector belongs
to $\mathcal C$, the evaluator therefore makes every forced decision
correctly. If neither decision is forced, either model satisfies
\eqref{eq:appendix-evaluation-goal}.

By \Cref{lem:histogram-root-concentration}, the true loss vector
belongs to $\mathcal C$ with probability at least $1-\delta$ whenever
\[
 n\ge9\Gamma^{-2}\log\frac{2N}{\delta}
 =36NH\log\frac{2N}{\delta}.
\]
Using $H\le7G$ proves the claimed upper bound. The construction is
uniform over all response spaces, candidate models, and admissible
utilities.
\end{proof}

\subsection{Guarantee for empirical likelihood}
\label{app:additional-evaluators}

The empirical likelihood evaluator in
\Cref{def:empirical_likelihood_evaluator} uses a simpler statistic than
the histogram confidence set: it averages each candidate's probability
of the observed responses. Its implementation requires neither $N$
nor $\beta$. The following theorem quantifies the resulting tradeoff in
distortion and proves the guarantee for the demonstration evaluator
used in the experiments.

\begin{theorem}[Guarantee for the empirical likelihood evaluator]
\label{thm:likelihood_eval}
For $\beta>0$, put $c_\beta=1-e^{-\beta}$ and
$\kappa_\beta=\beta/c_\beta$. For every finite response space of
size $N$, every pair of candidates, and $\varepsilon,\delta\in(0,1)$,
the empirical likelihood evaluator satisfies
\[
 \Pr\!\left\{L_u(\widehat m)
       \le\kappa_\beta\min_i L_u(m_i)+\varepsilon\right\}
 \ge1-\delta
\]
whenever
\[
 n\ge\left\lceil
 \frac{N(4+\tfrac43c_\beta\varepsilon)}
      {c_\beta^2\varepsilon^2}\log\frac1\delta
 \right\rceil.
\]
\end{theorem}

\begin{proof}
Let $x(t)=\max_su(s)-u(t)\in[0,1]$, so demonstrations have distribution
$P_x(t)=e^{-\beta x(t)}/Z$, with $Z=\sum_t e^{-\beta x(t)}\le N$.
For a candidate $m$, put $A_x(m)=\mathbb E_m e^{-\beta x(t)}$.
A tangent line and the chord joining the endpoints of the exponential
function bound this score in terms of candidate loss:
\[
 1-\beta x\le e^{-\beta x}\le1-c_\beta x
 \quad(0\le x\le1),
 \qquad
 1-\beta L_u(m)\le A_x(m)\le1-c_\beta L_u(m).
\]
Let $m_g$ be the lower-loss candidate and $m_b$ the other one.
Only the case $L_u(m_b)>\kappa_\beta L_u(m_g)+\varepsilon$
requires distinguishing them. In this case,
\[
 A_x(m_g)-A_x(m_b)>c_\beta\varepsilon.
\]
For a demonstration $T\sim P_x$, write
$Y=m_g(T)-m_b(T)$ and $\mu=\mathbb EY$.
Then $|Y|\le1$,
\[
 \mu>\frac{c_\beta\varepsilon}{Z},\qquad
 \operatorname{Var}(Y)\le\mathbb EY^2
 \le\frac1Z\sum_t(m_g(t)-m_b(t))^2\le\frac2Z.
\]
Bernstein's inequality therefore gives
\begin{align*}
 \Pr\{\widehat B_n(m_b)\ge\widehat B_n(m_g)\}
 &\le\exp\!\left(-\frac{n\mu^2}{2\operatorname{Var}(Y)+4\mu/3}\right)\\
 &\le\exp\!\left(-\frac{nc_\beta^2\varepsilon^2}
                      {Z(4+4c_\beta\varepsilon/3)}\right).
\end{align*}
For the second step, $z^2/(4/Z+4z/3)$ is increasing for $z\ge0$.
The stated budget and $Z\le N$ make this probability at most
$\delta$, proving the guarantee.
\end{proof}

\subsection{Clipped logarithmic scores}
\label{app:demonstration-sharp-upper}

When $\beta\le2\kappa$, candidate-weighted scores improve the dependence
on the number of responses and the accuracy requirement. An error on a
response with little candidate probability has little effect on the
evaluation decision. Conservative scores for rare responses therefore
allow accurate evaluation without estimating every response probability
accurately.

Write $x(t)=\max_s u(s)-u(t)\in[0,1]$ and
$L_x(m)=\sum_t m(t)x(t)$. Demonstration probabilities satisfy
\[
 p_t=\frac{e^{-\beta x(t)}}{\sum_s e^{-\beta x(s)}},
 \qquad
 x(t)=\frac1\beta\log\frac{p_{\max}}{p_t},
 \qquad p_{\max}=\max_t p_t.
\]
These identities are used for the analysis; the evaluator does not
need to know $p_{\max}$. The following concentration bound controls the
histogram error after weighting by a candidate distribution.

\begin{lemma}[Concentration of a weighted histogram error]
\label{lem:dem-weighted-histogram}
Let $\widehat p$ be the empirical distribution of $n$ independent
draws from a distribution $p$ on $N$ responses. For a distribution
$m$, $a\in(0,1]$, and $\eta\in(0,1/2]$, put
\[
 F_m=\sum_{t:p_t\ge a/N}
       m(t)\frac{|\widehat p_t-p_t|}{p_t}.
\]
With probability at least $1-\eta$,
\[
 F_m\le C\left[
 \sqrt{\frac{N\log(2/\eta)}{an}}
 +\frac{N\log(2/\eta)}{an}\right],
\]
where $C$ is universal.
\end{lemma}

\begin{proof}
The expectation is at most $\sqrt{N/(an)}$, since
$\mathbb E|\widehat p_t-p_t|\le\sqrt{p_t/n}$ and $\sum_t m(t)=1$.
To control fluctuations without assuming independent histogram
entries, set $w_t=m(t)\mathbf 1_{\{p_t\ge a/N\}}/p_t$.
For $T\sim p$,
\[
 \max_t w_t\le N/a,\qquad
 \mathbb Ew_T\le1,\qquad
 \mathbb Ew_T^2\le N/a.
\]
Expose the observations one at a time. The conditional expectation of
$F_m$ given the first $i$ observations is a Doob martingale; let $D_i$
denote its increments and $\mathcal F_i$ the information in those
observations. For any fixed past, let $g(t)$ be the
conditional expectation of $F_m$ when observation $i$ equals $t$.
Coupling the remaining observations identically gives
$|g(t)-g(s)|\le(w_t+w_s)/n$. Therefore
\[
 |D_i|\le\frac{2N}{an},\qquad
 \mathbb E[D_i^2\mid\mathcal F_{i-1}]
 \le\frac{\mathbb Ew_T^2+(\mathbb Ew_T)^2}{n^2}
 \le\frac{2N}{an^2}.
\]
For completeness, centered increments bounded by $b$ obey
\[
 \mathbb E[e^{\lambda D_i}\mid\mathcal F_{i-1}]
 \le\exp\left\{
 \frac{\lambda^2\mathbb E[D_i^2\mid\mathcal F_{i-1}]}
 {2(1-\lambda b/3)}\right\},\qquad 0<\lambda<3/b.
\]
This follows by expanding the exponential and bounding every moment
of order $k\ge2$ by $b^{k-2}\mathbb E[D_i^2\mid\mathcal F_{i-1}]$.
Iterating and applying the exponential Markov inequality yields
\[
 \Pr\left\{\sum_i D_i\ge t\right\}
 \le\exp\left\{-\frac{t^2}{2(v+bt/3)}\right\},
 \qquad b=\frac{2N}{an},\quad v=\frac{2N}{an}.
\]
Combining this tail bound with the expectation bound proves the claim.
\end{proof}

\begin{theorem}[Clipped-score upper bound for demonstrations]
\label{thm:demonstration-sharp-upper}
For every $N\ge3$, $\beta>0$, $0<\varepsilon,\delta\le1/4$, and
finite $\kappa\ge1$ satisfying $\beta\le2\kappa$,
\[
 n_{\mathrm{dem}}^\star(N,\beta,\varepsilon,\delta,\kappa)
 \le CN(A\Lambda+J),
\]
where $C>0$ is universal, $\Lambda=\log(1/\delta)$, and
\[
 A=\max\{1,(\beta\varepsilon)^{-2}\},\qquad
 J=\log\bigl(2\min\{N,\varepsilon^{-1}\}\bigr).
\]
The clipped logarithmic-score evaluator in
\Cref{def:clipped_log_evaluator} attains this bound.
\end{theorem}

\begin{proof}
Analyze the clipped logarithmic-score evaluator in
\Cref{def:clipped_log_evaluator}, writing $h=h_{\beta,N}$ and
considering its two branches separately.

\paragraph{Bounded inverse temperature: $\beta\le8$.}
All probabilities lie between $e^{-8}/N$ and $e^8/N$.
Set $r_0=e^{-8}/(2N)$, the cutoff in \Cref{def:clipped_log_evaluator}.
For every $v\ge0$ and every admissible $p_t$,
\[
 |\log\max\{v,r_0\}-\log p_t|
 \le C\frac{|v-p_t|}{p_t}.
\]
To see this, use the derivative of $\log$ when $v\ge p_t/2$;
otherwise the left side is at most
$\log(p_t/r_0)\le\log(2e^{16})$, whereas $|v-p_t|/p_t\ge1/2$.
Adding the common constant $\beta^{-1}\log p_{\max}$ to the
scores and applying \Cref{lem:dem-weighted-histogram} with
$a=e^{-8}$ shows that both candidate scores estimate their losses
within $\varepsilon/2$, except with probability $\delta$, whenever
$n\ge CN A\Lambda$. Here we use
$A\ge(\beta\varepsilon)^{-2}$ and
$A\ge(\beta\varepsilon)^{-1}$. Selecting the smaller score then
has loss at most $\min_jL_x(m_j)+\varepsilon$, as required.

\paragraph{Large inverse temperature: $\beta>8$.}
Set $r=e^{-6}/N$, the cutoff in the second branch of the evaluator.
For the analysis only, put
\[
 \widehat X_t=h(\widehat p_t)+\frac{\log p_{\max}}\beta,
 \qquad c_0=\frac{\log(Np_{\max})}\beta.
\]
The shifted score selects the same candidate. Since
$N^{-1}\le p_{\max}\le e^\beta/N$, we have $0\le c_0\le1$.
The constant branch equals $1+c_0\ge x(t)$, and the logarithmic
branch is at most $c_0+6/\beta\le1+c_0$.

The clipping is chosen to respect distortion. If
$\kappa x(t)\ge1+c_0$, the estimated loss cannot exceed
$\kappa x(t)$. Otherwise $\beta x(t)<4$, so
$p_t\ge e^{-4}/N>2r$. On $\widehat p_t\ge p_t/2$, logarithmic
smoothness therefore gives
\[
 (\widehat X_t-\kappa x(t))_+
 \le\frac{2|\widehat p_t-p_t|}{\beta p_t}.
\]
For the other direction, the constant branch causes no error; on the
logarithmic branch and when $p_t\ge r/2$,
\[
 (x(t)-\widehat X_t)_+
 \le\frac{|\widehat p_t-p_t|}{\beta p_t}.
\]
When $p_t<r/2$, this error vanishes unless $\widehat p_t\ge r$,
and it is then at most $1+N\widehat p_t$, because
$x(t)-\widehat X_t=x(t)-c_0+\beta^{-1}\log(N\widehat p_t)$,
$x(t)\le1$, $c_0\ge0$, and $\beta\ge8$.

To account for the exceptional events, define
\begin{align*}
 B_t={}&2\mathbf1_{\{p_t\ge e^{-4}/N,\ \widehat p_t<p_t/2\}}\\
 &+(1+N\widehat p_t)
       \mathbf1_{\{p_t<r/2,\ \widehat p_t\ge r\}},
 \qquad B_m=\sum_t m(t)B_t.
\end{align*}
The preceding pointwise bounds imply, for every candidate,
\begin{equation}\label{eq:dem-clipped-score-sandwich}
 L_x(m)\le\sum_t m(t)\widehat X_t+F_m/\beta+B_m,
 \qquad
 \sum_t m(t)\widehat X_t
 \le\kappa L_x(m)+2F_m/\beta+B_m,
\end{equation}
where $F_m$ is as in \Cref{lem:dem-weighted-histogram}, with
$a=e^{-6}/2$.

We next show that coverage costs only $N J$ samples.
Put $s=n/N$ and $a_0=e^{-6}$. For a binomial count $Z$ with mean
$\mu=np_t$, exponential Markov at parameter $-\log2$ gives
$\Pr\{Z<\mu/2\}\le\exp[-(1-\log2)\mu/2]\le e^{-\mu/8}$.
Consequently,
\[
 \Pr\{\widehat p_t<p_t/2\}\le e^{-np_t/8}
 \le e^{-e^{-4}s/8}\quad\text{if }p_t\ge e^{-4}/N.
\]
For $p_t<r/2$, let $Z=n\widehat p_t\sim\operatorname{Bin}(n,p_t)$,
so $np_t<a_0s/2$. Exponential Markov with parameter $\log2$ gives
\begin{align*}
 \mathbb E[(1+Z/s)\mathbf1_{\{Z\ge a_0s\}}]
 &\le2^{-a_0s}\bigl(\mathbb E2^Z+s^{-1}\mathbb E[Z2^Z]\bigr)\\
 &\le2^{-a_0s}(1+2np_t/s)e^{np_t}\\
 &\le(1+a_0)e^{-a_0s(\log2-1/2)}.
\end{align*}
Thus $\mathbb E B_m\le Ce^{-cs}$ for either candidate. Weighted
Markov and a union bound over the two candidates yield
\[
 \Pr\{\max_jB_{m_j}>\varepsilon/4\}
 \le C\varepsilon^{-1}e^{-cs}.
\]
Alternatively, the union bound over all $N$ responses gives
$\Pr\{\exists t:B_t>0\}\le CNe^{-cs}$.
Taking the smaller of these two bounds shows that
\begin{equation}\label{eq:dem-weighted-coverage}
 \Pr\{\max_jB_{m_j}>\varepsilon/4\}
 \le C\min\{N,\varepsilon^{-1}\}e^{-cn/N}.
\end{equation}
The factor $J$ reflects these two ways to control error:
all responses may be estimated accurately, or the responses with larger
errors may have combined candidate mass below the accuracy budget.

Finally, \Cref{lem:dem-weighted-histogram} guarantees
$\max_jF_{m_j}/\beta\le\varepsilon/6$, with failure probability at
most $\delta/2$, when $n\ge CN A\Lambda$.
Equation~\eqref{eq:dem-weighted-coverage} guarantees
$\max_jB_{m_j}\le\varepsilon/4$ with the same failure probability
when $n\ge CN(\Lambda+J)$.
If $m_*$ minimizes the true loss and $\widehat m$ minimizes the
estimated score, \eqref{eq:dem-clipped-score-sandwich} gives
\[
 L_x(\widehat m)
 \le\kappa L_x(m_*)
 +\frac{F_{\widehat m}+2F_{m_*}}\beta
 +B_{\widehat m}+B_{m_*}
 \le\kappa L_x(m_*)+\varepsilon.
\]
Since $A\ge1$, the sample size $CN[A\Lambda+J]$
satisfies both requirements. All auxiliary thresholds used above are
fixed numerical constants, so the implicit constants are universal.
\end{proof}

\section{Sample Complexity Upper Bounds for Comparisons}
\label{app:comparative-upper-bounds}

Comparative evaluators can use both preference labels and repeated
response identities. The proofs below analyze the algorithms in
\Cref{app:comparative-evaluators}, first at the majority threshold and
then for arbitrary distortion. Conditional moments improve the dependence
on response-space size, while distribution testing improves the
exponential dependence on inverse temperature. As in
\Cref{app:evaluation-setup}, utilities may be normalized to have maximum
zero, so $u(t)\in[-1,0]$ and response losses are $-u(t)$.

\subsection{At and above the majority threshold}
\label{proof:comparative_sample_complexity}

The upper bound in the first part of
\Cref{thm:comparative_sample_complexity} combines the majority evaluator
with an estimator based on repeated response identities. Write
\[
 \Lambda=\log(1/\delta),\qquad \alpha=\beta/2,\qquad
 h=\tanh(\beta/2),\qquad \kb=\alpha/h.
\]
Majority estimates the mean comparison label and yields a sample bound
independent of $N$. Repeated identities provide additional information
through conditional second moments and can improve the dependence on
$\varepsilon$. Selecting the evaluator with the smaller prescribed
sample budget yields the rate in \Cref{thm:comparative_sample_complexity},
\begin{equation}
\label{eq:comparison-rate}
 B=\frac{\Lambda}{\beta^2\varepsilon^2}
   +\min\left\{\frac{\Lambda}{\varepsilon^2},\,
                \frac{\sqrt{N\Lambda}+\Lambda}{\varepsilon}\right\}.
\end{equation}
It suffices to prove validity
for forced decisions at $\kappa=\kb$, since increasing $\kappa$
weakens the required guarantee.

\subsubsection{The majority evaluator}
\label{sec:majority_rule_appendix_pf}

For the majority evaluator of \Cref{def:win_rate_evaluator},
write $R=2y-1$ for a signed label, $\mu=\mathbb ER$, and
$\widehat\mu=n^{-1}\sum_i(2y_i-1)=2\widehat W-1$.
Positive signed means favor $m_1$.

\begin{lemma}[Majority margin and sample bound]
\label{lem:majority-margin}
For every $\beta>0$, $\kappa\ge\kb$, and $0<\varepsilon,\delta\le1/4$,
the majority evaluator is valid using
$C\Lambda/(h^2\varepsilon^2)$ comparisons, independently of $N$.
\end{lemma}
\begin{proof}
For $A=-u(t^1)$ and $B=-u(t^2)$, concavity and the Lipschitz property of
$\tanh$ give
\[
\tanh(\alpha(B-A))\ge\tanh(\alpha B)-\alpha A
\ge hB-\alpha A.
\]
Taking expectations yields the basic implication
\begin{equation}\label{eq:mean-margin}
L_2>\kb L_1+\varepsilon
\quad\Longrightarrow\quad
\mu\ge h(L_2-\kb L_1)>h\varepsilon.
\end{equation}
The reverse forced decision gives $\mu<-h\varepsilon$.
Thus Hoeffding's inequality shows that choosing by the sign of the
empirical mean succeeds using
\begin{equation}\label{eq:majority-budget}
n_{\rm maj}=O\!\left(\frac{\Lambda}{h^2\varepsilon^2}\right).
\end{equation}

\end{proof}

\subsubsection{Separation through conditional second moments}

For the population arguments, let $A=-u(t^1)$ and $B=-u(t^2)$ be the
independent losses of responses drawn from the two candidates. Define
the conditional means and their second moments:
\[
\begin{gathered}
r_1(t)=\E[R\mid t^1=t],\qquad r_2(t)=\E[R\mid t^2=t],\\
Q_1=\E r_1(t^1)^2,\qquad Q_2=\E r_2(t^2)^2,\qquad T=Q_2-Q_1.
\end{gathered}
\]
If a response occurs twice in the same position, the product of its two
conditionally independent labels has expectation equal to its squared
conditional mean. Repeated identities therefore permit estimation of
$Q_1$ and $Q_2$. The next two lemmas show that, when the mean label is
small, the sign of $T$ identifies the required decision. The first
collects the elementary inequalities used in this argument.

\begin{lemma}[Hyperbolic inequalities]\label{lem:population-calculus}
For $\alpha>0$, $h=\tanh\alpha$, $k=\alpha/h$, $0\le b\le1$,
and $x,y\ge0$,
\begin{align*}
hb&\le\tanh^2(\alpha b)+\tanh(\alpha b)/k,\\
0\le\tanh y-\tanh(y-x)
&\le x\left(1-\tfrac14\tanh^2y\right),\\
\tanh^2x&\le\tfrac45x,\\
\tanh y-\tanh(y-x)&\le(1+\tanh y)\tanh x.
\end{align*}
\end{lemma}
\begin{proof}
Write $s=\tanh y$. The inequality $2y\le\sinh(2y)$ gives
$y\sech^2y\le s$, hence $y-s\le ys^2$. With
$y=\alpha b\le\alpha\le k$, this gives $y/k\le s^2+s/k$,
which is the first claim.

For the second claim, $x=0$ or $y=0$ is immediate. Otherwise,
\[
\tanh y-\tanh(y-x)=x-\int_{y-x}^{y}\tanh^2z\,dz.
\]
Concavity on the positive half-line, oddness, and monotonicity imply
$\tanh^2z\ge\tanh^2y\min\{z^2/y^2,1\}$.
For $q=x/y$, the average of this minimum on $[y-x,y]$ is
$1-q+q^2/3\ge1/4$ when $q\le2$, and
$1-4/(3q)\ge1/3$ when $q\ge2$. This proves the claim.

The derivative of $\tanh^2x$ is at most $4/(3\sqrt3)<4/5$;
integrating from zero proves the third inequality.
Finally, with $v=\tanh y$ and $w=\tanh x$, the subtraction formula gives
\[
\tanh y-\tanh(y-x)=\frac{w(1-v^2)}{1-vw}\le w(1+v),
\]
because $1-v\le1-vw$. This proves the last inequality.
\end{proof}

\begin{lemma}[Separation by the mean and second moments]\label{lem:population}
Suppose $\beta\ge32$, $0<\varepsilon\le1/4$, and set
\[
\theta=a\min\{\beta\varepsilon,\sqrt\varepsilon\},
\qquad a=2^{-14}.
\]
If $L_2>\kb L_1+\varepsilon$ and $\mu\le\theta$, then
\begin{equation}\label{eq:separation}
T\ge\varepsilon/4,\qquad Q_1+Q_2\le CT.
\end{equation}
The reverse forced decision gives the same statement with $-T$ and $-\mu$.
\end{lemma}

The first inequality gives a second-moment gap proportional to
$\varepsilon$. The second bounds the variance relevant to estimating
this gap. Together, they allow an $\varepsilon^{-1}$ contribution to
the sample bound in place of the $\varepsilon^{-2}$ dependence of
ordinary mean estimation.
\begin{proof}
Assume $m_1$ is the required choice, $\beta\ge32$, and
$0<\mu\le\theta$; positivity follows from \eqref{eq:mean-margin}.
Put $a=2^{-14}$, so $\theta=a\min\{\beta\varepsilon,\sqrt\varepsilon\}$.
Define
\[
d=\alpha\E A,\qquad e=h\E B-d>h\varepsilon,\qquad
f=\E\tanh(\alpha B),\qquad \nu=\E\tanh^2(\alpha B).
\]
Here $d$ measures the better model's loss, $e$ is its decision margin,
and $f,\nu$ are comparison moments when its response is replaced by an
optimal one. Concavity and Lipschitz continuity of $\tanh$ give
$f\ge d+e$ and $0\le f-\mu\le d$.

\paragraph{1. A small mean makes $f$ small.}
\Cref{lem:population-calculus}, followed by independence, gives
\begin{equation}\label{eq:app-basic-pop}
\nu\ge d+e-f/\kb,\qquad
\mu\ge f-d+d\nu/4.
\end{equation}
These imply $f^2\le32\mu$. Indeed, if $d\le f/2$, then
$\mu\ge f/2\ge f^2/32$, since $f\le1$. Otherwise, $\kb\ge16$ gives
$\nu\ge d-f/\kb\ge f/4$; since $f-d\ge0$, the second inequality
in~\eqref{eq:app-basic-pop} gives $\mu\ge f^2/32$.
Thus
\[
f^2\le32a\sqrt\varepsilon\le16a=1/1024,
\qquad f\le1/32.
\]

\paragraph{2. The second-moment gap retains the decision margin.}
Write $V=\tanh(\alpha B)$, $g(A,B)=\tanh(\alpha(B-A))$,
and $D(A,B)=V-g(A,B)$.
Monotonicity, Lipschitz continuity, and
\Cref{lem:population-calculus} give
\[
0\le D(A,B)\le\alpha A,\qquad
D(A,B)\le(1+V)\tanh(\alpha A).
\]
Taking the conditional expectation over $B$, then squaring, yields
\begin{equation}\label{eq:app-rowvar}
\Var(r_1(t^1))\le\E(f-r_1(t^1))^2
\le(1+f)^2\E\tanh^2(\alpha A)
\le\tfrac45(1+f)^2d.
\end{equation}
For the other side, write $r_2(t^2)=V-D_B$, where
$D_B=\E_A D(A,B)\in[0,d]$. Expanding the square gives
$r_2(t^2)^2\ge V^2-2VD_B$, hence
\[
Q_2\ge\nu-2df.
\]
Expanding before taking a lower bound avoids squaring $V-d$, which
may be negative.

Using $T+\mu^2=Q_2-\Var(r_1(t^1))$, the preceding estimates imply
\begin{align*}
T+\mu^2+\mu/\kb
&\ge e+d\left[1-2f-\tfrac45(1+f)^2\right]-(f-\mu)/\kb\\
&\ge e+d\left[1-2f-\tfrac45(1+f)^2-1/\kb\right]
\ge e+d/64.
\end{align*}
The last bracket is at least $1/64$ because $f\le1/32$ and
$\kb\ge16$. Meanwhile, the definition of $\theta$ ensures
\[
\mu^2+\mu/\kb
\le(a^2+2ha)\varepsilon\le h\varepsilon/2.
\]
Since $e>h\varepsilon$ and $h\ge1/2$, we obtain
\begin{equation}\label{eq:app-Tgap}
T\ge h\varepsilon/2+d/64\ge\varepsilon/4.
\end{equation}

\paragraph{3. The same gap controls the variance.}
By~\eqref{eq:app-rowvar},
\[
Q_1+Q_2
=T+2\mu^2+2\Var(r_1(t^1))
\le T+2a^2\varepsilon+\tfrac85(1+f)^2d
\le C T,
\]
where the last step uses $\varepsilon\le4T$, $d\le64T$, and
$f\le1/32$. Exchanging the two models sends $(\mu,T)$ to
$(-\mu,-T)$ and leaves $Q_1+Q_2$ unchanged, proving the symmetric case.
\end{proof}

\begin{lemma}[Estimating a conditional second moment]\label{lem:quadratic}
Let $J$ have known probabilities $p_j$ on at most $N$ identities, and let
$R\in\{-1,1\}$. For $Q=\sum_jp_j(\E[R\mid J=j])^2$, there is an
estimator using $M\sim\Poi(n)$ independent copies, where $n>0$ and
$M$ is independent of their values, such that for $\ell\ge1$,
\begin{equation}\label{eq:moment-error}
\Pp\!\left\{|\widehat Q-Q|>
C\left[\sqrt{\frac{Q\ell}{n}}+\frac{\sqrt{N\ell}+\ell}{n}\right]\right\}
\le2e^{-\ell}.
\end{equation}
Reserving $2\lceil n\rceil$ observations implements it with an additional
failure probability at most $e^{-n/3}$.
\end{lemma}

The estimator discards identities whose total probability is negligible
and uses products of two independent label averages for the remaining
identities. A Poisson sample size makes the counts of distinct identities
independent. The last assertion converts this random sample size to a
fixed budget with a controlled additional error probability.

\begin{proof}
Write $\gamma_j=\E[R\mid J=j]$. We construct the estimator for a Poisson
sample size, prove concentration by bounding its exponential moments,
and then compare it with the implementation using a fixed sample budget.

\paragraph{Estimator.}
The counts are independent, with $C_j\sim\Poi(\lambda_j)$ and
$\lambda_j=np_j$. Within each cell, the conditional labels form an
independent sequence, independent of the counts. Set
\[
\tau=\frac1n\sqrt{\frac{\ell}{N}},\qquad
k_j=\max\{1,\lfloor np_j/4\rfloor\},\qquad
a_j=\Pp\{\Poi(np_j)\ge2k_j\}.
\]
Discard cells with $p_j<\tau$. For each retained cell having at least
$2k_j$ observations, let $\overline R_{j,1},\overline R_{j,2}$ be the
averages of its first $k_j$ and next $k_j$ labels, respectively. Return
\begin{equation}\label{quad-estimator}
\widehat Q=\sum_{p_j\ge\tau}Z_j,\qquad
Z_j=\frac{p_j}{a_j}\ind\{C_j\ge2k_j\}
       \overline R_{j,1}\overline R_{j,2},
\end{equation}
where $Z_j=0$ if too few labels are available. Every retained cell has
$p_j,a_j>0$, so this prescription is computable from the observations and
known probabilities. Independence of the two label groups and their
availability gives $\E Z_j=p_j\gamma_j^2$. The discarded contribution is
bounded by
\begin{equation}\label{quad-bias}
0\le Q-\E\widehat Q
=\sum_{p_j<\tau}p_j\gamma_j^2\le N\tau=\frac{\sqrt{N\ell}}n.
\end{equation}

\paragraph{Exponential moments.}
Put $S=\widehat Q-\E\widehat Q$. We will prove
\begin{equation}\label{quad-mgf}
\log\E e^{sS}\le Cs^2 V,
\qquad V=\frac Qn+\frac N{n^2},
\qquad |s|\le c\min\{n,n^2\tau\}.
\end{equation}
Constants $c,C>0$ below are universal and may change between occurrences.
Independence across cells reduces the proof to the following two bounds.

If $\lambda_j<4$, then $k_j=1$ and
$a_j\ge e^{-4}\lambda_j^2/2$. Consequently,
\[
\Var(Z_j)\le\frac{p_j^2}{a_j}\le\frac{2e^4}{n^2},\qquad
|Z_j-\E Z_j|\le\frac{2p_j}{a_j}
\le\frac{4e^4}{n^2\tau}.
\]
Expanding the exponential of the centered bounded variable therefore yields
$\log\E e^{s(Z_j-\E Z_j)}\le Cs^2/n^2$ for
$|s|\le cn^2\tau$.

For a cell with $\lambda=np\ge4$, suppress the index and write
$k=\lfloor\lambda/4\rfloor$, $I=\ind\{C\ge2k\}$, and $q=1-a$.
The Poisson lower-tail bound gives
\begin{equation}\label{quad-availability}
\lambda/8\le k\le\lambda/4,\qquad
q\le e^{-\lambda/8},\qquad a\ge a_0:=1-e^{-1/2}>0.
\end{equation}
To control the product of averages, let $U_1,U_2$ denote their centered
versions and put
$H=\gamma(U_1+U_2)+U_1U_2$. Thus $H$ has mean zero and is the
uncentered product minus $\gamma^2$. Hoeffding's lemma gives
$\E e^{sU_i}\le e^{s^2/(2k)}$. Conditioning on $U_1$ and using an
independent standard Gaussian $G$ gives, for $|s|<k$,
\begin{align*}
\E e^{sU_1U_2}
&\le\E e^{s^2U_1^2/(2k)}
=\E_G\E_{U_1}e^{sGU_1/\sqrt k}\\
&\le\E_G e^{s^2G^2/(2k^2)}
=(1-s^2/k^2)^{-1/2}.
\end{align*}
Cauchy--Schwarz combines this bound with the bound for
$\gamma(U_1+U_2)$ without requiring independence, giving
\begin{equation}\label{quad-product}
\log\E e^{sH}\le Cs^2(\gamma^2/k+1/k^2),\qquad |s|\le ck.
\end{equation}
There is an exact centered decomposition
\[
Z-p\gamma^2=\underbrace{(p/a)IH}_{W}
+\underbrace{(p\gamma^2/a)(I-a)}_{D}.
\]
Since $I$ is independent of the label sequence,
$\E e^{sW}=1-a+a\E e^{spH/a}$. Equations
\eqref{quad-availability}--\eqref{quad-product} imply
\[
\log\E e^{sW}
\le Cs^2\left(\frac{p\gamma^2}{n}+\frac1{n^2}\right),
\qquad |s|\le cn.
\]
For the availability correction, $\E D=0$ and, for every integer $r\ge2$,
\begin{equation}\label{quad-correction}
\E|D|^r\le2(p/a)^r q
\le2r!\left(\frac{8}{a_0n}\right)^r.
\end{equation}
The last inequality uses $\lambda^r e^{-\lambda/8}\le8^r r!$.
Expanding the exponential series yields
$\log\E e^{sD}\le Cs^2/n^2$ for $|s|\le cn$.
A second application of Cauchy--Schwarz combines the bounds for $W,D$,
which share $I$, to give
\[
\log\E e^{s(Z-p\gamma^2)}
\le Cs^2\left(\frac{p\gamma^2}{n}+\frac1{n^2}\right),
\qquad |s|\le cn.
\]
Summing these bounds over the independent counts proves
\eqref{quad-mgf}, including when the retained set is empty.

\paragraph{Concentration and fixed budget.}
Applying exponential Markov inequality to \eqref{quad-mgf} and
optimizing its parameter gives, with probability
at least $1-2e^{-\ell}$,
\[
|S|\le C\left[\sqrt{\frac{Q\ell}{n}}+
\frac{\sqrt{N\ell}}n+\frac{\ell}{n}+\frac{\ell}{n^2\tau}\right].
\]
Since $\ell/(n^2\tau)=\sqrt{N\ell}/n$, adding \eqref{quad-bias} proves
the claimed error bound.

Finally, draw $M\sim\Poi(n)$ independently of an infinite independent
data stream. The ideal estimator uses its first $M$ observations; a
reserved block of $2\lceil n\rceil$ observations implements the same
estimator unless $M>2\lceil n\rceil$. If the random sample size exceeds the reserved budget, return any value.
The probability of this event is at most
$e^{-(2\log2-1)n}\le e^{-n/3}$. Coupling the two procedures and taking
a union bound proves the fixed-budget guarantee without conditioning
the independent-count analysis on the event that the budget suffices.
\end{proof}

\subsubsection{The mean-or-collision evaluator}

\begin{theorem}[Comparative upper bound at the majority threshold]
\label{thm:comparative_sample_complexity_large_kappa}
For every $N\ge3$, $\beta>0$, $0<\varepsilon,\delta\le1/4$,
and finite $\kappa\ge\kb$,
\[
 n_{\mathrm{comp}}^\star(N,\beta,\varepsilon,\delta,\kappa)
 \le C B,
\]
where $B$ is defined in \eqref{eq:comparison-rate} and $C$ is universal.
\end{theorem}

For $\beta\ge32$, the mean-or-collision evaluator in
\Cref{def:mean_collision_evaluator} first tests whether the empirical
mean provides a reliable decision and otherwise compares estimated
second moments. The quantities $\theta,\ell,n_\mu,n_Q$ and $C_0$
refer to its calibration in that definition.

\begin{proof}[Proof of \Cref{thm:comparative_sample_complexity_large_kappa}]
Consider the Poisson second-moment estimates on every sample, including
samples for which the evaluator decides using the empirical mean.
The following events hold together with probability at least $1-\delta$:
the mean error is at most $\theta/4$, both second-moment estimates satisfy
\eqref{eq:moment-error}, and $M\le2n_Q$.
Indeed, Hoeffding's inequality and \Cref{lem:quadratic} assign at most $2e^{-\ell}=\delta/4$
to each estimation error, while $n_Q\ge3\ell$ bounds the probability of exceeding the
reserved budget by $\delta/4$.
Both moment estimates use the same Poisson sample; a union bound suffices.

Suppose $m_1$ is the required choice. Then $\mu>0$ by~\eqref{eq:mean-margin}.
On these events, the mean branch has the correct sign. If the evaluator instead uses the second moments, then
$|\mu|\le3\theta/4$, so \Cref{lem:population} applies. It gives
$T\ge\varepsilon/4$ and
\[
|\widehat Q_2-\widehat Q_1-T|
\le C\left[\sqrt{\frac{T\ell}{n_Q}}+
\frac{\sqrt{N\ell}+\ell}{n_Q}\right]<T/2
\]
for sufficiently large $C_0$. Hence the second branch is also correct.
The opposite forced decision is symmetric. These are unconditional
concentration events; none is conditioned on which branch is taken.

Since $\theta^{-2}=a^{-2}\max\{(\beta\varepsilon)^{-2},\varepsilon^{-1}\}$,
the total budget is
\begin{equation}\label{eq:collision-budget}
n_\mu+2n_Q=O\!\left[
\frac{\Lambda}{\beta^2\varepsilon^2}
+\frac{\sqrt{N\Lambda}+\Lambda}{\varepsilon}\right].
\end{equation}
For $\beta\ge32$, the smaller of the prescribed sample budgets
determines whether to use this evaluator or majority, before any data
are observed. Here $h\ge1/2$, so
\eqref{eq:majority-budget} and~\eqref{eq:collision-budget} give the upper
bound $CB$.
For $\beta<32$, $h\ge(\beta/32)\tanh16$, and majority alone costs
$O(\Lambda/(\beta^2\varepsilon^2))$.

\end{proof}

\subsection{An additive guarantee from corrected winner frequencies}
\label{app:comparative-corrected-upper}

The corrected-winner evaluator of \Cref{def:corrected_winner_evaluator}
estimates the difference between the candidates' losses. A preliminary
estimate of the response losses has candidate-weighted mean squared
error of order $N/n$, after a common additive shift. Comparisons
identify loss differences, so this shift does not affect the target.
An independent sample corrects the resulting first-order error in the
loss difference, leaving a bias of order $N/n$ and a sampling error of
order $n^{-1/2}$. Requiring both errors to be at most $\varepsilon$
gives the two terms in the following bound.

\begin{theorem}[Comparative upper bound for every distortion]
\label{thm:comparative_sample_complexity_small_kappa_upper}
For every $\beta>0$, there is a constant $C_\beta>0$ depending only
on $\beta$ such that, for $N\ge3$, $0<\varepsilon<1$,
$0<\delta\le1/4$, and every finite $\kappa\ge1$,
\[
 n_{\mathrm{comp}}^\star
 \le C_\beta\left(\frac{\log(1/\delta)}{\varepsilon^2}
                         +\frac{N}{\varepsilon}\right).
\]
In fact, the evaluator achieves the additive guarantee $\kappa=1$.
\end{theorem}

The proof uses a concentration bound for empirical distributions and a
stability bound for recovering response losses. The concentration bound
controls all responses together, avoiding a separate error event for each
one.

\begin{lemma}[Finite-alphabet concentration]
\label{lem:comp-winner-concentration}
Let $\widehat P$ be the empirical distribution of $n\ge1$ independent
draws from a distribution $P$ on at most $K$ symbols. For $0<\eta<1$,
with probability at least $1-\eta$,
\[
 H^2(\widehat P,P)\le\operatorname{KL}(\widehat P\Vert P)
 \le\frac{2[(K-1)\log3+\log(1/\eta)]}{n}.
\]
\end{lemma}
\begin{proof}
Delete symbols with zero probability and order the remaining ones.
Conditioned on the counts preceding symbol $i$, its count $C_i$ is
binomial with the remaining sample size $n_i$ and success probability
$\theta_i=P(i)/\sum_{j\ge i}P(j)$. The chain rule gives
\[
 n\operatorname{KL}(\widehat P\Vert P)
 =\sum_{i=1}^{K-1}n_i\operatorname{kl}(C_i/n_i,\theta_i),
\]
where a summand with $n_i=0$ is zero. For $C\sim\operatorname{Bin}(m,\theta)$,
the exponential moment $(1-\theta+\theta e^\lambda)^m$ and Chernoff
optimization on the two sides of its mean give
\[
 \Pr\{m\operatorname{kl}(C/m,\theta)>u\}\le2e^{-u}.
\]
Integrating this bound yields
$\mathbb E\exp\{m\operatorname{kl}(C/m,\theta)/2\}\le3$.
Backward conditioning in the chain rule therefore gives
\[
 \mathbb E\exp\{n\operatorname{KL}(\widehat P\Vert P)/2\}
 \le3^{K-1}.
\]
Markov's inequality proves the second bound. For the first, Jensen's
inequality gives
$\operatorname{KL}(Q\Vert P)\ge-2\log\sum_t\sqrt{P(t)Q(t)}
\ge2(1-\sum_t\sqrt{P(t)Q(t)})=H^2(P,Q)$.
\end{proof}

For the stability bound, use $p,I,\ell,w_v,K_v,f_v,D$ from
\Cref{def:corrected_winner_evaluator}, and put
$\omega_\beta=\sigma(\beta)\sigma(-\beta)$.
Responses outside $I$ affect neither the comparisons nor the difference
of candidate losses. The Jacobian of $w_v$ is $-K_v$.
The quadratic form of $K_v$ averages squared differences between losses
of responses drawn from the two candidates. Thus it is a weighted graph
Laplacian, a matrix measuring variation across connected pairs of
responses. Comparisons connect the two candidate supports, and adding
a constant to every loss is the only change that leaves all pairwise
differences unaltered.

\begin{lemma}[Stable inversion and bounded correction]
\label{lem:comp-winner-geometry}
For $x,v\in[0,1]^I$, define
$d=x-v-\mathbb E_p(x-v)$. Then
\begin{equation}\label{eq:comp-winner-inversion}
 \mathbb E_p d^2\le\frac{2}{\beta^2\omega_\beta^2}H^2(w_x,w_v).
\end{equation}
There is a unique vector $f_v$ satisfying
$K_vf_v=\ell$ and $\mathbb E_p f_v=0$, and
\begin{equation}\label{eq:comp-winner-influence}
 \|f_v\|_\infty\le\frac{2}{\beta \omega_\beta}.
\end{equation}
For $D(x)=\mathbb E_{m_2}x-\mathbb E_{m_1}x$, its corrected
population value satisfies
\begin{equation}\label{eq:comp-winner-bias}
 \left|D(v)-f_v^\top(w_x-w_v)-D(x)\right|
 \le\frac{2\beta}{\omega_\beta}\mathbb E_p d^2.
\end{equation}
\end{lemma}
\begin{proof}
Let $A\sim m_1$ and $B\sim m_2$ be independent responses. For every
vector $z$ with $\mathbb E_pz=0$, independence gives
\begin{equation}\label{eq:comp-design-energy}
\begin{gathered}
 \mathbb E(z(B)-z(A))^2
 =2\mathbb E_pz^2+2(\mathbb E_{m_1}z)^2,\\
 2\mathbb E_pz^2\le\mathbb E(z(B)-z(A))^2\le4\mathbb E_pz^2.
\end{gathered}
\end{equation}
The upper bound also follows from $(z(B)-z(A))^2\le2z(B)^2+2z(A)^2$.
Since $\sigma'(a)\ge \omega_\beta$ for $|a|\le\beta$,
\[
 z^\top K_vz\ge2\beta \omega_\beta\mathbb E_pz^2.
\]
In particular $K_v$ has kernel consisting exactly of the constant
vectors on $I$, so $f_v$ exists uniquely with the indicated centering.
This includes $|I|=1$, when $\ell=f_v=0$.

Integrate the same inequality along the segment from $v$ to $x$:
\[
 2\beta \omega_\beta\mathbb E_pd^2
 \le d^\top(w_v-w_x)
 \le\sqrt{\mathbb E_pd^2}
       \sqrt{\sum_t\frac{(w_v(t)-w_x(t))^2}{p(t)}}.
\]
Both winner distributions are bounded above by $2p$, and hence the last sum
is at most $8H^2(w_v,w_x)$. Squaring proves
\eqref{eq:comp-winner-inversion}.

For the correction bound, write $f=f_v$ and
$a_j=\mathbb E_{m_j}f$, so $a_1=-a_2$. The equation for $f$ gives
\[
 2a_2=f^\top K_vf
 \ge\beta \omega_\beta\mathbb E(f(B)-f(A))^2
 \ge4\beta \omega_\beta a_2^2.
\]
Thus $0\le a_2\le1/(2\beta \omega_\beta)$. If $f(t)=\max_s f(s)=M$,
the $t$th coordinate of the same equation gives
\begin{align*}
 \ell(t)&\ge\beta \omega_\beta
 \{m_1(t)(M-a_2)+m_2(t)(M-a_1)\}\\
 &\ge2\beta \omega_\beta p(t)(M-\max\{a_1,a_2\}).
\end{align*}
Since $\ell(t)\le2p(t)$, we have $M\le3/(2\beta \omega_\beta)$.
The analogous argument at a minimum, using $\ell(t)\ge-2p(t)$,
gives $\min_t f(t)\ge-3/(2\beta \omega_\beta)$. This proves
\eqref{eq:comp-winner-influence}.

Finally, $|\sigma''|\le1/4$, so the Taylor remainder for the label
probability on the pair $(A,B)$ is at most
$\beta^2(d(B)-d(A))^2/8$. The corresponding winner-vector remainder
has opposite entries on $A$ and $B$. Consequently
\[
 w_x-w_v=-K_v(x-v)+r,\qquad
 |f_v^\top r|
 \le\frac{\beta^2\|f_v\|_\infty}{4}
        \mathbb E(d(B)-d(A))^2
 \le\frac{2\beta}{\omega_\beta}\mathbb E_pd^2.
\]
Since $f_v^\top K_v=\ell^\top$, this is exactly
\eqref{eq:comp-winner-bias}.
\end{proof}

\begin{proof}[Proof of \Cref{thm:comparative_sample_complexity_small_kappa_upper}]
Apply \Cref{def:corrected_winner_evaluator} with two independent
blocks of size $n$. Write $x(t)=\max_su(s)-u(t)$ for the true response
losses and $\Lambda=\log(1/\delta)$.
The minimum defining the preliminary estimate $\widehat v$ exists
by compactness and continuity. The true $x$ is
feasible, so the triangle inequality gives
$H(w_{\widehat v},w_x)\le2H(\widehat w,w_x)$. By
\Cref{lem:comp-winner-concentration} and
\eqref{eq:comp-winner-inversion}, with probability at least $1-\delta/2$,
\[
 \mathbb E_p\bigl[x-\widehat v-\mathbb E_p(x-\widehat v)\bigr]^2
 \le\frac{C(N+\Lambda)}{\beta^2\omega_\beta^2 n}.
\]
The corrected score $\widehat D$ uses the independent second block.
Conditional on the first block, the summands are independent and
bounded by \eqref{eq:comp-winner-influence}. Hoeffding's inequality
and \eqref{eq:comp-winner-bias} therefore give, with total probability
at least $1-\delta$,
\[
 |\widehat D-D(x)|
 \le C\left[
       \frac1{\beta \omega_\beta}\sqrt{\frac{\Lambda}{n}}
       +\frac{N+\Lambda}{\beta \omega_\beta^3n}
       \right].
\]
Thus $n\ge C_\beta(\Lambda/\varepsilon^2+N/\varepsilon)$ makes
the error at most $\varepsilon$; here $\varepsilon<1$ absorbs
$\Lambda/\varepsilon$ into $\Lambda/\varepsilon^2$. If the evaluator's
choice has larger loss, the loss difference is at most $\varepsilon$. The evaluator
therefore satisfies the additive guarantee, and hence every
$\kappa\ge1$ guarantee. The two blocks and integer rounding are
absorbed in $C_\beta$.
\end{proof}
\subsection{A sublinear dependence on the response-space size}
\label{app:relative-large-n}

The response identities make comparisons useful even when the mean win
rate alone does not determine the better model. If the same response
appears in several independent comparisons, the product of its labels
estimates a moment of its conditional win probability. Finitely many
such moments suffice to distinguish models whose expected losses differ
by more than a fixed accuracy. Estimating a moment of order $d$ costs
$N^{1-1/d}$ samples, which is sublinear in $N$ for every fixed $d$.
\Cref{lem:relative-moment-identification} shows that these moments
determine the loss gap to fixed accuracy, and
\Cref{lem:relative-moment-estimation} gives an estimator with the required
sample complexity.

Write $x(t)=\max_s u(s)-u(t)\in[0,1]$ for the loss of a response, and let
$X=x(T_1)$ and $Z=x(T_2)$, where $T_1\sim m_1$ and $T_2\sim m_2$ are
independent. Throughout this subsection, $Y=1$ means that the first
response wins. Define
\[
 g_\beta(v)=\frac{1}{1+e^{-\beta v}},
 \qquad
 s_\beta=\min_{|v|\le1}g_\beta'(v)
 =\frac{\beta}{4\cosh^2(\beta/2)}>0,
\]
and
\begin{align*}
 q_1(x)&=\mathbb E_Z g_\beta(Z-x),
 &q_2(z)&=\mathbb E_X g_\beta(z-X),\\
 \nu_1&=\mathcal L(q_1(X)),
 &\nu_2&=\mathcal L(q_2(Z)).
\end{align*}
Here $\mathcal L(V)$ denotes the probability distribution of a random
variable $V$. Both $q_1$ and $q_2$ are conditional probabilities of the
same event $Y=1$. The first is decreasing and the second is increasing.
Put $\Delta=\mathbb E Z-\mathbb E X=L_u(m_2)-L_u(m_1)$. Let $V_d$ be
the vector of raw moments $\mathbb E[q_j(X_j)^r]$, for $j\in\{1,2\}$
and $1\le r\le d$, where $X_1=X$ and $X_2=Z$.

\begin{lemma}[Conditional win probabilities identify the loss gap]
\label{lem:relative-moment-identification}
Fix the candidate distributions and consider two loss functions on the
same response space. Denote quantities for the second loss function by
primes. For every integer $d\ge1$,
\[
 s_\beta|\Delta-\Delta'|^2
 \le \frac{2}{\sqrt d}
       +2\cdot3^d\|V_d-V_d'\|_\infty.
\]
\end{lemma}
\begin{proof}
First, relate the loss gap to the distributions of the conditional win
probabilities. Couple $X,X'$ by their increasing quantiles: apply their
inverse cumulative distribution functions to the same uniform random
variable on $[0,1]$. Independently couple $Z,Z'$ in the same way. Set
$D=Z-X$ and $D'=Z'-X'$.
Since $D,D'\in[-1,1]$, strong monotonicity of $g_\beta$ gives
\begin{align*}
 s_\beta|\Delta-\Delta'|^2
 &\le s_\beta\mathbb E(D-D')^2\\
 &\le\mathbb E[(D-D')(g_\beta(D)-g_\beta(D'))]\\
 &=\mathbb E[(Z-Z')(q_2(Z)-q_2'(Z'))]\\
 &\quad-\mathbb E[(X-X')(q_1(X)-q_1'(X'))]\\
 &\le W_1(\nu_1,\nu_1')+W_1(\nu_2,\nu_2').
\end{align*}
Here $W_1(P,Q)$ is the minimum of $\mathbb E|A-B|$ over all joint
distributions of $A,B$ with marginal distributions $P,Q$; such a joint
distribution is called a coupling. For the last inequality, use
$|X-X'|,|Z-Z'|\le1$. The transformed quantile couplings attain $W_1$:
the two $q_1$ transforms are both decreasing, and the two $q_2$ transforms
are both increasing. This argument allows distributions with point
masses and does not require disjoint supports of the candidate models.

It remains to control $W_1$ by finitely many moments. If distributions
$P,Q$ on $[0,1]$ have their first $d$ moments within $\rho$, then
\[
 W_1(P,Q)\le d^{-1/2}+3^d\rho.
\]
To see this, let $f$ be $1$-Lipschitz with $f(0)=0$. Its Bernstein
polynomial
\[
 B_df(v)=\sum_{k=0}^d f(k/d)\binom dk v^k(1-v)^{d-k}
\]
has uniform approximation error at most $1/(2\sqrt d)$: if
$K\sim\operatorname{Bin}(d,v)$, then
$|B_df(v)-f(v)|\le\mathbb E|K/d-v|\le1/(2\sqrt d)$.
The sum of the absolute monomial coefficients is at most
$\sum_{k=0}^d\binom dk2^{d-k}=3^d$. Comparing expectations under $P,Q$
proves the bound through the identity
\[
 W_1(P,Q)=\sup_{f:\,\operatorname{Lip}(f)\le1}
             |\mathbb E_P f-\mathbb E_Q f|.
\]
For completeness, on $[0,1]$ both sides equal
$\int_0^1|F_P(v)-F_Q(v)|\,dv$. The quantile coupling attains this
integral for the transport cost. Integration by parts bounds the
difference of expectations by the same integral, with equality for an
absolutely continuous $f$ whose derivative is the sign of $F_Q-F_P$.
Applying this moment bound to both pairs of conditional-probability
distributions proves the claim.
\end{proof}

\begin{lemma}[Estimating conditional moments from repeated responses]
\label{lem:relative-moment-estimation}
Fix an integer $d\ge1$ and $\eta\in(0,1)$. There is a constant
$C_{d,\eta}$ such that, for every $N\ge3$ and $\delta\in(0,1/4]$, the
vector $V_d$ has an estimator satisfying
\[
 \Pr\{\|\widehat V_d-V_d\|_\infty\le\eta\}\ge1-\delta
\]
using at most $C_{d,\eta}N^{1-1/d}\log(1/\delta)$ comparisons, uniformly
over the candidate models and utilities.
\end{lemma}
\begin{proof}
We first obtain success probability $3/4$. Set $\tau=\eta/2$ and choose
$B\ge1$, depending only on $d,\eta$, such that
\[
 B\tau\ge1,
 \qquad
 \frac dB+\frac{2^d}{B^2}\le\frac{\eta^2}{32d}.
\]
Use $d$ independent groups of $b=\lceil BN^{1-1/d}\rceil$ comparisons.
For endpoint $j\in\{1,2\}$ write
$p_t=m_j(t)$ and $c_t=\Pr(Y=1\mid T_j=t)$. Let $K_{g,t}$ count samples
in group $g$ with $T_j=t$ and $Y=1$. For $1\le r\le d$, estimate
$M_r=\sum_t p_tc_t^r$ by
\[
 \widehat M_r
 =\sum_{t:p_t\ge\tau/N}p_t
       \prod_{g=1}^r\frac{K_{g,t}}{bp_t}.
\]
The same groups can estimate all moments for both endpoints. Removing
responses of probability less than $\tau/N$ discards total mass at most
$\tau$, and independence across groups gives
\[
 \mathbb E\widehat M_r
 =\sum_{t:p_t\ge\tau/N}p_tc_t^r,
 \qquad
 |\mathbb E\widehat M_r-M_r|\le\tau.
\]
Thus rare responses cause only a controlled bias, while their removal
prevents the inverse probability weights from becoming arbitrarily large.

For a retained response set
$U_t=p_t\prod_{g=1}^r K_{g,t}/(bp_t)$. Multinomial counting implies that,
for distinct retained responses $t,v$,
\[
 \mathbb E(U_tU_v)
 =p_tp_v(1-1/b)^r c_t^rc_v^r
 \le(\mathbb EU_t)(\mathbb EU_v).
\]
Therefore distinct summands have nonpositive covariance. Also,
$\mathbb E K_{g,t}^2\le(bp_tc_t)^2+bp_tc_t$. Expanding the product of
these second-moment bounds yields
\begin{align*}
 \operatorname{Var}(\widehat M_r)
 &\le\sum_{\ell=1}^r\binom r\ell b^{-\ell}
          \sum_{t:p_t\ge\tau/N}p_t^{2-\ell}\\
 &\le\frac dB+\frac{2^d}{B^2}.
\end{align*}
Indeed, the inner sum is at most $1$ for $\ell=1$, and at most
$N^{\ell-1}\tau^{2-\ell}$ for $\ell\ge2$. Since $\ell\le d$,
\[
 b^{-\ell}N^{\ell-1}
 \le B^{-\ell}N^{\ell/d-1}\le B^{-\ell}.
\]
The condition $B\tau\ge1$ bounds each remaining factor
$B^{-\ell}\tau^{2-\ell}$ by $B^{-2}$. This calculation explains the
exponent $1-1/d$: it makes even an order-$d$ coincidence estimable with
constant accuracy.

Chebyshev's inequality bounds the probability of stochastic error
greater than $\eta/2$ by $1/(8d)$ for each moment. A union bound over
$2d$ coordinates, together with the bias bound, gives simultaneous
accuracy $\eta$ with probability at least $3/4$.

Finally, repeat this construction independently $R$ times, where $R$
is the smallest odd integer at least $8\log(1/\delta)$, and take
coordinatewise medians. If a majority of batches are accurate in every
coordinate, all the medians are accurate. If $H$ is the number of failed
batches, independence and the bound $\Pr(\text{batch fails})\le1/4$
give, by Markov's inequality,
\[
 \Pr(H\ge R/2)
 \le3^{-R/2}\mathbb E3^H
 \le(\sqrt3/2)^R\le e^{-R/8}\le\delta.
\]
Because
$R\le10\log(1/\delta)$ and $b\le(B+1)N^{1-1/d}$, the total budget is at
most $10d(B+1)N^{1-1/d}\log(1/\delta)$.
\end{proof}

\begin{theorem}[Sublinear dependence on response-space size]
\label{thm:comparative_sublinear_response_space}
Fix $\beta>0$, a finite $\kappa\ge1$, and $\varepsilon\in(0,1)$.
There exist $\alpha\in[0,1)$ and $C>0$, depending only on
$\beta,\varepsilon$, such that for every $N\ge3$ and
$\delta\in(0,1/4]$,
\[
 n_{\mathrm{comp}}^\star(N,\beta,\varepsilon,\delta,\kappa)
 \le C N^\alpha\log\frac1\delta.
\]
The exponent and constant need not be uniform when $\beta,\varepsilon$
vary. The same budget guarantees additive regret:
\[
 L_u(\widehat m)\le\min_{j=1,2}L_u(m_j)+\varepsilon
 \quad\text{with probability at least }1-\delta.
\]
An admissible exponent is $\alpha=1-1/d$, where
$d=\lceil16/(s_\beta^2\varepsilon^4)\rceil$.
\end{theorem}
\begin{proof}
Use \Cref{def:conditional_moment_evaluator}, with its choices of
$d,\rho,\widehat V_d,\mathcal S_+,\mathcal S_-$. Put
$\alpha=1-1/d<1$. We prove additive regret at most $\varepsilon$,
which is sufficient for every $\kappa\ge1$.
Lemma~\ref{lem:relative-moment-identification} implies that
$\|V_d-V_d'\|_\infty\le\rho$ forces
$|\Delta-\Delta'|\le\varepsilon$.
The sets $\mathcal S_+,\mathcal S_-$ are compact by continuity of all
the moments and of $\Delta$.
If both sets are nonempty, their distance in the maximum norm exceeds
$\rho$: otherwise the preceding implication would contradict the gap
$2\varepsilon$ between their possible values of $\Delta$.

Lemma~\ref{lem:relative-moment-estimation} gives the accuracy event
$\|\widehat V_d-V_d\|_\infty\le\rho/4$ with probability at least
$1-\delta$. Distances to nonempty compact sets are continuous, so the
nearest-set rule in \Cref{def:conditional_moment_evaluator} is measurable.
On the accuracy event, the separation of the two sets ensures
that it chooses the better model whenever $|\Delta|>\varepsilon$.
When $|\Delta|\le\varepsilon$, either choice has additive regret at most
$\varepsilon$. Therefore, with probability at least $1-\delta$,
\[
 L_u(\widehat m)
 \le\min_{j=1,2}L_u(m_j)+\varepsilon
 \le\kappa\min_{j=1,2}L_u(m_j)+\varepsilon.
\]
The moment estimator uses at most
$C_{d,\rho/4}N^\alpha\log(1/\delta)$ comparisons, uniformly over the
candidate models. Both $d$ and $\rho$ depend only on $\beta,\varepsilon$.
\end{proof}

\subsection{Improved dependence on inverse temperature}
\label{app:relative-large-beta}

At large inverse temperature, comparisons with a substantial utility
gap are almost deterministic. Their rare outcomes contain information
about the magnitude of that gap, but evaluation may require only its
sign. A clipped score limits the contribution of large gaps while
preserving every decision required by the $(\kappa,\varepsilon)$
guarantee. \Cref{lem:relative-clipped-separation} uses this score to
separate the distributions of observations corresponding to opposite
required decisions. The distribution testing evaluator in
\Cref{def:comparison_testing_evaluator} then distinguishes these classes.
The clipped score is used to prove separation; its computation from
observations is not required.

\begin{lemma}[Separation by a clipped comparison score]
\label{lem:relative-clipped-separation}
Fix $\kappa\ge1$, $0<\varepsilon<1$, and
$\beta\varepsilon\ge2\kappa$, and put
\[
 r:=\frac{1-\varepsilon}{\kappa+\varepsilon}.
\]
For fixed candidate models, let $P_u$ be the distribution of one
comparative observation under utility $u$. If $u,v$ require opposite
decisions, meaning
\begin{align*}
 L_u(m_2)&>\kappa L_u(m_1)+\varepsilon,\\
 L_v(m_1)&>\kappa L_v(m_2)+\varepsilon,
\end{align*}
then
\[
 H^2(P_u,P_v)>\frac{e^{-\beta r}}{16e\pi^2}.
\]
\end{lemma}

\begin{proof}
Put $s=\max\{r,\beta^{-1}\}$ and define the odd clipping function
$f_s(z)=\min\{s,\max\{-s,z\}\}$. The assumptions imply $0<s<1$.
We first show that its population score has the correct sign with a
positive margin. For $A,B\in[0,1]$,
\begin{equation}\label{eq:relative-clip-pointwise}
 f_s(B-A)\ge sB-A+(1-s)AB.
\end{equation}
When $|B-A|\le s$, subtracting the right-hand side leaves
$(1-s)B(1-A)\ge0$. When $B-A\ge s$, the right-hand side is
increasing in $B$ and is at most $s-sA\le s$ at $B=1$.
When $B-A\le-s$, replace $B$ by its upper bound $A-s$;
the right-hand side plus $s$ is then
$(1-s)(A-1)(A-s)\le0$.

Now take independent $A,B\in[0,1]$ with means $a,b$, where
$b>\kappa a+\varepsilon$. Independence and
\eqref{eq:relative-clip-pointwise} give
\[
 \mathbb E f_s(B-A)\ge F_s:=sb-a+(1-s)ab.
\]
At $s=r$, substitution of $b>\kappa a+\varepsilon$ and completion
of the square yield
\begin{align*}
 F_r
 &>r\varepsilon-2r\varepsilon a+\kappa(1-r)a^2\\
 &\ge r\varepsilon-
 \frac{r^2\varepsilon^2}{\kappa(1-r)}
 \ge\frac{r\varepsilon}{2}.
\end{align*}
For the last step, $2r\varepsilon\le\kappa(1-r)$: after
multiplication by $\kappa+\varepsilon$, the difference between the
right-hand and left-hand sides is
$\kappa(\kappa-1)+2\varepsilon(\kappa-1)+2\varepsilon^2\ge0$.
Moreover,
\[
 \frac{F_s}{s}=b(1-a)-\frac{a(1-b)}s
\]
is nondecreasing in $s$. Hence
\begin{equation}\label{eq:relative-clip-margin}
 b>\kappa a+\varepsilon
 \quad\Longrightarrow\quad
 \mathbb E f_s(B-A)>\frac{s\varepsilon}{2}.
\end{equation}
Exchanging $A,B$ reverses the sign of this bound.

For independent $T_j\sim m_j$, apply this argument to
$A=\max_tu(t)-u(T_1)$ and $B=\max_tu(t)-u(T_2)$.
Thus the score
\[
 S_s(u):=\mathbb E f_s\bigl(u(T_1)-u(T_2)\bigr)
\]
satisfies $S_s(u)-S_s(v)>s\varepsilon$ for the two utilities in
the statement. It remains to relate this score gap to the
distance between the distributions of their comparative observations.

Define
$h(p)=f_s(\beta^{-1}\log(p/(1-p)))$, extending it continuously to
$p=0,1$. Writing $p=\sin^2\theta$, its derivative where clipping
is inactive is bounded by
\[
 \left|\frac{d}{d\theta}h(\sin^2\theta)\right|
 =\frac4\beta\cosh\!\left(\frac{\beta z}{2}\right)
 \le\frac4\beta e^{\beta s/2},
 \qquad z=\beta^{-1}\log\frac p{1-p}.
\]
The derivative vanishes where clipping is active, so this is a
global Lipschitz bound. Since
\[
 H\bigl(\operatorname{Ber}(\sin^2\theta),
        \operatorname{Ber}(\sin^2\phi)\bigr)
 =2\sin\frac{|\theta-\phi|}{2}
 \ge\frac2\pi|\theta-\phi|,
\]
we obtain
\[
 |h(p)-h(q)|\le\frac{2\pi}{\beta}e^{\beta s/2}
 H\bigl(\operatorname{Ber}(p),\operatorname{Ber}(q)\bigr).
\]
Every utility function induces the same response-pair probabilities
$m_1(i)m_2(j)$. Averaging this inequality over the pair and using
Cauchy--Schwarz gives
\[
 s\varepsilon<S_s(u)-S_s(v)
 \le\frac{2\pi}{\beta}e^{\beta s/2}H(P_u,P_v).
\]
Finally, put $T_0=\beta s=\max\{\beta r,1\}$. Then
$T_0\le\beta r+1$, and
\[
 \varepsilon T_0\ge\varepsilon,
 \qquad
 \varepsilon T_0\ge\beta\varepsilon r
 \ge\frac{2\kappa(1-\varepsilon)}{\kappa+\varepsilon}
 \ge1-\varepsilon.
\]
Consequently $\varepsilon T_0\ge1/2$, and squaring the preceding
distance bound proves the claimed separation.
\end{proof}

Separated classes of distributions can be distinguished by estimating
the distribution of observations accurately enough to rule out one
class. The following lemma gives the required bound on a finite
observation space. Estimating square roots of probabilities controls
errors near probability zero and avoids an additional factor of
$\log n$.

\begin{lemma}[Testing separated distribution classes]
\label{lem:relative-finite-alphabet-testing}
Let $\mathcal P_1,\mathcal P_2$ be two classes of distributions on
an alphabet of size $K$. Suppose
$H(P,Q)>\eta$ for every $P\in\mathcal P_1$, $Q\in\mathcal P_2$,
where $0<\eta\le1$. For $0<\delta\le1/4$, there is a test based on
at most
\[
 C\frac{K+\log(1/\delta)}{\eta^2}
\]
independent observations that returns $j$ with probability at least
$1-\delta$ whenever the true distribution belongs to $\mathcal P_j$.
Here $C$ is universal; the test may behave arbitrarily outside
$\mathcal P_1\cup\mathcal P_2$.
\end{lemma}

\begin{proof}
We first establish a concentration inequality for independent
counts $Z_i\sim\operatorname{Pois}(mp_i)$. A Poisson variable $Z$ of
mean $\lambda$ has moment-generating function
$\mathbb E e^{\theta Z}=\exp\{\lambda(e^\theta-1)\}$.
Exponential Markov, optimized at $\theta=\log(z/\lambda)$, bounds
the upper tail when $z\ge\lambda$ and the lower tail when
$z\le\lambda$ by $\exp\{-I_\lambda(z)\}$, where
$I_\lambda(z)=z\log(z/\lambda)-z+\lambda$ and endpoints are
interpreted by limits. This rate satisfies
\[
 z\log(z/\lambda)-z+\lambda
 \ge(\sqrt z-\sqrt\lambda)^2.
\]
For $\lambda>0$, the difference equals
$2\lambda y(y\log y-y+1)\ge0$, where $y=\sqrt{z/\lambda}$;
the zero cases follow by continuity or degeneracy. Applying the
upper and lower Chernoff tails therefore gives
\[
 \Pr\bigl((\sqrt Z-\sqrt\lambda)^2\ge t\bigr)\le2e^{-t}.
\]
Integrating this tail yields
$\mathbb E\exp((\sqrt Z-\sqrt\lambda)^2/2)\le3$.
Independence and Markov's inequality now imply, for any $0<\gamma<1$,
\begin{equation}\label{eq:relative-poisson-root-concentration}
 \Pr\left\{
 \left\|\sqrt{Z/m}-\sqrt p\right\|_2^2
 >\frac{2K\log3+2\log(1/\gamma)}m
 \right\}\le\gamma.
\end{equation}

Set $J=K\log3+\log(2/\delta)$, $m=18J/\eta^2$, and
$n=2\lceil m\rceil$. Given $n$ observations, draw
$M\sim\operatorname{Pois}(m)$ independently. If $M>n$, return an
arbitrary answer; otherwise use the first $M$ observations, with
counts $Z$, and set $\widehat p=Z/m$.
For analysis, append an independent infinite observation stream.
Its first $M$ observations have independent Poisson counts, as follows
by multiplying the Poisson probability mass function of $M$ by the
conditional multinomial probability mass function:
\[
 \Pr\{Z_i=z_i\text{ for all }i\}
 =e^{-m}\prod_i\frac{(mp_i)^{z_i}}{z_i!}
 =\prod_i e^{-mp_i}\frac{(mp_i)^{z_i}}{z_i!}.
\]
These counts coincide with the actual counts whenever $M\le n$. Thus the count
independence used in \eqref{eq:relative-poisson-root-concentration}
does not require conditioning on $M\le n$.
The Poisson upper-tail bound gives
\[
 \Pr(M>n)\le e^{-(2\log2-1)m}\le e^{-m/3}\le\delta/2.
\]
Equation~\eqref{eq:relative-poisson-root-concentration}, with
$\gamma=\delta/2$, shows that the ideal estimate satisfies
$\|\sqrt{\widehat p}-\sqrt p\|_2\le\eta/3$ except with probability
$\delta/2$. Although $\widehat p$ need not sum to one, this is an
ordinary Euclidean distance and obeys the triangle inequality.

Return $1$ if
\[
 \inf_{Q\in\mathcal P_1}
 \|\sqrt{\widehat p}-\sqrt Q\|_2\le\eta/3,
\]
and return $2$ otherwise, taking the infimum over the empty set
to be $+\infty$. On the accuracy event, membership of the true
distribution in $\mathcal P_1$ guarantees answer $1$. If it belongs to
$\mathcal P_2$, separation and the triangle inequality put its
distance from every $Q\in\mathcal P_1$ at least $2\eta/3$, so the
answer is $2$. The failure probability is at most $\delta$.
The rule is measurable because, at the fixed budget $n$, there
are only finitely many possible count vectors and an overflow
state. Finally, $n\le C(K+\log(1/\delta))/\eta^2$.
\end{proof}

\begin{theorem}[Improved exponential dependence on inverse temperature]
\label{thm:comparative_improved_temperature_exponent}
Fix $N\ge3$, a finite $\kappa\ge1$, $\varepsilon\in(0,1)$,
and $\delta\in(0,1/4]$. If $\beta\varepsilon\ge2\kappa$, then,
writing $\Lambda=\log(1/\delta)$,
\[
 n_{\mathrm{comp}}^\star(N,\beta,\varepsilon,\delta,\kappa)
 \le C(N^2+\Lambda)
 e^{\frac{\beta(1-\varepsilon)}{\kappa+\varepsilon}},
\]
where $C>0$ is universal.
\end{theorem}

\begin{proof}
Use the distribution testing evaluator in
\Cref{def:comparison_testing_evaluator}. Its classes
$\mathcal P_1,\mathcal P_2$ contain precisely the distributions of
comparative observations requiring decisions $1$ and $2$, respectively.
Outside both classes, either model is acceptable.
Lemma~\ref{lem:relative-clipped-separation} separates the classes
by squared Hellinger distance
$\eta^2=e^{-\beta(1-\varepsilon)/(\kappa+\varepsilon)}/(16e\pi^2)$.
A full comparative observation has at most $K=2N^2$ possible
values. Applying Lemma~\ref{lem:relative-finite-alphabet-testing}
therefore gives the stated comparative upper bound, uniformly
over the candidates and utilities.

\end{proof}

\section{Sample Complexity Lower Bounds for Demonstrations}
\label{app:demonstration-lower-bounds}

A lower bound must apply to every evaluator, regardless of its statistic
or computational cost. We construct utility functions that require
opposite choices but generate similar demonstration distributions. If the
sample is too small to distinguish these possibilities, no evaluator can
satisfy \eqref{eq:appendix-evaluation-goal} under both.

Two testing constructions describe distinct limitations of demonstration
data. The first hides the required decision in two responses with small
sampling probabilities. The second places an exceptional response in an
unknown candidate support. An evaluator valid for every utility must also
succeed when this exceptional response is chosen at random before
sampling. Together the constructions yield a lower bound valid at every
finite distortion; it is sharp when $\beta\le2\kappa$.

\subsection{Two informative responses}

Use $a,\gamma$ from \Cref{def:histogram_evaluator} and put
$H=\gamma^{-2}$. The elementary inequality
\[
 \max\{1,z^{-2}\}\le(1-e^{-z/2})^{-2}
 \le7\max\{1,z^{-2}\},\qquad z>0,
\]
shows that $G\le H\le7G$, where $G$ is defined in
\eqref{eq:demonstration-rate-factor}. This comparison follows directly
by applying the inequality to the two alternatives defining $\gamma$.

\begin{lemma}[Two informative responses]
\label{thm:gen_sample_complexity_lower}
For $\beta>0$, $N\ge3$, $\kappa\ge1$,
$\varepsilon\in(0,1)$, and $\delta\in(0,1/4]$,
\begin{equation}
\label{eq:gen_low_bound}
 n_{\mathrm{dem}}^\star
 \ge \frac{N-2}{2}\,H\,
 \log\frac{1}{4\delta(1-\delta)}.
\end{equation}
\end{lemma}

\begin{proof}
Take $\mathcal T=\{s,t,c_1,\ldots,c_{N-2}\}$ and candidate models
$m_1=\delta_s$, $m_2=\delta_t$, where $\delta_t$ denotes a point mass
at $t$. For
$0\le r<a$ and $\kappa r+\varepsilon<q\le1$, consider two loss
vectors that assign losses $(r,q)$ and $(q,r)$ to $(s,t)$ and zero
to every $c_j$. The validity requirement forces opposite decisions in
the two hypotheses. Their single-observation distributions $P,Q$ have
the same normalizer
\[
 Z=N-2+e^{-\beta r}+e^{-\beta q}
\]
and affinity
\[
 \rho:=\sum_v\sqrt{P(v)Q(v)}
 =\frac{N-2+2e^{-\beta(r+q)/2}}{Z}.
\]
For any test, the sum of its two error probabilities is at least
$1-\operatorname{TV}(P^{\otimes n},Q^{\otimes n})$.
Cauchy--Schwarz applied to
$|P-Q|=|\sqrt P-\sqrt Q|(\sqrt P+\sqrt Q)$ gives
$\operatorname{TV}(P,Q)\le\sqrt{1-\rho^2}$.
Affinities multiply under independent products, so errors at most
$\delta$ under both hypotheses require
\[
 2\delta\ge1-\sqrt{1-\rho^{2n}},
 \qquad
 n\ge\frac{\log(1/[4\delta(1-\delta)])}{-2\log\rho}.
\]
Since $-\log\rho\le(1-\rho)/\rho$ and
\[
 \frac{\rho}{1-\rho}
 =\frac{N-2+2e^{-\beta(r+q)/2}}
 {(e^{-\beta r/2}-e^{-\beta q/2})^2}
 \ge\frac{N-2}
 {(e^{-\beta r/2}-e^{-\beta q/2})^2},
\]
we obtain a lower bound by minimizing the last denominator over the
allowed pairs $(r,q)$. Two limiting choices suffice. First take $r=0$
and $q\downarrow\varepsilon$, giving denominator
$(1-e^{-\beta\varepsilon/2})^2$. Next take
$r=a-\eta$ and $q=1-\kappa\eta/2$ as $\eta\downarrow0$,
giving denominator $e^{-\beta a}(1-e^{-\beta(1-a)/2})^2$.
Both choices satisfy the strict validity gap before taking the limit.
Taking the larger lower bound proves \eqref{eq:gen_low_bound}.
\end{proof}

\begin{theorem}[Demonstration lower bound]
\label{thm:demonstration-lower}
For every $N\ge3$, $\beta>0$, finite $\kappa\ge1$,
$0<\varepsilon<1$, and $0<\delta\le1/4$,
\[
 n_{\mathrm{dem}}^\star(N,\beta,\varepsilon,\delta,\kappa)
 \ge cNG\log\frac1\delta,
\]
where $c>0$ is universal.
\end{theorem}

\begin{proof}
Apply \Cref{thm:gen_sample_complexity_lower}, using $H\ge G$,
$N-2\ge N/3$, and
$\log(1/[4\delta(1-\delta)])\asymp\log(1/\delta)$ uniformly for
$0<\delta\le1/4$.
\end{proof}

\subsection{Informative responses that may be unobserved}

There is also an unavoidable cost to locating informative responses.
A response with unusually low utility may be absent from the
demonstrations. Distinguishing which candidate assigns mass to that
response requires sufficiently many observations to identify which
candidate contains it; recovering the response itself is unnecessary.
The following construction quantifies this cost.

\begin{lemma}[A missing-response lower bound]
\label{lem:dem-missing-response}
For $N\ge3$, $\beta>0$, finite $\kappa\ge1$, and
$0<\varepsilon,\delta\le1/4$,
\[
 n_{\mathrm{dem}}^\star
 \ge cN\log\bigl(2\min\{N,\varepsilon^{-1}\}\bigr),
\]
with a universal constant $c>0$.
\end{lemma}

\begin{proof}
Put $K=\min\{\lfloor N/2\rfloor,\lfloor1/(2\varepsilon)\rfloor\}$.
Choose disjoint sets $A,B$ of size $K$ and candidates uniform on
$A,B$, respectively. For each $j\in A\cup B$, consider the loss
function that equals $1$ at $j$ and $0$ elsewhere. The two candidate
losses are $1/K$ and $0$. Since $1/K\ge2\varepsilon$, a valid
evaluator must identify which candidate does \emph{not} contain $j$,
regardless of $\kappa$.

Let $P_A,P_B$ be the distributions of the observations when the
exceptional response $j$
is chosen uniformly from $A,B$, once before collecting the sample.
Use $Q=\operatorname{Unif}(\mathcal T)^{\otimes n}$ as a reference.
Writing $w=e^{-\beta}$, $Z=N-1+w$, and $C_j$ for the count of $j$,
the likelihood ratio for a fixed exceptional response is
\[
 L_j=(N/Z)^n w^{C_j}.
\]
The mixture likelihood ratios are averages of $L_j$ over $A$ and $B$.
Under $Q$, the diagonal and off-diagonal moments give
\[
 \mathbb E_Q(L_A-L_B)^2
 =\frac2K\bigl[(1+b)^n-c_0^n\bigr]
 \le\frac2K(1+b)^n,
\]
where
\[
 b=\frac{(N-1)(1-w)^2}{Z^2}\le\frac1{N-1},
 \qquad c_0=\frac{N(N-2+2w)}{Z^2}\ge0.
\]
Indeed, the diagonal moment uses
$\mathbb E_Qw^{2C_j}=(1-(1-w^2)/N)^n$, and the off-diagonal
moment uses
$\mathbb E_Qw^{C_j+C_k}=(1-2(1-w)/N)^n$.
Cauchy--Schwarz and the density formula
$\TV(P_A,P_B)=\tfrac12\mathbb E_Q|L_A-L_B|$ now imply
\[
 \TV(P_A,P_B)\le\sqrt{\frac{(1+b)^n}{2K}}.
\]
An evaluator valid for every loss function has testing error at most
$\delta$
under both mixtures. For any test with acceptance event $E$, the sum
of its errors is $1-P_A(E)+P_B(E)\ge1-\TV(P_A,P_B)$.
Thus the total variation distance is at least $1-2\delta\ge1/2$.
If $K\ge4$, it follows that
\[
 n\ge\frac{\log(K/2)}{\log(1+b)}
 \ge(N-1)\log(K/2)
 \ge cN\log(2K).
\]
Here $K$ is within universal factors of
$\min\{N,\varepsilon^{-1}\}$. If $K\le3$, the desired logarithm
is bounded, and \Cref{thm:demonstration-lower} supplies the lower
bound $cN$, since its factor $G\ge1$.
\end{proof}

\begin{theorem}[Estimation and coverage lower bound for demonstrations]
\label{thm:demonstration-sharp-lower}
For every $N\ge3$, $\beta>0$, $0<\varepsilon,\delta\le1/4$, and
finite $\kappa\ge1$,
\[
 n_{\mathrm{dem}}^\star(N,\beta,\varepsilon,\delta,\kappa)
 \ge cN(A\Lambda+J),
\]
where $c>0$ is universal, $\Lambda=\log(1/\delta)$, and
\[
 A=\max\{1,(\beta\varepsilon)^{-2}\},\qquad
 J=\log\bigl(2\min\{N,\varepsilon^{-1}\}\bigr).
\]
\end{theorem}

\begin{proof}
The factor $G$ in \eqref{eq:demonstration-rate-factor} satisfies
$G\ge A$: it contains $(\beta\varepsilon)^{-2}$ and an exponential
term at least one. Thus \Cref{thm:demonstration-lower} gives the
lower bound $cNA\Lambda$, while \Cref{lem:dem-missing-response}
gives $cNJ$. The maximum of these two bounds is at least a universal
constant times $N(A\Lambda+J)$.
\end{proof}

\section{Sample Complexity Lower Bounds for Comparisons}
\label{app:comparative-lower-bounds}

The comparative lower bounds arise from small preference gaps and
uncertainty about response losses. We construct distributions of
observations that require opposite decisions but cannot be distinguished
with too few samples. Some constructions randomize the utility function
once before sampling; validity for every utility implies validity under
each such mixture. The first bound applies to every finite distortion.
Below the majority threshold, the need for repeated response identities
leads to stronger dependence on the response-space size.

Put $\Lambda=\log(1/\delta)$ and $h=\tanh(\beta/2)$. We use the
shift invariance from \Cref{app:evaluation-setup} to specify utilities
in $[-1,0]$ with maximum zero; adding one gives admissible utilities
in $[0,1]$ without changing the observations or candidate losses.
Unless specified otherwise, unused responses have utility zero.

\subsection{Every finite distortion}
\label{app:comparative-general-lower}

The following bound holds for every finite distortion because each hard
instance has a zero-loss candidate.

\begin{theorem}[Comparative lower bound]
\label{thm:comparative_sample_complexity_lower_bound_all_kappa}
For every $N\ge3$, $\beta>0$, $0<\varepsilon,\delta\le1/4$,
and finite $\kappa\ge1$,
\[
 n_{\mathrm{comp}}^\star(N,\beta,\varepsilon,\delta,\kappa)
 \ge c B,
\]
where $c>0$ is universal and
\[
 B=\frac{\Lambda}{\beta^2\varepsilon^2}
 +\min\left\{\frac{\Lambda}{\varepsilon^2},\;
             \frac{\sqrt{N\Lambda}+\Lambda}{\varepsilon}\right\}.
\]
\end{theorem}

\begin{proof}
The proof combines three testing problems: distinguishing small
preference gaps, observing rare informative responses, and identifying
an unknown subset of responses with positive loss. In every construction
one model has loss zero. If the other has loss
greater than $\varepsilon$, the evaluator must choose the zero-loss model,
regardless of the finite approximation factor $\kappa$.

\paragraph{Testing inequalities.}
For distributions $P_+,P_-$ that a test distinguishes with both errors at most
$\delta\le1/4$, retaining only the test's binary decision cannot increase
relative entropy. Consequently,
\begin{equation}\label{lb-direct-testing}
\KL(P_+\Vert P_-)\ge
(1-2\delta)\log\frac{1-\delta}{\delta}\ge c\Lambda.
\end{equation}
A related inequality compares both distributions with a common
reference distribution $Q$. If both errors are at most
$b\le65\delta/64$, then
\begin{equation}\label{lb-reverse-testing}
\KL(Q\Vert P_+)+\KL(Q\Vert P_-)\ge c\Lambda.
\end{equation}
Indeed, write $\rho(P_+,P_-)=\int\sqrt{dP_+\,dP_-}$ for the affinity.
The test gives $\TV(P_+,P_-)\ge1-2b$, whereas Cauchy--Schwarz gives
$\TV\le\sqrt{1-\rho^2}$. Thus $\rho\le2\sqrt{b(1-b)}$.
Jensen's inequality gives
\[
\rho\ge\exp\!\left[-\frac12\{
\KL(Q\Vert P_+)+\KL(Q\Vert P_-)\}\right].
\]
Consequently the left side of~\eqref{lb-reverse-testing} is at least
$-\log(4b(1-b))\ge c\log(1/\delta)$ on the stated range.
Randomized tests obey the same inequalities: append their independent
random seed to the observed sample, which does not change these divergences.

\paragraph{Small preference gaps.}
Take $m_1=\delta_a$, $m_2=\delta_b$, with utilities $(0,-2\varepsilon)$
under one hypothesis and $(-2\varepsilon,0)$ under the other. These are admissible
and force opposite decisions. Only the comparison label is random;
its distributions are $\Ber(\sigma(2\beta\varepsilon))$ and
$\Ber(\sigma(-2\beta\varepsilon))$. Their one-sample divergence is
\[
2\beta\varepsilon\tanh(\beta\varepsilon)
\le2\beta^2\varepsilon^2.
\]
Relative entropy adds over independent samples, so
\eqref{lb-direct-testing} implies
\begin{equation}\label{lb-point}
n\ge c\frac{\Lambda}{\beta^2\varepsilon^2}.
\end{equation}

\paragraph{Rare informative responses.}
Use three responses $a,b,c$, and set
\[
m_1=(1-2\varepsilon)\delta_c+2\varepsilon\delta_a,
\qquad
m_2=(1-2\varepsilon)\delta_c+2\varepsilon\delta_b.
\]
Under hypothesis $+$ only $b$ has utility $-1$; under hypothesis $-$
only $a$ does.
The losses are respectively $(0,2\varepsilon)$ and $(2\varepsilon,0)$.
The event that all $n$ observations have $t_i^1=t_i^2=c$ has probability
$(1-2\varepsilon)^{2n}$ under both hypotheses. Conditional on this
event, the observed sample has the same distribution under both hypotheses. The sum of the two testing errors is
therefore at least this probability, giving
\[
2\delta\ge(1-2\varepsilon)^{2n}.
\]
Since $\varepsilon,\delta\le1/4$, it follows that
\begin{equation}\label{lb-rare}
n\ge\frac{\log(1/(2\delta))}{-2\log(1-2\varepsilon)}
\ge c\frac{\Lambda}{\varepsilon}.
\end{equation}
This argument uses no property of the labels beyond their agreement
when both responses are the shared anchor.

\paragraph{An unknown subset of responses with positive loss.}

Put $K=\lfloor(N-1)/2\rfloor$ and assume for now that $K\ge64\Lambda$.
Let $A,B$ be disjoint sets of $K$ responses, with a shared anchor $c$.
Choose
\begin{equation}\label{lb-parameters}
p=\max\{2\varepsilon,4\sqrt{\Lambda/K}\},\qquad
s=2\varepsilon/p,\qquad w=s/K,
\end{equation}
so $p\le1/2$ and $s\le1$, and define
\[
m_1=(1-s)\delta_c+s\Unif(A),\qquad
m_2=(1-s)\delta_c+s\Unif(B).
\]
We use two priors, that is, two probability distributions over utility
functions, drawn once before sampling. Under prior $+$, assign each
response in $B$ utility $-1$ independently
with probability $p$; every other utility is zero. Under prior $-$,
instead do this on $A$. Thus the evaluator must determine which candidate support contains
responses with loss one. All unused responses have utility zero.

The candidate with positive loss has loss $wH$, where $H\sim\Bin(K,p)$, and its mean is
$2\varepsilon$. A Chernoff bound gives
\[
\eta:=\Pp\{wH\le\varepsilon\}
\le e^{-pK/8}\le e^{-4\Lambda}=\delta^4\le\delta/64.
\]
Averaging over the random utility functions gives two distributions
$P_+,P_-$ of the observed sample. A uniformly valid evaluator induces
a test between them with both errors at most
$b=\delta+\eta\le65\delta/64$: utility realizations for which the decision is not forced contribute
at most their prior probability $\eta$ to either error.

Let $Q$ have the same response distribution and all utilities zero,
so its signed labels $R=2y-1$ are independent fair coins. Conditional on
all sampled identities, the likelihood ratio $dP_+/dQ$ factors over
responses in $B$. A response observed $r$ times contributes the factor
\[
1+p(V_r-1),\qquad V_r=\prod_{i=1}^r(1+hR_i),
\qquad
\E_QV_r=1,\quad \E_Q(V_r-1)^2=(1+h^2)^r-1.
\]
The analogous factors for $P_-$ use $1-hR_i$ on responses in $A$.
Because $p(V_r-1)\ge-1/2$, the elementary inequality
$-\log(1+x)+x\le x^2$ for $x\ge-1/2$ bounds the contribution of one response identity to the
relative entropy from $Q$ by $p^2[(1+h^2)^r-1]$.
Each response in $A$ or $B$ has count $\Bin(n,w)$. Taking expectations and
using $h\le1$ therefore yields
\begin{equation}\label{lb-mixture-kl}
\KL(Q\Vert P_+)+\KL(Q\Vert P_-)
\le2p^2K\bigl[(1+w)^n-1\bigr].
\end{equation}
The counts need not be independent: the logarithm separates the groups,
and only their individual expectations are used.

Suppose $n\le c_0\Lambda/(p\varepsilon)$ for a sufficiently small
universal $c_0>0$. Since $p^2K\ge16\Lambda$,
\[
nw=\frac{2n\varepsilon}{pK}
\le\frac{2c_0\Lambda}{p^2K}\le c_0/8.
\]
Using $(1+w)^n\le e^{nw}$ and $e^x-1\le Cx$ for $0\le x\le1$,
the right side of~\eqref{lb-mixture-kl} is at most
$Cnp\varepsilon\le Cc_0\Lambda$.
For sufficiently small $c_0$, this contradicts~\eqref{lb-reverse-testing}.
We conclude that
\begin{equation}\label{lb-hidden}
n\ge c\frac{\Lambda}{p\varepsilon}
\ge c\min\left\{\frac{\Lambda}{\varepsilon^2},
\frac{\sqrt{K\Lambda}}{\varepsilon}\right\},
\qquad K\ge64\Lambda.
\end{equation}

\paragraph{Combining the bounds.}

Write
\[
F_N=\min\left\{\frac{\Lambda}{\varepsilon^2},
\frac{\sqrt{N\Lambda}+\Lambda}{\varepsilon}\right\}.
\]
For $N\ge3$, we have $1\le K$ and $N\le4K$. If $K<64\Lambda$,
then $F_N\le C\Lambda/\varepsilon$, so~\eqref{lb-rare} gives
$n\ge cF_N$. If $K\ge64\Lambda$, then
$\sqrt{N\Lambda}+\Lambda\le C\sqrt{K\Lambda}$, and
\eqref{lb-hidden} gives the same conclusion.
Combining with~\eqref{lb-point}, and using that the maximum of two
nonnegative quantities is at least half their sum, proves
\[
n\ge c\left[\frac{\Lambda}{\beta^2\varepsilon^2}+F_N\right].
\]
This is the claimed lower bound for every finite $\kappa\ge1$.
\end{proof}

\subsection{Lower bounds below the majority threshold}
\label{app:comparative-below-threshold}

Below the majority threshold, a fair comparison label is compatible
with a forced decision. To see this, assign a constant loss to one
candidate and a random zero-or-one loss to the other. The two
assignments can be interchanged without changing the mean comparison
label, while reversing the required decision. Repeated identities
are necessary to distinguish these assignments because they reveal
variation in response losses.

\begin{lemma}[A fair comparison with unequal losses]
\label{lem:comp-fair-loss-mixture}
For $\beta>0$, define
\[
 q_\beta(a)
 :=\frac{\tanh(\beta a/2)}
 {\tanh(\beta a/2)+\tanh(\beta(1-a)/2)},
 \qquad 0\le a\le1,
\]
and, for $\kappa\ge1$, put
\[
 M_\beta(\kappa)
 :=\max_{0\le a\le1}\{q_\beta(a)-\kappa a\}.
\]
Then
\[
 \sup_{0<a\le1}\frac{q_\beta(a)}a
 =\frac{\beta}{2\tanh(\beta/2)}=\kb,
 \qquad
 M_\beta(\kappa)>0
 \quad\Longleftrightarrow\quad \kappa<\kb.
\]
Moreover, if $A=a$ surely and $B\sim\operatorname{Ber}(q_\beta(a))$,
then
\[
 \mathbb E\tanh\!\left(\frac\beta2(B-A)\right)=0,
 \qquad
 \mathbb EB-\kappa\mathbb EA=q_\beta(a)-\kappa a.
\]
\end{lemma}
\begin{proof}
The definition of $q_\beta(a)$ makes the positive and negative
comparison biases cancel:
\[
 q_\beta(a)\tanh\!\left(\frac\beta2(1-a)\right)
 -(1-q_\beta(a))\tanh\!\left(\frac\beta2a\right)=0.
\]
To identify the threshold, use the equivalent expression
\[
 q_\beta(a)
 =\frac12+\frac{\sinh(\beta(a-1/2))}{2\sinh(\beta/2)}.
\]
It gives $q_\beta(0)=0$ and
\[
 q_\beta'(a)
 =\frac{\beta\cosh(\beta(a-1/2))}{2\sinh(\beta/2)}
 \le\frac{\beta}{2\tanh(\beta/2)}=\kb,
 \qquad q_\beta'(0)=\kb.
\]
Thus $q_\beta(a)\le\kb a$, with
$q_\beta(a)/a\to\kb$ as $a\downarrow0$. This proves the supremum
identity. If $\kappa\ge\kb$, the maximand defining $M_\beta(\kappa)$
is nonpositive and vanishes at zero. If $\kappa<\kb$, its derivative
at zero is positive, so its maximum is positive.
\end{proof}

\begin{lemma}[A gap-dependent obstruction from repeated responses]
\label{lem:comp-birthday-gap}
Fix $\beta>0$, $1\le\kappa<\kb$, $N\ge3$, and $0<\delta\le1/4$.
Put $\Lambda=\log(1/\delta)$ and
$K=\lfloor(N-1)/2\rfloor$. For every
$0<\varepsilon<M_\beta(\kappa)$, write
$g=M_\beta(\kappa)-\varepsilon>0$.
Every sample size $n$ attaining the required distortion guarantee
satisfies
\begin{equation}
\label{eq:comp-birthday-gap}
 n(n-1)\ge K\left(1-2\delta-2e^{-2Kg^2}\right).
\end{equation}
In particular,
\begin{equation}
\label{eq:comp-birthday-large-n}
 N\ge\frac{5\Lambda}{g^2}
 \quad\Longrightarrow\quad
 n_{\mathrm{comp}}^\star
 (N,\beta,\varepsilon,\delta,\kappa)
 \ge\frac16\sqrt{N\Lambda}.
\end{equation}
\end{lemma}
\begin{proof}
Choose a maximizer $a$ in the definition of $M_\beta(\kappa)$ and
write $q=q_\beta(a)$. Take disjoint response sets $A,B$ of size $K$,
an additional response $c$, and candidates
\[
 m_1=\operatorname{Unif}(A),\qquad
 m_2=\operatorname{Unif}(B).
\]
Use losses $x(t)\in[0,1]$ and set $u(t)=1-x(t)$, with $x(c)=0$;
all unused responses also have loss zero. Then $\max_tu(t)=1$,
so $L_u(m_i)=\mathbb E_{m_i}x(t)$.

Under prior $+$, put $x(t)=a$ on $A$ and assign independent
$\operatorname{Ber}(q)$ losses to the responses in $B$. Under prior
$-$, interchange these assignments. Draw the utility once and hold
it fixed throughout the experiment. Under prior $+$ the losses are
$(a,\overline X)$, where
$\overline X=K^{-1}\operatorname{Bin}(K,q)$; under prior $-$ their
order is reversed. Since
\[
 q-\kappa a-\varepsilon=g,
\]
Hoeffding's inequality gives
\[
 \eta:=\Pr\{\overline X\le\kappa a+\varepsilon\}
 \le e^{-2Kg^2}.
\]
Except on this event, only $m_1$ is acceptable under prior $+$ and
only $m_2$ is acceptable under prior $-$. Consequently, any uniformly
valid evaluator distinguishes the resulting sample distributions $P_+,P_-$
with the sum of its two errors at most $2\delta+2\eta$.

Let $E$ be the event that no response identity repeats on either side
of the $n$ comparisons. The response identities have the same distribution under
both priors. Conditional on these identities and $E$, each random
loss is used once. \Cref{lem:comp-fair-loss-mixture} shows that
each label is a fair coin; independence of the random losses makes
these labels independent. Hence the conditional distributions of the complete observed samples
coincide. The sum of the testing errors is therefore at least
$\Pr(E)$, including for randomized evaluators. A union bound over
pairs of observations on each side gives
\[
 2\delta+2\eta\ge\Pr(E)
 \ge1-\frac{n(n-1)}K,
\]
which proves~\eqref{eq:comp-birthday-gap}.

For the confidence-dependent refinement, assume $N\ge5\Lambda/g^2$.
Since $K\ge N/4$ and $\delta\le1/4$,
\[
 \eta\le e^{-Ng^2/2}\le\delta^{5/2}\le\delta/8.
\]
If $n\le K/2$, the exact no-repeat probability and
$\log(1-z)\ge-2z$ for $0\le z\le1/2$ give
\[
 \frac{9\delta}{4}\ge\Pr(E)
 =\left[\prod_{j=0}^{n-1}\left(1-\frac jK\right)\right]^2
 \ge\exp\!\left(-\frac{2n(n-1)}K\right).
\]
Thus
\[
 n(n-1)\ge\frac K2\log\frac4{9\delta}
 \ge\frac{K\Lambda}{6}\ge\frac{N\Lambda}{24}.
\]
Here $\log(4/(9\delta))\ge\Lambda/3$ for $\delta\le1/4$.
If $n>K/2$, then $n>N/8$; because $g\le1$ and $N\ge5\Lambda$,
this also implies $n\ge\sqrt{N\Lambda}/6$. Both cases
prove~\eqref{eq:comp-birthday-large-n}.
\end{proof}

\begin{theorem}[Comparative lower bound below the majority threshold]
\label{thm:comparative_sample_complexity_small_kappa_lower}
Fix $\beta>0$ and $1\le\kappa<\kb$. There exist
$\varepsilon_0=\varepsilon_0(\beta,\kappa)>0$ and $c_\beta>0$
such that, for every $N\ge3$, $0<\varepsilon\le\varepsilon_0$, and
$0<\delta\le1/4$,
\[
 n_{\mathrm{comp}}^\star(N,\beta,\varepsilon,\delta,\kappa)
 \ge c_\beta\left(
 \frac{\log(1/\delta)}{\varepsilon^2}
 +\sqrt{N\log(1/\delta)}\right).
\]
The constant $c_\beta$ depends only on $\beta$.
\end{theorem}
\begin{proof}
\Cref{thm:comparative_sample_complexity_lower_bound_all_kappa}
gives a universal $c_0>0$ such that, for $\varepsilon,\delta\le1/4$,
\begin{equation}
\label{eq:comp-below-point-obstruction}
 n_{\mathrm{comp}}^\star
 \ge\frac{c_0\Lambda}{\beta^2\varepsilon^2},
 \qquad\Lambda=\log(1/\delta).
\end{equation}
Put $M=M_\beta(\kappa)>0$ and choose
\[
 \varepsilon_0
 =\min\left\{\frac14,\frac M2,
              \sqrt{\frac{c_0M}{2\beta^2}}\right\}.
\]
Then $g=M-\varepsilon\ge M/2$. If $N\ge5\Lambda/g^2$,
\Cref{lem:comp-birthday-gap} gives
$n_{\mathrm{comp}}^\star\ge\sqrt{N\Lambda}/6$.
Otherwise~\eqref{eq:comp-below-point-obstruction} and the choice of
$\varepsilon_0$ imply
\[
 n_{\mathrm{comp}}^\star
 \ge\frac{2\Lambda}{M}\ge\frac\Lambda g
 >\frac1{\sqrt5}\sqrt{N\Lambda}.
\]
Thus the square-root lower bound holds for every $N\ge3$:
when there are too few responses for the mixture to concentrate,
the small preference-gap obstruction already costs more.
Combining it with~\eqref{eq:comp-below-point-obstruction} proves the
claim with
\[
 c_\beta=\frac12\min\left\{\frac{c_0}{\beta^2},\frac16\right\}.
\]
\end{proof}

\subsection{A stronger lower bound at large inverse temperature}
\label{app:comparative-triple-lower}

The dependence on $N$ below the majority threshold can be stronger than
the $\sqrt N$ lower bound of
\Cref{thm:comparative_sample_complexity_small_kappa_lower}. When $\beta$
is large relative to $\kappa$, two distributions over response losses
can have equal first and second conditional comparison moments while
requiring opposite decisions. They remain indistinguishable until a
response occurs three times, which raises the lower-bound exponent
of $N$ to $2/3$.

\begin{theorem}[Comparative lower bound for large inverse temperature]
\label{thm:comp-large-beta}
Fix a finite $\kappa\ge1$ and suppose
\[
\beta\ge64\kappa^2,
\qquad
0<\varepsilon\le\frac{1}{128\kappa^2},
\qquad
0<\delta\le\frac14.
\]
If
\[
N-2\ge8192\kappa^6\log 8,
\]
then
\[
n^\star_{\mathrm{comp}}
(N,\beta,\varepsilon,\delta,\kappa)
\ge
\left(\frac32\right)^{1/3}(N-2)^{2/3}.
\]
In particular, for fixed parameters satisfying these conditions, the sample complexity is $\Omega(N^{2/3})$ as $N\to\infty$.
\end{theorem}
\begin{proof}
We construct two distributions over utility functions. With high
probability, they require opposite model selections. Nevertheless,
the conditional distributions of the labels agree whenever every
sampled response from the second candidate appears at most twice.

\paragraph{1. Moment-matching priors.}
Put
\[
K=N-2,\qquad
b=\frac{1}{16\kappa^2},\qquad
q=\frac{1}{2\kappa}.
\]
Take
\[
\mathcal T=\{a,c,s_1,\ldots,s_K\},
\qquad
m_1=\delta_a,
\qquad
m_2=\frac1K\sum_{j=1}^K\delta_{s_j},
\]
where $\delta_x$ denotes a point mass at $x$.
In both priors, set $u(a)=-b$ and $u(c)=0$.

To specify the remaining utilities, define
\[
v=\tanh\!\left(\frac{\beta(1-b)}2\right),
\qquad
z_0=-\tanh\!\left(\frac{\beta b}2\right),
\qquad
F(z)=b+\frac2\beta\operatorname{artanh}(z).
\]
The map $F$ converts a comparison bias into a response loss:
\[
F(z_0)=0,\qquad F(0)=b,\qquad F(v)=1.
\]
Consider the probability distributions
\begin{align*}
\nu_+
&=(1-q)\delta_{z_0}
  +q\left(\frac34\delta_{v/3}+\frac14\delta_v\right),\\
\nu_-
&=(1-q)\delta_{z_0}
  +q\left(\frac14\delta_0+\frac34\delta_{2v/3}\right).
\end{align*}
Their first two moments agree. Indeed, the two components inside
parentheses both have first moment $v/2$ and second moment $v^2/3$.

Under prior $+$ or $-$, draw $Z_1,\ldots,Z_K$ independently from
$\nu_+$ or $\nu_-$, respectively, and set
\[
u(s_j)=-F(Z_j).
\]
Draw the utility function once and hold it fixed throughout sampling.
Every realization satisfies $u:\mathcal T\to[-1,0]$ and
$\max_{t\in\mathcal T}u(t)=0$, since $u(c)=0$.

For a comparative observation $(t_i^1,t_i^2,y_i)$, we have
$t_i^1=a$. Writing $R_i=2y_i-1$, the Bradley--Terry model gives
\[
\mathbb E[R_i\mid t_i^2=s_j,Z_j]
=
\tanh\!\left(\frac{\beta}{2}[F(Z_j)-b]\right)
=Z_j.
\]
Thus $\nu_+$ and $\nu_-$ describe the conditional comparison biases
of the second model's responses.

\paragraph{2. Separation of the required decisions.}
For every utility realization,
\[
L_u(m_1)=b,
\qquad
L_u(m_2)=\overline L
:=\frac1K\sum_{j=1}^K F(Z_j).
\]
Under prior $+$, the atom at $v$ has loss one, so
\[
\mathbb E_+\overline L
\ge\frac q4
=\frac1{8\kappa}
=2\kappa b.
\]
Under prior $-$, every nonzero loss is at most
\[
F(2v/3)
\le b+\frac2\beta\operatorname{artanh}(2/3)
=b+\frac{\log5}{\beta}
\le\frac32b.
\]
The last inequality follows from $\beta\ge64\kappa^2$.
Consequently,
\[
\mathbb E_-\overline L
\le\frac32qb
=\frac{3b}{4\kappa}.
\]

Only $m_1$ is acceptable when
$\overline L>\kappa b+\varepsilon$, whereas only $m_2$ is
acceptable when $\overline L<(b-\varepsilon)/\kappa$.
Since $\varepsilon\le b/8$,
\begin{align*}
\mathbb E_+\overline L-(\kappa b+\varepsilon)
&\ge\frac{b}{8\kappa},\\
\frac{b-\varepsilon}{\kappa}-\mathbb E_-\overline L
&\ge\frac{b}{8\kappa}.
\end{align*}
Hoeffding's inequality therefore bounds the probability of a
non-forced utility realization under either prior by
\[
\eta
:=
\exp\!\left(-\frac{Kb^2}{32\kappa^2}\right)
=
\exp\!\left(-\frac{K}{8192\kappa^6}\right).
\]

Let $P_+$ and $P_-$ denote the resulting mixture distributions
of $S_{\mathrm{comp}}^n$. Any uniformly valid evaluator
$\widehat A$ induces a test between these mixtures with
\begin{equation}
\label{eq:large-beta-error-upper}
P_+(\widehat m=m_2)+P_-(\widehat m=m_1)
\le2\delta+2\eta.
\end{equation}
Here forced utility realizations contribute error at most $\delta$;
the remaining realizations contribute at most their prior mass.

\paragraph{3. Indistinguishability before a triple occurrence.}
Let
\[
C_j=\sum_{i=1}^n\mathbf 1\{t_i^2=s_j\},
\qquad
E=\left\{\max_{1\le j\le K}C_j\le2\right\}.
\]
The response identities have the same distribution under both priors.
Conditional on these identities, a response with bias $z$ observed
$r$ times produces any specified signed-label sequence
$(w_1,\ldots,w_r)\in\{-1,1\}^r$ with probability
\[
\prod_{\ell=1}^r\frac{1+w_\ell z}{2}.
\]
This is a polynomial in $z$ of degree at most $r$.
Because $\nu_+$ and $\nu_-$ match moments through degree two,
its expectation is identical under the two priors whenever $r\le2$.
The latent biases are independent across responses, so the entire
conditional label distributions agree on $E$.

Thus $P_+$ and $P_-$ restricted to $E$ coincide, and every test,
including a randomized one, satisfies
\begin{equation}
\label{eq:large-beta-error-lower}
P_+(\widehat m=m_2)+P_-(\widehat m=m_1)
\ge\Pr(E).
\end{equation}
For each triple of sample indices, the probability that all three
second-model responses coincide is $K^{-2}$.
A union bound gives
\[
\Pr(E)\ge1-\frac{\binom n3}{K^2}.
\]
Combining this with
\eqref{eq:large-beta-error-upper}--\eqref{eq:large-beta-error-lower},
we obtain
\[
2\delta+2\eta
\ge1-\frac{\binom n3}{K^2}.
\]
Our assumption on $K$ gives $\eta\le1/8$.
Since $\delta\le1/4$, it follows that
\[
\binom n3\ge\frac{K^2}{4}.
\]
Finally, $\binom n3\le n^3/6$ yields
\[
n\ge\left(\frac32\right)^{1/3}K^{2/3}.
\]
\end{proof}

\section{Proofs of the Main Results}
\label{app:main-proofs}

The upper and lower bounds now give the sample-complexity statements in
\Cref{thm:gen_sample_complexity,thm:comparative_sample_complexity}.
Their dependence on response-space size determines which distortions
are achievable with a uniform sample budget, proving
\Cref{thm:optimal_distortion}. Comparing the two sample complexities then
proves \Cref{thm:relative_sample_efficiency}. In the majority regime,
matching bounds reduce this comparison to a single threshold.

\subsection{Sample complexity}
\label{app:sample-complexity-proofs}

\begin{proof}[Proof of \Cref{thm:gen_sample_complexity}]
Combine \Cref{thm:demonstration-upper,thm:demonstration-lower}.
The lower bound is $cNG\log(1/\delta)$ and the upper bound is
$CNG\log(2N/\delta)$, with the same factor $G$ and universal constants.
\end{proof}

\begin{proof}[Proof of \Cref{thm:comparative_sample_complexity}]
For $\kappa\ge\kb$, combine
\Cref{thm:comparative_sample_complexity_large_kappa,thm:comparative_sample_complexity_lower_bound_all_kappa}.
Both constants are universal, so the result is $\Theta(B)$ throughout
the stated range. For $1\le\kappa<\kb$, combine
\Cref{thm:comparative_sample_complexity_small_kappa_lower,thm:comparative_sample_complexity_small_kappa_upper},
using the lower bound's choice of $\varepsilon_0(\beta,\kappa)$.
Both bounds hold for every $N\ge3$.
\end{proof}

\subsection{Uniform distortion}
\label{app:optimal-distortion-corollary}
The sample-complexity bounds imply \Cref{thm:optimal_distortion}. A
distortion is achievable uniformly over response spaces precisely when
a sample budget independent of their size suffices.

\begin{proof}[Proof of \Cref{thm:optimal_distortion}]
Fix $\beta>0$. For every finite $\kappa\ge1$,
\Cref{thm:gen_sample_complexity} with
$\varepsilon=\delta=1/4$ gives
\[
 n_{\mathrm{dem}}^\star(N,\beta,1/4,1/4,\kappa)
 \ge c_{\beta,\kappa}N,
 \qquad c_{\beta,\kappa}>0.
\]
This diverges with $N$, so no finite demonstration distortion admits
a sample budget independent of $N$.

For comparisons, set $\kappa=\kb$. Given any
$\varepsilon,\delta\in(0,1)$, put
$\varepsilon'=\min\{\varepsilon,1/4\}$ and
$\delta'=\min\{\delta,1/4\}$.
The first part of \Cref{thm:comparative_sample_complexity}
and the first alternative in its minimum give
\[
 n_{\mathrm{comp}}^\star(N,\beta,\varepsilon',\delta',\kb)
 \le C\frac{\log(1/\delta')}{(\varepsilon')^2}
       (1+\beta^{-2}),\qquad N\ge3.
\]
This budget is independent of $N$, and its guarantee implies the
one required at $(\varepsilon,\delta)$. If $N<3$, adjoin dummy
responses with utility equal to the old maximum and probability zero
under both candidates
until the space has size three. Neither the maximum utility, the
candidate losses, nor the comparison-data distribution changes. Thus $\kb$
is achievable uniformly over all finite response spaces.

Finally, fix any $1\le\kappa<\kb$. Choose a fixed
$0<\varepsilon\le\varepsilon_0(\beta,\kappa)$ and $\delta=1/4$.
The second part of \Cref{thm:comparative_sample_complexity}
gives $n_{\mathrm{comp}}^\star=\Omega_\beta(\sqrt N)$ as
$N\to\infty$. Consequently no such $\kappa$ has an $N$-independent
sample budget. These three observations prove
\[
 \kappa_{\mathrm{dem}}^\star=\infty,
 \qquad \kappa_{\mathrm{comp}}^\star=\kb.
\]
\end{proof}

\subsection{Relative sample efficiency}
\label{app:relative-efficiency}

Two mechanisms favor comparisons. With the other parameters fixed,
comparisons require a sublinear number of observations as the response
space grows, whereas demonstrations require at least a linear number.
At large inverse temperature, the best comparative upper bound also has
a smaller exponential rate than the demonstration lower bound. We first
quantify these advantages, then use matching bounds to describe the
majority regime, where either data type can be more efficient.

\subsubsection{Asymptotic advantages of comparisons}

\begin{corollary}[Relative rates for large response spaces and inverse temperatures]
\label{cor:relative-asymptotic-rates}
Let $N\ge3$, $\beta>0$, finite $\kappa\ge1$,
$0<\varepsilon<1$, and $0<\delta\le1/4$, and put
$\Lambda=\log(1/\delta)$.
\begin{enumerate}
\item For $d=\lceil16/(s_\beta^2\varepsilon^4)\rceil$, where
$s_\beta=\beta/[4\cosh^2(\beta/2)]$, there is a constant
$C_{\beta,\varepsilon}>0$ such that
\[
 \frac{n_{\mathrm{comp}}^\star}{n_{\mathrm{dem}}^\star}
 \le C_{\beta,\varepsilon}N^{-1/d}.
\]
The constant is independent of $N,\kappa,\delta$.
\item If $\beta\varepsilon\ge2\kappa$, then
\[
 \frac{n_{\mathrm{comp}}^\star}{n_{\mathrm{dem}}^\star}
 \le C\frac{N^2+\Lambda}{N\Lambda}
 \exp\!\left\{-\frac{\beta\varepsilon(1-\varepsilon)}
 {\kappa(\kappa+\varepsilon)}\right\},
\]
where $C>0$ is universal.
\end{enumerate}
Consequently, with all other parameters fixed, the ratio tends to zero
both as $N\to\infty$ and as $\beta\to\infty$.
\end{corollary}

\begin{proof}
By \Cref{thm:demonstration-lower}, the denominator is at least
$cNG\Lambda$. For the first assertion, $G\ge1$, whereas
\Cref{thm:comparative_sublinear_response_space} bounds the numerator by
$C_{\beta,\varepsilon}N^{1-1/d}\Lambda$.
For the second assertion, use
$G\ge e^{\beta(1-\varepsilon)/\kappa}$ and divide the upper bound in
\Cref{thm:comparative_improved_temperature_exponent} by the resulting
lower bound. The difference between the exponential rates is
\[
 \frac{\beta(1-\varepsilon)}{\kappa}
 -\frac{\beta(1-\varepsilon)}{\kappa+\varepsilon}
 =\frac{\beta\varepsilon(1-\varepsilon)}
 {\kappa(\kappa+\varepsilon)}.
\]
Both limiting conclusions follow because the displayed rates are
strictly positive when the remaining parameters are fixed.
\end{proof}

\subsubsection{Sharp demonstration complexity for large distortion}
\label{app:dem-majority-sharp}

When $\beta\le2\kappa$, the clipped-score upper bound matches both
obstructions identified for demonstrations: estimating candidate losses
and observing enough informative responses. This gives the sharper
form of \Cref{thm:gen_sample_complexity} needed for the relative-efficiency
threshold.

\begin{theorem}[Sharp demonstration complexity for large distortion]
\label{thm:dem-majority-sharp}
For every $N\ge3$, $\beta>0$, $0<\varepsilon,\delta\le1/4$, and
finite $\kappa\ge1$ satisfying $\beta\le2\kappa$, put
\[
 A=\max\{1,(\beta\varepsilon)^{-2}\},\qquad
 \Lambda=\log(1/\delta),\qquad
 J=\log\bigl(2\min\{N,\varepsilon^{-1}\}\bigr).
\]
Then
\[
 n_{\mathrm{dem}}^\star(N,\beta,\varepsilon,\delta,\kappa)
 =\Theta\bigl(N[A\Lambda+J]\bigr),
\]
with universal implicit constants. In particular, this strengthens
\Cref{thm:gen_sample_complexity} throughout $\kappa\ge\kb$.
\end{theorem}

\begin{proof}
Combine \Cref{thm:demonstration-sharp-upper,thm:demonstration-sharp-lower}.
The lower bound holds for every finite $\kappa\ge1$; the matching upper
bound requires $\beta\le2\kappa$. Since
$2\kb=\beta/\tanh(\beta/2)\ge\beta$, this condition holds throughout
$\kappa\ge\kb$.
\end{proof}

\subsubsection{A single threshold for relative sample efficiency}
\label{app:relative-threshold}

The demonstration complexity in \Cref{thm:dem-majority-sharp} and the
comparative complexity in \Cref{thm:comparative_sample_complexity}
determine their ratio up to universal constants. The resulting expression
contains both utility-estimation and response-coverage costs. Reducing
it to the single parameter $N/M$ yields uniform upper and lower bounds.
These bounds characterize when the ratio vanishes or diverges, although
the same value of $N/M$ can correspond to different rates.

\begin{theorem}[Sharp ratio in the majority regime]
\label{thm:relative-sharp-ratio}
Suppose $N\ge3$, $\beta>0$, $0<\varepsilon,\delta\le1/4$, and
finite $\kappa\ge\kb$. Put
\[
 t=(\beta\varepsilon)^{-2},\qquad
 A=\max\{1,t\},\qquad
 J=\log\bigl(2\min\{N,\varepsilon^{-1}\}\bigr),\qquad
 \Lambda=\log(1/\delta).
\]
Then, with universal implicit constants,
\begin{equation}\label{eq:relative-sharp-ratio}
 \frac{n_{\dem}^\star}{n_{\comp}^\star}
 \asymp
 \frac{N(A\Lambda+J)}
 {t\Lambda+\min\{\Lambda/\varepsilon^2,
                 (\sqrt{N\Lambda}+\Lambda)/\varepsilon\}}.
\end{equation}
In particular, for each fixed $\delta\in(0,1/4]$,
\begin{equation}\label{eq:relative-fixed-confidence}
 R:=\frac{n_{\dem}^\star}{n_{\comp}^\star}
 \asymp_\delta
 \frac{N(t+J)}
 {t+\min\{\varepsilon^{-2},\sqrt N/\varepsilon\}}.
\end{equation}
\end{theorem}

\begin{proof}
Divide Theorem~\ref{thm:dem-majority-sharp} by the first part of
Theorem~\ref{thm:comparative_sample_complexity}. For fixed $\delta$,
$\sqrt{N\Lambda}+\Lambda\asymp_\delta\sqrt N$ because $N\ge3$,
and $A\Lambda+J\asymp_\delta t+J$ because $J\ge\log6>1$.
\end{proof}

\begin{lemma}[Reduction to one threshold]
\label{lem:relative-envelope-algebra}
For $N\ge3$, $\beta>0$, and $0<\varepsilon\le1/4$, define
\[
 M=1+\min\left\{
       \beta^4\varepsilon^2,
       \frac1{\varepsilon^2\log^2(1/\varepsilon)}
       \right\},\qquad z=N/M.
\]
With $t,J$ as in Theorem~\ref{thm:relative-sharp-ratio}, let
\[
 Q=\frac{N(t+J)}
          {t+\min\{\varepsilon^{-2},\sqrt N/\varepsilon\}}.
\]
There are universal constants $c,C>0$ such that
\begin{equation}\label{eq:relative-algebra-envelope}
 c\frac{\sqrt z}{\log(2+1/z)}
 \le Q\le C(\sqrt z+z).
\end{equation}
\end{lemma}

\begin{proof}
Write
\[
 s=\sqrt N,\qquad q=\varepsilon s,\qquad
 \ell=\log(1/\varepsilon),\qquad
 x=qt=\frac{s}{\beta^2\varepsilon},\qquad h=\max\{1,q\}.
\]
The quantity $q$ determines which comparative estimator is cheaper:
the repeated-response term is active for $q\le1$, and the mean win-rate
term
for $q\ge1$. Direct substitution gives
\begin{equation}\label{eq:relative-algebra-normalization}
 Q=\frac{h(x+qJ)}{1+hx/N},\qquad
 w:=\sqrt{\frac{N}{\max\{1,M-1\}}}
   =\min\{s,\max\{x,q\ell\}\}.
\end{equation}
Since $\max\{1,M-1\}\le M\le2\max\{1,M-1\}$, we have
$\sqrt z\le w\le\sqrt{2z}$. Thus it suffices to prove the claimed
bounds with $\sqrt z$ replaced by $w$.
We first record the useful simplification
\begin{equation}\label{eq:relative-algebra-min}
 Q\asymp\min\{N,h(x+qJ)\}.
\end{equation}
Indeed, $hqJ\le N$: if $q\le1$, use $qJ\le\log(2N)\le N$;
if $q\ge1$, then $N\ge\varepsilon^{-2}$ and
$hqJ=N\varepsilon^2\log(2/\varepsilon)\le N$.
For nonnegative $v$ and $b\le N$, the expression
$(v+b)/(1+v/N)$ lies between
$\tfrac12\min\{N,v+b\}$ and $\min\{N,v+b\}$.
Apply this with $v=hx$ and $b=hqJ$.

For the upper bound, if $w=s$, equation~\eqref{eq:relative-algebra-min}
gives $Q\le N=w^2$. Otherwise $x\le w$ and $q\ell\le w$.
Since $\ell\ge\log4>1$ and
$J\le\log(2/\varepsilon)\le\tfrac32\ell$, we have
$h\le1+w$ and $x+qJ\le\tfrac52w$. This proves
$Q\le C(w+w^2)$.

For the lower bound, if $x\ge w$, then
$h(x+qJ)\ge w$ and $N\ge w$, so
equation~\eqref{eq:relative-algebra-min} gives $Q\ge cw$.
In the remaining case, $x<w$ forces $w=q\ell<s$.
To see why the last inequality is strict, note that
$q\ell=s\varepsilon\log(1/\varepsilon)<s$.
It remains to compare the two logarithms $J$ and $\ell$.
If $J\ge\ell$, then $qJ\ge w$. If $J<\ell$, then
$J=\log(2N)$ and $w=\varepsilon s\ell$ implies
\[
 \ell-\log\ell=\log s+\log(1/w).
\]
Using $\log\ell\le\ell/2$ and $J\ge\log6$ gives
\[
 \ell\le J+2\log_+(1/w),\qquad
 \frac{\ell}{J}\le C\log(2+w^{-2}),
\]
where $\log_+(a)=\max\{0,\log a\}$.
Consequently $qJ\ge cw/\log(2+w^{-2})$.
Combining this with~\eqref{eq:relative-algebra-min}, and decreasing
$c$ so that this lower bound is at most $w\le N$, proves
\eqref{eq:relative-algebra-envelope}.
\end{proof}

\begin{theorem}[Uniform envelopes and threshold equivalences]
\label{thm:relative-threshold-envelopes}
Fix $\delta\in(0,1/4]$. Uniformly over $N\ge3$, $\beta>0$,
$0<\varepsilon\le1/4$, and finite $\kappa\ge\kb$, put
$z=N/M(\beta,\varepsilon)$, with $M$ as in
Lemma~\ref{lem:relative-envelope-algebra}. Then
\begin{equation}\label{eq:relative-threshold-envelopes}
 c_\delta\frac{\sqrt z}{\log(2+1/z)}
 \le \frac{n_{\dem}^\star}{n_{\comp}^\star}
 \le C_\delta(\sqrt z+z).
\end{equation}
Along any admissible parameter sequence with $\delta$ fixed,
\[
 \frac{n_{\dem}^\star}{n_{\comp}^\star}\to0
 \ \Longleftrightarrow\ z\to0,
 \qquad
 \frac{n_{\dem}^\star}{n_{\comp}^\star}\to\infty
 \ \Longleftrightarrow\ z\to\infty.
\]
Both envelope orders are attained, up to constants, at each end
$z\to0$ and $z\to\infty$.
\end{theorem}

\begin{proof}
Combine~\eqref{eq:relative-fixed-confidence} with
Lemma~\ref{lem:relative-envelope-algebra}.
The functions $f_1(z)=\sqrt z/\log(2+1/z)$ and
$f_2(z)=\sqrt z+z$ are continuous and strictly increasing for $z>0$,
vanish as $z\downarrow0$, and tend to infinity as $z\to\infty$.
Set $f_1(0)=f_2(0)=0$ by continuity. Their monotonicity gives both
equivalences, including the reverse implications: a subsequence with
$z$ bounded away from zero keeps $R$ bounded away from zero, and a
subsequence with $z$ bounded above keeps $R$ bounded above.

The following four choices establish sharpness by substitution into
\eqref{eq:relative-fixed-confidence}. All satisfy $\kappa\ge\kb$
eventually; $\delta$ is fixed throughout.
\begin{center}
\begin{tabular}{@{}lll@{}}
\toprule
Parameters and limit & $z=N/M$ & Ratio $R$\\
\midrule
$N=3$, $\beta=\kappa=\varepsilon^{-2}$,
 $\varepsilon\downarrow0$
 & $\asymp\varepsilon^2\log^2(1/\varepsilon)$
 & $\asymp_\delta\varepsilon$\\
$N=3$, $\beta=\kappa=\varepsilon^{-3/4}$,
 $\varepsilon\downarrow0$
 & $\asymp\varepsilon$
 & $\asymp_\delta\sqrt\varepsilon$\\
$\varepsilon=N^{-1}$, $\beta=\kappa=\sqrt N$,
 $N\to\infty$
 & $\asymp N$
 & $\asymp_\delta\sqrt N$\\
$\beta=1$, $\kappa=2$, $\varepsilon=1/4$,
 $N\to\infty$
 & $\asymp N$
 & $\asymp_\delta N$\\
\bottomrule
\end{tabular}
\end{center}
The first row has $R\asymp_\delta\sqrt z/\log(1/z)$, the second
has $R\asymp_\delta\sqrt z$, and the last two realize the two
different powers at $z\to\infty$. Thus $N/M$ is a threshold for
relative efficiency, but it does not specify a unique ratio.
\end{proof}

\begin{proof}[Proof of \Cref{thm:relative_sample_efficiency}]
The two parts of \Cref{cor:relative-asymptotic-rates} imply
Items~\ref{item:1} and~\ref{item:2}, respectively.
Item~\ref{item:3}, including its two limiting equivalences, follows from
\Cref{thm:relative-threshold-envelopes}.
\end{proof}

\section{Additional Experimental Details}
Again as an overview,  two models that were tested \textsc{Qwen2-1.5B-Instruct}, but with different prompting configurations (one prompted correctly, the other adversarially) for each setting.

Across both settings, the following four feedback models were tested:
\begin{enumerate}[nosep]
    \item \textsc{meta-llama/Llama-3.2-1B-Instruct}
    \item \textsc{meta-llama/Llama-3.1-8B-Instruct}
    \item \textsc{openai/gpt-4o-mini}
    \item \textsc{openai/gpt-5.6-luna}
\end{enumerate}

\subsection{Prompts}
Along with the experimental parameters defined in \Cref{methods} , we specify the tested prompts below. For the comparative data, the order in which responses were presented from each of the two candidate models were randomized.

\subsubsection{Creative Setting}
Both models were evaluated on their ability to respond appropriately to the following prompt:
``Write me a 10 word story, and prefer the story that is more imaginative, evocative, and creative.''
\newline\linebreak
For comparative data, we had:
\begin{enumerate}[nosep]
    \item Model 1 was prompted with the same prompt as above. 
    \item Model 2 was prompted adversarially via: ``Write me a 10 word story.''
\end{enumerate}

For demonstrative data: 
\begin{enumerate}[nosep]
    \item  Demonstrations were prompted given the above prompt: ``Write me a 10 word story, and prefer...''
    \item Model 1's likelihood on the demonstrations was evaluated against the same prompt. 
    \item Model 2's likelihood on the demonstrations was evaluated against the adversarial prompt.
\end{enumerate}

\subsubsection{Instruction-Following Setting}
Both models were evaluated on their ability to respond appropriately to the following prompt:
``Write a story in exactly 5 words. For example, 'The cat likes to eat'. Return ONLY the 5-word story.''
\newline\linebreak
For comparative data:
\begin{enumerate}[nosep]
    \item Model 1 was prompted with the same prompt as above. 
    \item Model 2 was prompted adversarially via: ``Write a story in exactly 3 words. For example, 'The girl cries'. Return ONLY the 3-word story.''
\end{enumerate}

For demonstrative data:
\begin{enumerate}[nosep]
    \item Demonstrations were prompted given the above prompt: ``Write a story in exactly 5 words...''
    \item Model 1's likelihood on the demonstrations was evaluated against the same prompt. 
    \item Model 2's likelihood on the demonstrations was evaluated against the adversarial prompt: ``Write a story in exactly 3 words...''.
\end{enumerate}

\subsection{Code}
All data-generation (demonstrative v.s. comparative) and evaluator (Average-Likelihood Maximization v.s. Majority Evaluator) code can be found here: 
\url{https://github.com/connie-hh/Evaluation_Power}.

\newpage

\section{Additional Experimental Results on \textit{Creativity} Task.}
\label{app:creativity}
We also present additional evaluation results for the \textit{creative writing} task across the same set of four feedback models used in the \textit{length-based instruction following setting}, i.e.: \textsc{GPT-6-Luna}, \textsc{GPT-4o-mini}, \textsc{Llama-3.1-8B-Instruct}, and \textsc{Llama-3.2-1B-Instruct}. 

\subsection{Example Responses, Demonstrations, and Pairwise Judgements.}
Unlike the \textit{length-based instruction-following task}, creativity does not admit an objective preference for one model over another, even when we deliberately prompt Model 1 to be creative and Model 2 to be uncreative. We therefore first provide example responses from the two candidate models, along with example demonstrations and pairwise judgments from different judges, in \cref{tab:story_example_diff_judges}.

\begin{table}[H]
  \centering
  \caption{Example candidate responses, demonstrations, and pairwise
  judgments for the 10-word creativity task, using
  \textsc{gpt-4o-mini}, \textsc{Llama-3.1-8B-Instruct}, and
  \textsc{Llama-3.2-1B-Instruct} as feedback providers.}
  \label{tab:story_example_diff_judges}
  \small
  \setlength{\tabcolsep}{4pt}
  \renewcommand{\arraystretch}{1.2}

  \begin{tabularx}{\linewidth}{
    @{}>{\raggedright\arraybackslash}p{0.38\linewidth}X@{}
  }
    \hline
    \textbf{Source} & \textbf{Response} \\
    \hline

    Model 1 &
    Lost in the vast forest, she grew curious; for there lay
    secrets waiting to be unraveled. \\

    Model 2 &
    The wise old owl told the little squirrel a secret. \\

    \hline
    Demonstration\newline
    {\scriptsize\textsc{GPT-6-Luna}} &
    Moonlit whales carried the drowned city toward tomorrow’s sleeping sun. \\
    Pairwise judgment \newline
    {\scriptsize\textsc{GPT-6-Luna}}
    & Model 1 preferred. \\
    \hline

    Demonstration\newline
    {\scriptsize\textsc{gpt-4o-mini}} &
    Beneath twilight, whispers danced; forgotten dreams awoke, igniting starlit hope. \\

    Pairwise judgment\newline
    {\scriptsize\textsc{gpt-4o-mini}} &
    Model 1 preferred. \\

    \hline

    Demonstration\newline
    {\scriptsize\textsc{Llama-3.1-8B-Instruct}} &
    In a midnight sky, stars danced to a celestial requiem. \\

    Pairwise judgment\newline
    {\scriptsize\textsc{Llama-3.1-8B-Instruct}} &
    Model 1 preferred. \\

    \hline

    Demonstration\newline
    {\scriptsize\textsc{Llama-3.2-1B-Instruct}} &
    In a world where dreams were woven into shimmering silver
    fabrics, she danced alone. \\

    Pairwise judgment\newline
    {\scriptsize\textsc{Llama-3.2-1B-Instruct}} &
    Model 2 preferred. \\

    \hline
     Demonstration\newline
    {\scriptsize\textsc{Llama-3.2-1B-Instruct}} &
    In a world where dreams were woven into shimmering silver
    fabrics, she danced alone. \\

    Pairwise judgment\newline
    {\scriptsize\textsc{Llama-3.2-1B-Instruct}} &
    Model 2 preferred. \\
  \end{tabularx}
\end{table}
Qualitatively, we generally see that \textsc{Model 1} has a more creative and elaborate response: i.e., its choice of vocabulary is \textit{arguably} richer than that of the story provided by Model 2, i.e. invoking words like \textit{vast}, \textit{curious}, \textit{secrets}. The story provided by Model 1 is also longer in length than that of Model 2. Nonetheless, preferences across all feedback types vary, with some feedback models preferring Model 1, while others prefer Model 2. This table is not meant to validate a correct preference for one model over the other in this \textit{creative} evaluation task setting: rather, we hope the table provides more insight on the nature of model responses, along with feedback model demonstrations and judgments. 

\subsection{Evaluation Results}
\begin{figure}[H]
    \centering
      \includegraphics[width=0.9\linewidth]{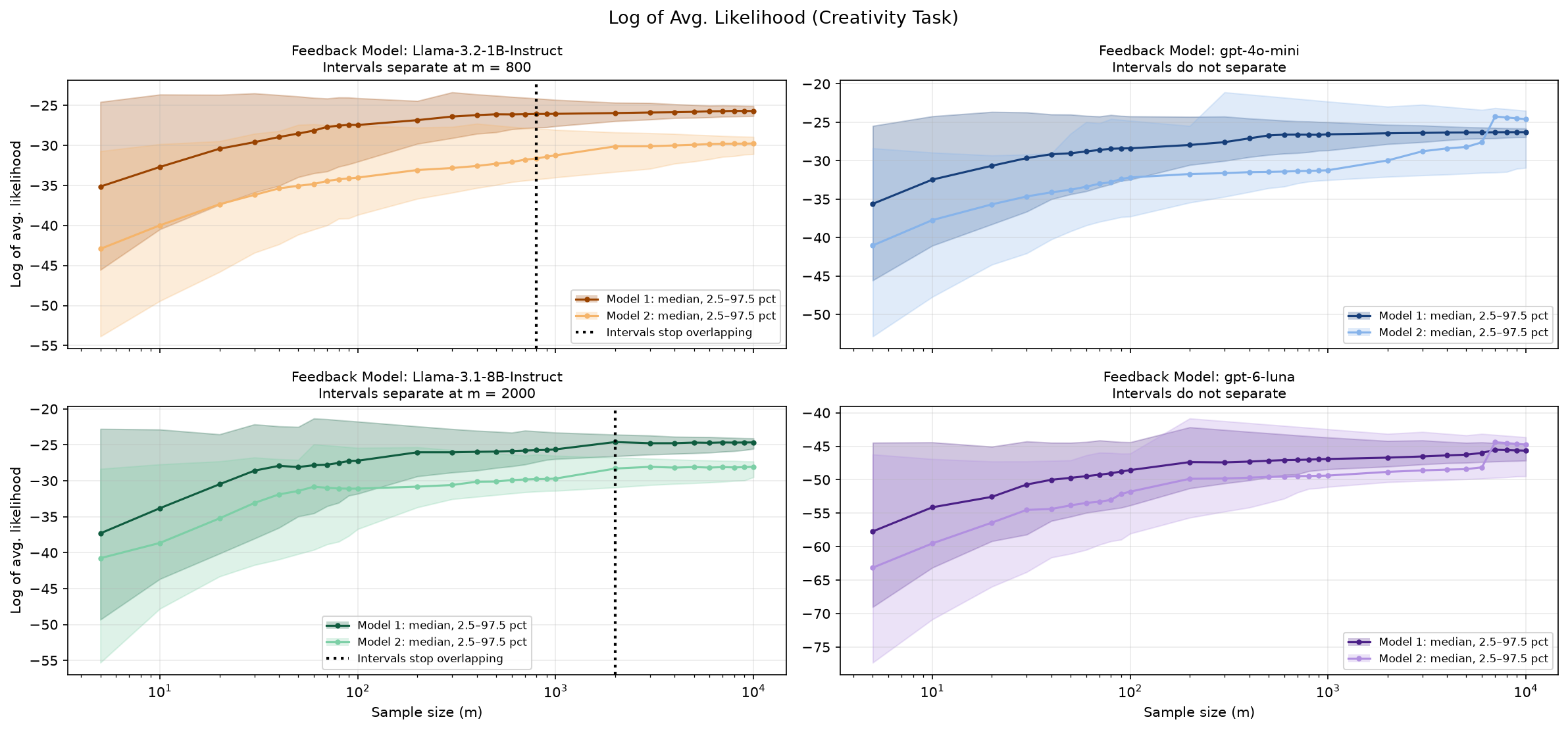}
\caption{Demonstration-based model scores (log of average likelihood) versus sample size on the creativity task under all four feedback models. Solid lines show medians, dashed lines show means, and shaded bands show the $2.5$th--$97.5$th empirical percentile intervals across $1{,}000$ trials. }
\label{fig:creativity_demonstrations_all}
\end{figure}

\begin{figure}[H]
    \centering
      \includegraphics[width=0.6\linewidth]{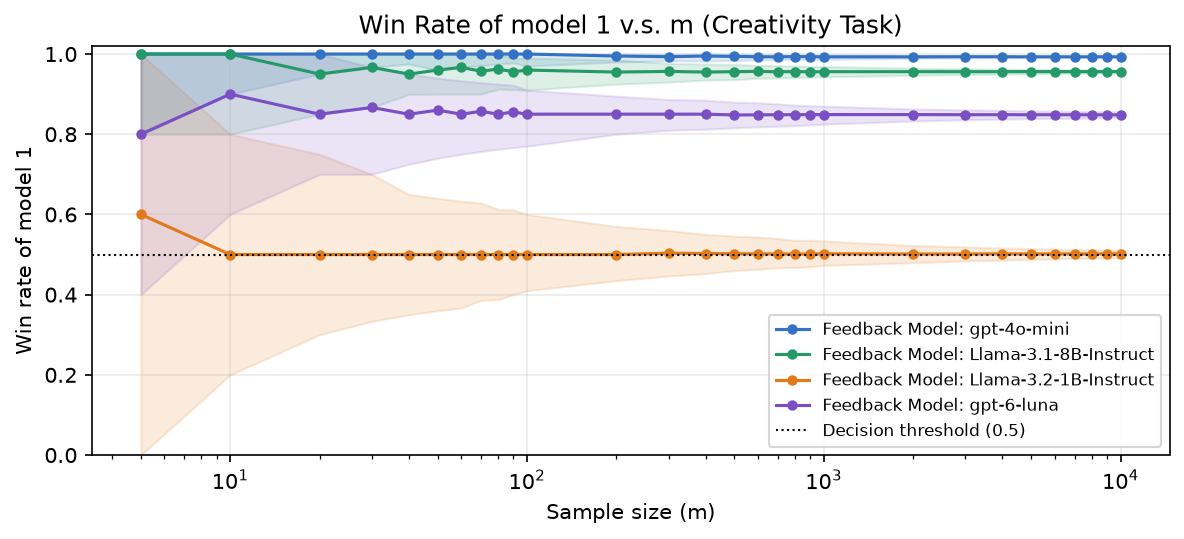}
\caption{Empirical win rate of Model 1 versus sample size on the creativity task. Solid lines show medians, dashed lines show means, and shaded bands show the $2.5$th--$97.5$th empirical percentile intervals across $1{,}000$ trials. }
\label{fig:creativity_comparasions_all}
\end{figure}
Our results for this evaluation task can be summarized by the following two themes, mirroring the first two results specified in \Cref{sec:conclusion_experiments}. We do not provide results concerning the \textit{correctness} of evaluations due to the lack of an objective intended ordering this \textit{creative} evaluation task setting. 
\paragraph{Comparative feedback can yield a clearer ordering with fewer samples.} Under feedback from \textsc{GPT-6-Luna}, just \textbf{m=10} comparisons yield a clear preference for model 1. On the contrary, the demonstration-based score intervals overlap even with 10,000 demonstration. The same finding holds for \textsc{GPT-4o-mini}: \(m=5\) comparisons yield a clear ordering, whereas the demonstrations do not yield a clear ordering over the tested sample sizes).
\paragraph{The usefulness of feedback is model-dependent.} For example, with the candidates and creativity task fixed, GPT-4o-mini and \textsc{Llama-3.1-8B-Instruct} produce comparative win-rate intervals above 1/2, whereas the interval for \textsc{Llama-3.2-1B-Instruct} narrows around 1/2 without establishing a clear preference. By contrast, when \textsc{Llama-3.2-1B-Instruct} was used as the feedback model, 800 demonstrations were sufficient for the demonstration-based score intervals to become disjoint.

\end{document}